\documentclass[10pt,twocolumn,letterpaper]{article}
\RequirePackage[OT1]{fontenc}

\PassOptionsToPackage{table}{xcolor} %
\usepackage[pagenumbers]{cvpr} %

\definecolor{cvprblue}{rgb}{0.21,0.49,0.74}
\usepackage[pagebackref,breaklinks,colorlinks,allcolors=cvprblue]{hyperref}

\usepackage{lipsum}
\newcommand{\paragrapht}[1]{\noindent\textbf{#1}}
\usepackage{xspace}
\usepackage{colortbl}

\newcommand{\ours}{MetroMesh\xspace}
\xspaceaddexceptions{+} %
\usepackage[most]{tcolorbox} %
\usepackage{wrapfig}
\usepackage{float}
\usepackage{tabularx}
\usepackage{threeparttable}
\newcommand\blfootnote[1]{%
  \begingroup
  \renewcommand\thefootnote{}\footnote{#1}%
  \addtocounter{footnote}{-1}%
  \endgroup
}

\def\confName{CVPR}
\def\confYear{2027}

\title{\ours: City Mesh Generation from Sparse Aerial Views via \\Geometry-Anchored Masked Voxel Completion}

\author{
Minkyung Kwon$^{1*}$ \quad
Youngjin Shin$^{1}$ \quad
Jooho Son$^{1}$ \quad
Sangoh Kim$^{1}$ \\
Seungryong Kim$^{1}$ \quad
Jin-Hwa Kim$^{2,3\dagger}$\\[0.5em]
{\normalsize $^{1}$KAIST AI\quad $^{2}$NAVER AI Lab\quad
$^{3}$SNU AIIS}\\[0.4em]
Project page: \href{https://metro-mesh.github.io}{\textcolor[HTML]{7B3FA0}{https://metro-mesh.github.io}}
}

\begin{document}
\twocolumn[{%
\renewcommand\twocolumn[1][]{#1}%
\maketitle

\begin{center}
\vspace{-26pt}
    \centering
    \captionsetup{type=figure}
    \includegraphics[width=1\textwidth]{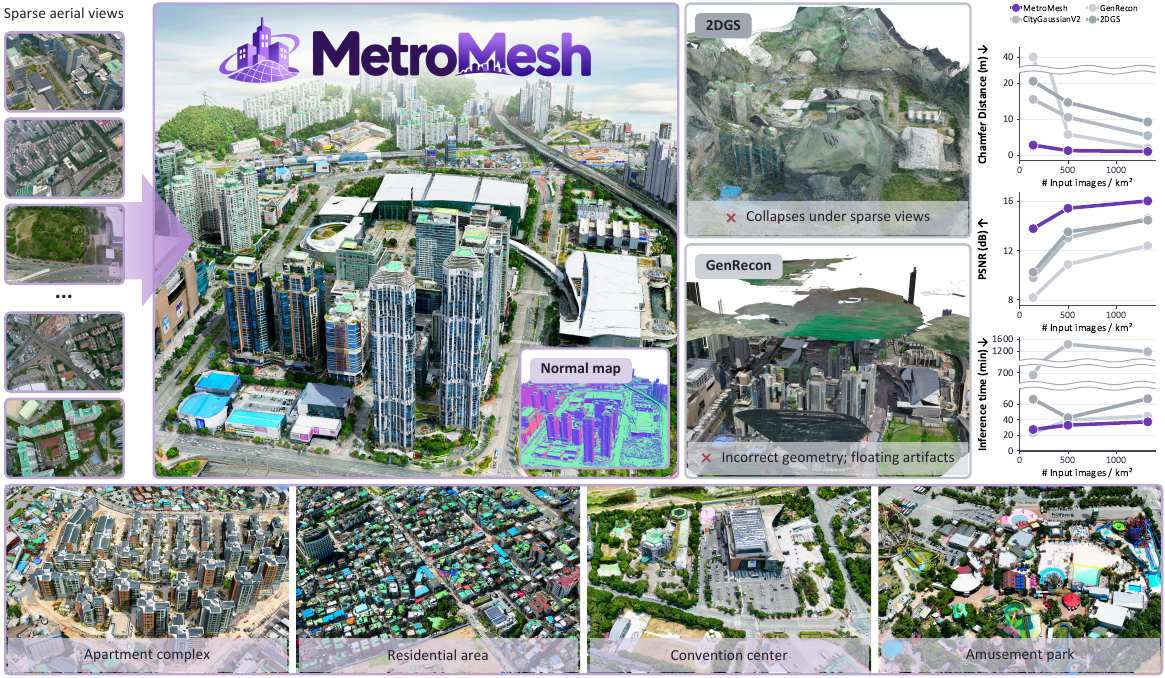}
    \vspace{-15pt}
    \captionof{figure}
    {\textbf{\ours generates a complete city mesh from sparse aerial views.}
(Top) From only $1{,}324$ images per km$^2$, about $14\times$ fewer than common aerial benchmarks~\cite{turki2022mega,Li_2023_ICCV}, \ours produces a complete textured mesh, whereas 2DGS~\cite{Huang2DGS2024} produces collapsed geometry and GenRecon~\cite{schmid2026genrecon} yields floating artifacts.
The plots show the Chamfer distance, PSNR, and inference time versus the number of input images per km$^2$.
(Bottom) Meshes generated by \ours for regions with different land uses.}
    \label{fig:teaser}
\end{center}
}]

\maketitle
\blfootnote{$^*$Work done during an internship at NAVER AI Lab.}
\blfootnote{$^\dagger$Corresponding author.}
\vspace{-10pt}

\begin{abstract}
Reconstructing city meshes from aerial images typically relies on per-scene optimization, which requires dense observations and is repeated for every new city.
3D generative models learn a prior that completes unobserved regions from a single image, but they generate objects in a normalized space without metric scale.
We present \ours, which brings this prior to city mesh generation from sparse aerial views.
It generates a city in overlapping chunks, first generating voxel occupancy from the input views, then a textured mesh within occupied voxels, and assembles the chunks into a complete mesh.
Its main component, Masked Voxel Completion, trains the generative model to recover masked voxel tokens from the unmasked ones, so it learns to complete unobserved regions behind tall buildings.
A geometry-anchored shortcut feeds the noisy latent and the observed geometry of every token to the decoder.
Geo-Semantic Conditioning provides each chunk of a fixed metric size with a point cloud and image features aggregated from the input views.
We train on real aerial images paired with city meshes, supplemented with synthetic data from public city models. On three cities unseen during training, \ours reduces the Chamfer distance by $26$--$66\%$ over the best baseline per city in the extremely sparse setting, and its distilled variant runs $1.2$--$2.0\times$ faster than 2DGS.
\end{abstract}

\section{Introduction}
\label{sec:intro}
Reconstructing real-world cities from aerial images underpins applications such as autonomous driving, urban planning, disaster response, and digital twins.
Neural Radiance Fields (NeRF)~\cite{mildenhall2021nerf} and 3D Gaussian Splatting (3DGS)~\cite{kerbl20233d} enable photorealistic reconstruction and scale to entire cities through scene partitioning~\cite{tancik2022block,turki2022mega,wu2023scanerf,mi2025learning,lin2024vastgaussian,liu2024citygaussian}, multi-scale representations~\cite{xiangli2022bungeenerf,ren2025octree,kerbl2024hierarchical}, and joint aerial and street-level optimization~\cite{jiang2025horizon}.
Since these applications require explicit surfaces rather than rendered images, several works extract meshes from Gaussians~\cite{Huang2DGS2024,chen2024pgsr,liu2025citygaussianv2}.

However, these mesh extraction methods inherit three limitations of Gaussian optimization.
First, the Gaussians are optimized against the input images with a photometric loss and depth-based geometric regularizers, so the surface is supervised only through the images and weakly constrained where they disagree.
Second, the optimization requires dense observations of the target area~\cite{Li_2023_ICCV,liu2024citygaussian,turki2022mega}, which are costly to capture over an entire city.
As shown in \cref{fig:teaser}, the meshes from 2DGS~\cite{Huang2DGS2024} are noisy and incomplete.
On \textit{Bexco-bench} (\cref{sec:experiments}), reducing the input density from $1{,}324$ to $138$ images per km$^2$ increases the Chamfer distance of 2DGS from $9.26$ to $20.58$\,m and decreases its PSNR from $14.46$ to $10.25$\,dB.
Third, these methods fit each scene independently, so the optimization is repeated for every new city, taking $1.95$ hours per km$^2$ for 2DGS at $1{,}324$ images per km$^2$ on a single NVIDIA H100.

In contrast, 3D generative models~\cite{xiang2025structured,xiang2026native} learn a prior over 3D geometry and generate complete meshes from a single image, including parts unobserved in the input.
If this prior is brought from objects to cities, it can complete unobserved regions from sparse views without per-scene optimization.
Existing scene-level generation methods fall short of this goal.
Some generate urban scenes from a single satellite image~\cite{hua2025sat2city,hua2026sat2city,qian2026satdgen,qian2026gs}, so their output is confined to the captured region.
Others apply pretrained object generators to overlapping tiles of a larger scene without additional training~\cite{yoon2026extend3d,lee2026scaling}, so their prior remains object-centric.
We instead train the prior on city-scale aerial data with direct supervision from paired city meshes, so that it generates a complete city from multiple aerial views.

City-scale data differs from the object-centric data these models~\cite{xiang2026native,xiang2025structured} are built for.
Unlike the back side of an object, the unobserved regions of a city are large, and their shape depends on the surrounding structures.
With a few aerial views, such regions cover much of a city, especially in dense high-rise areas where skyscrapers occlude the lower buildings behind them.
An object-level prior alone cannot complete these regions reliably, and the geometry there often remains missing or distorted even after training on city data (\cref{fig:ablation}).
In addition, metric scale is ambiguous.
These models are trained on assets normalized into a unit bounding box, so from images alone the model cannot determine whether its bounding box should contain a city block or a single building.
Finally, these models lose fine appearance details such as windows and rooftop structures, since each building occupies a small region of an aerial image.

We present \textbf{\ours}, which generates city meshes from sparse aerial views with the prior of a 3D generative model.
From the input views, \ours first generates coarse voxel occupancy, then generates a mesh within the occupied voxels, and finally generates its texture.
Its main component is \textit{Masked Voxel Completion}, which trains the voxel model to recover masked voxel tokens from the unmasked ones so that it learns to complete unobserved regions.
A geometry-anchored shortcut feeds the noisy latent and the observed geometry of every token to the decoder.
To place the generated geometry at metric scale, \ours generates a city in chunks of a fixed metric size.
\textit{Geo-Semantic Conditioning} provides the voxel model with a point cloud unprojected from the metric depth of the input images, and all three models with image features~\cite{simeoni2025dinov3} lifted into 3D.
To retain fine appearance details, the texture model is conditioned on multi-level image features~\cite{simeoni2025dinov3}, and the textures are refined against the input images. We train \ours on real aerial images paired with city meshes, supplemented with synthetic data from public city models.
At inference, it divides a city into overlapping chunks and denoises them jointly into a mesh.

We evaluate \ours on three cities not used for training, with both synthetic and real aerial images, giving every method the same sparse input views.
Under the same input setting, \ours reduces the Chamfer distance by $26$--$66\%$ over the best baseline on each city.
Without per-scene optimization, its distilled variant, \ours-Fast, runs $1.2$--$2.0\times$ faster than 2DGS (\cref{tab:main_multi_geo}).

Our main contributions are as follows:
\begin{itemize}
    \item We train a 3D generator on real and synthetic cities to generate metric-scale meshes from sparse aerial views.
    \item We propose Masked Voxel Completion with a geometry-anchored shortcut to complete unobserved regions.
    \item In the extremely sparse setting on three unseen cities, \ours achieves lower Chamfer and Hausdorff distances than all baselines, and its distilled variant runs faster than 2DGS (\cref{tab:main_multi_geo}).
\end{itemize}

\section{Related work}
\label{sec:related_work}

\paragrapht{Large-scale scene reconstruction.}
NeRF~\cite{mildenhall2021nerf} and 3DGS~\cite{kerbl20233d} reconstruct city-scale scenes from dense images by optimizing partitioned regions and merging them~\cite{tancik2022block,turki2022mega,wu2023scanerf,mi2025learning,lin2024vastgaussian,liu2024citygaussian}, by using multi-scale, hierarchical, or level-of-detail representations~\cite{xiangli2022bungeenerf,ren2025octree,kerbl2024hierarchical}, or by combining aerial and street-level images~\cite{jiang2025horizon}. For sparse inputs, several methods augment NeRF and 3DGS with geometric regularization or monocular depth priors~\cite{niemeyer2022regnerf,zhu2024fsgs,li2024dngaussian}, but still require per-scene optimization.
For explicit geometry, some methods extract meshes from planar or surface-aligned Gaussians~\cite{Huang2DGS2024,chen2024pgsr,liu2025citygaussianv2}, and feed-forward methods fuse predicted depth maps or signed distance fields~\cite{stier2023finerecon,guo2025multi}.
However, under sparse views,  these methods miss unobserved facades and street-level structures.

\paragrapht{3D generative models.}
Object-level 3D generative models generate assets from a single image~\cite{hong2024lrm,xu2024instantmesh,tochilkin2024triposr,zhang2024clay,zhao2025hunyuan3d}, and TRELLIS~\cite{xiang2025structured,xiang2026native} learns a structured-latent prior that completes unobserved regions.
Several works guide these generators with geometry estimated from the inputs~\cite{wang2025vggt,lin2026depth}, such as a point cloud lifted from a single view in Points-to-3D~\cite{xia2026points} or multi-view foundation-model features in ReconViaGen~\cite{chang2026reconviagen} and RecGen3D~\cite{huang2026recgen3d}.
However, these generators are trained on objects in a normalized canonical space, so they lack metric scale and cannot represent an extended scene.
Scene-level models generate outdoor scenes as sparse voxel hierarchies~\cite{ren2024xcube} or from semantic maps and text~\cite{xie2024citydreamer,chung2026map2world}, but they synthesize new scenes rather than reconstruct a real scene from its observations.

\paragrapht{Generative priors for scene reconstruction.} GenRecon~\cite{schmid2026genrecon} and the concurrent WorldRecon~\cite{zhang2026worldrecon} generate indoor scenes, conditioned on 3D-projected image features in overlapping chunks and on a coarse point cloud, respectively.
Other methods generate a scene from a single image, either an urban scene within a satellite image~\cite{hua2025sat2city,hua2026sat2city,qian2026satdgen,qian2026gs} or a general scene in chunks whose size grows with the distance to the camera~\cite{yenphraphai2026building}.
Without additional training, Extend3D~\cite{yoon2026extend3d} and \citet{lee2026scaling} denoise overlapping tiles of a scene with a pretrained object generator from a single image and multi-view images, respectively. Unlike these methods, which rely on the generative prior to complete unobserved regions, \ours explicitly learns this completion with Masked Voxel Completion and generates a city at metric scale from sparse aerial views.

\paragrapht{Masked modeling for generation.}
Masked autoencoders~\cite{he2022masked} learn image representations by reconstructing masked patches. Masked diffusion transformers~\cite{gao2023masked,gao2023mdtv2,Zheng2024MaskDiT} use masking to learn contextual relations among tokens when training image generators from scratch, and MDTv2~\cite{gao2023mdtv2} feeds the noisy input tokens to the decoder. Unified multimodal models are supervised by reconstructing the image from its own visual embeddings~\cite{xie2026reconstruction} or by reconstructing masked image tokens with visual hints~\cite{kim2026enhancing}.
We repurpose masked modeling to fine-tune a pretrained 3D generator to complete unobserved regions from sparse aerial views, and our shortcut feeds the geometric condition together with the noisy latent to the decoder.

\section{Method}
\label{sec:method}
\label{sec:method_overview}
\begin{figure*}[t]
    \centering
    \includegraphics[width=\textwidth]{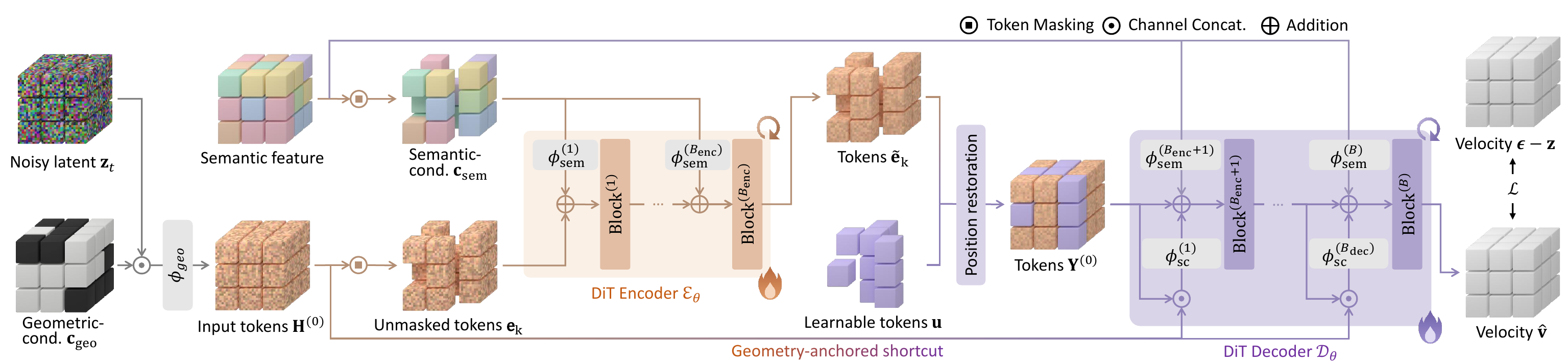}
    \vspace{-10pt}
    \caption{\textbf{Masked Voxel Completion trains the voxel model to recover masked tokens from the unmasked ones.}
    The noisy latent $\mathbf{z}_t$ and the geometric condition $\mathbf{c}_{\mathrm{geo}}$ are concatenated and mapped to the tokens $\mathbf{H}^{(0)}$.
    The encoder $\mathcal{E}_\theta$ processes only the unmasked tokens $\mathbf{e}_k$, and the decoder $\mathcal{D}_\theta$ recovers all tokens from the encoder outputs and a learnable mask token $\mathbf{u}$ inserted at the masked positions.
    The geometry-anchored shortcut concatenates $\mathbf{H}^{(0)}$, which contains $\mathbf{z}_t$ and $\mathbf{c}_{\mathrm{geo}}$, to the input of every decoder block, maps the concatenation with a linear layer $\phi^{(s)}_{\mathrm{sc}}$, and adds the result to that input.
    The semantic condition $\mathbf{c}_{\mathrm{sem}}$ is added to the input of every block.}\vspace{-10pt}
    \label{fig:overview}
\end{figure*}

\ours generates a textured city mesh from sparse aerial views.
It builds on a  3D generative model (\cref{sec:preliminary}) and generates the city in overlapping chunks of a fixed metric size (\cref{sec:dataset}).
Its main component is \textit{Masked Voxel Completion} (MVC), which trains the voxel model to complete the regions that the input views do not observe (\cref{sec:method_mvc}).
The voxel, mesh, and texture models are conditioned on the input views through \textit{Geo-Semantic Conditioning} (\cref{sec:method_geosem}), and the generated chunks are merged into the city mesh at inference (\cref{sec:method_assembly}).

\subsection{Preliminaries}
\label{sec:preliminary}
\label{sec:prelim_latents}
We build on TRELLIS.2~\cite{xiang2026native}, which generates a 3D asset in three stages.
It first generates a binary occupancy grid $\mathbf{O} \in \{0,1\}^{N_{\mathrm{occ}} \times N_{\mathrm{occ}} \times N_{\mathrm{occ}}}$ of resolution $N_{\mathrm{occ}}$ in the normalized canonical object space, whose active voxels outline the coarse geometry.
It then generates latents attached to these active voxels, first for the geometry and then for the material, which are decoded into a textured mesh. Each stage is modeled by a diffusion transformer (DiT)~\cite{peebles2023scalable} trained with flow matching~\cite{lipman2023flow}.
Given a clean latent $\mathbf{z}$ and standard Gaussian noise $\boldsymbol{\epsilon}$, the DiT takes the noisy latent $\mathbf{z}_t = (1 - t)\,\mathbf{z} + t\,\boldsymbol{\epsilon}$ at timestep $t \in [0, 1]$ and predicts the velocity $\boldsymbol{\epsilon} - \mathbf{z}$.
We refer to the three DiTs as the voxel, mesh, and texture models.
For the voxel model, $\mathbf{z}$ is a dense volume on a coarse grid of resolution $N_{\mathrm{lat}}$ ($\leq N_{\mathrm{occ}}$), which is decoded into $\mathbf{O}$.
The mesh and texture models operate only on the active voxels, treating each as a token.
All three models cross-attend to frozen DINOv3~\cite{simeoni2025dinov3} image features.

\subsection{Metric-scale city chunks}
\label{sec:dataset}
\label{sec:dataset_aerial}
\label{sec:dataset_synthetic}
\label{sec:dataset_chunk}
\begin{figure*}[tp]
    \centering
    \includegraphics[height=0.3\textheight,width=\textwidth]
        {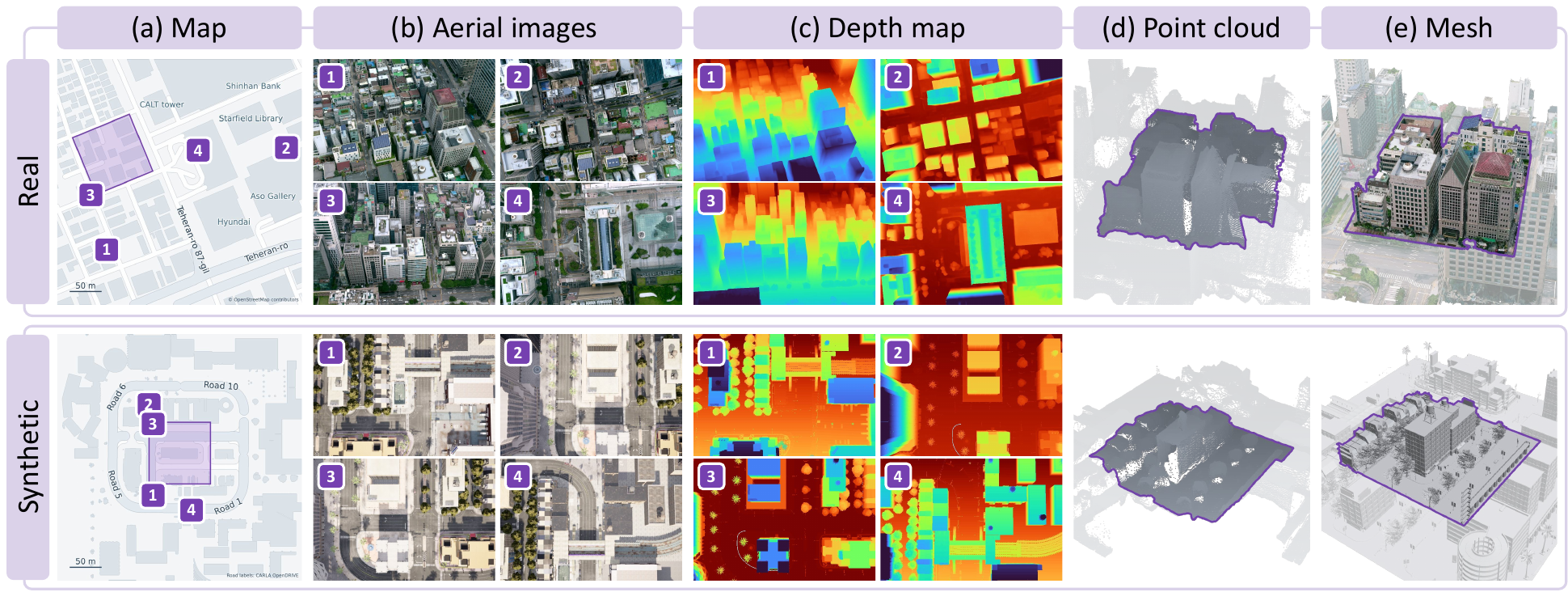}
    \caption{\textbf{Dataset.} A chunk of the real data (top) and of the synthetic data (bottom). (a) The chunk on the map and the positions of four aerial images that observe it. (b) The aerial images. (c) Their depth maps (\cref{suppl_sec:dataset_depth}). (d) The point cloud unprojected from the depth maps, with the points in the chunk highlighted. (e) The chunk on the city mesh.}
    \label{fig:dataset}
\end{figure*}

3D generative models operate on a grid of fixed resolution and are trained on assets normalized into a unit bounding box.
Generating an entire city within a single grid therefore loses detail, while generating it in parts yields each part at an arbitrary scale, so the parts cannot be assembled.
We address both by partitioning each city into overlapping cubic chunks with a fixed side length of $100\,\mathrm{m}$, each spanning the full grid of the model, so that a voxel has the same metric size in every chunk and the chunks can be merged at inference (\cref{sec:method_assembly}).
For each chunk $\mathcal{C}$, we generate its mesh $\hat{M}$ from the $N$ views $\{(\mathbf{I}_j, \mathbf{K}_j, \mathbf{T}_j, \mathbf{D}_j)\}_{j=1}^{N}$ that observe it, where $\mathbf{I}_j$ is an aerial image, $\mathbf{K}_j$ and $\mathbf{T}_j$ are its camera intrinsics and extrinsics, and $\mathbf{D}_j$ is its metric depth map.
For training, we clip the city mesh to the chunk to obtain the chunk mesh $M$, voxelize its surface into the occupancy grid $\mathbf{O}$, and encode them with the pretrained encoders~\cite{xiang2026native} into the target latents of the three models (\cref{suppl_sec:dataset_chunk}).
We pair each training chunk with aerial views whose back-projected image pixels fall within the chunk (\cref{suppl_sec:dataset_pairing}).
\Cref{fig:dataset} illustrates this pairing for one real and one synthetic chunk, showing the input views, their back-projected points, and the corresponding region of the city mesh.

\subsection{Geo-Semantic Conditioning}
\label{sec:method_geosem}
\paragrapht{Geometric conditioning.}
The geometric condition suppresses large deviations of the generated geometry and improves the completion of unobserved regions.
We unproject the metric depth of the input views into a point cloud $\mathcal{P}$ in the local coordinate system of the chunk,
\begin{equation}
  \mathcal{P} = \big\{ \pi_j^{-1}\big(p, \mathbf{D}_j(p)\big) \;\big|\; p \in \mathbf{I}_j,\ j = 1, \dots, N \big\} \cap \mathcal{C},
  \label{eq:pointcloud}
\end{equation}
where $\pi_j^{-1}(p, d)$ back-projects pixel $p$ at depth $d$ into 3D using $\mathbf{K}_j$ and $\mathbf{T}_j$.
We voxelize $\mathcal{P}$ into a binary occupancy grid $\mathbf{c}_{\mathrm{geo}} \in \{0,1\}^{N_{\mathrm{lat}} \times N_{\mathrm{lat}} \times N_{\mathrm{lat}}}$, where a voxel is occupied if it contains a point of $\mathcal{P}$.
We concatenate $\mathbf{c}_{\mathrm{geo}}$ with the noisy latent $\mathbf{z}_t$ of the voxel model along the channel dimension and map them with a linear layer $\phi_{\mathrm{geo}}$ to the tokens $\mathbf{H}^{(0)}$, which enter the first DiT block of the voxel model,
\begin{equation}
  \mathbf{H}^{(0)} = \phi_{\mathrm{geo}}\big([\mathbf{z}_t ; \mathbf{c}_{\mathrm{geo}}]\big) = \{\mathbf{h}_k\}_{k=1}^{N_{\mathrm{lat}}^3},
  \label{eq:geo_tokens}
\end{equation}
where $[\cdot\,;\cdot]$ denotes channel-wise concatenation and $\mathbf{h}_k$ is the token of the $k$-th voxel.
The layer $\phi_{\mathrm{geo}}$ replaces the pretrained input layer (\cref{suppl_sec:impl}).

\paragrapht{Semantic conditioning.}
We further condition all three models on the appearance and semantics of the observed regions.
We extract the final-layer DINOv3~\cite{simeoni2025dinov3} features $\mathbf{F}_j$ of each input image $\mathbf{I}_j$ and fuse them into the semantic condition $\mathbf{c}_{\mathrm{sem}}$ with an IBRNet-style multi-view feature aggregator~\cite{wang2021ibrnet,schmid2026genrecon,niu2026worldsculpt}, which projects each token position into the input views (\cref{suppl_sec:geosem}).
Since $\mathbf{c}_{\mathrm{sem}}$ is aligned with the tokens, at the $N_{\mathrm{lat}}^3$ voxels for the voxel model and at the active voxels of the $N_{\mathrm{occ}}^3$ grid for the mesh and texture models, we add it to the input of every DiT block,
\begin{equation}
  \mathbf{H}^{(b)} = \mathrm{Block}^{(b)}\big(\mathbf{H}^{(b-1)} + \phi^{(b)}_{\mathrm{sem}}(\mathbf{c}_{\mathrm{sem}})\big),
  \label{eq:sem_add}
\end{equation}
where $\mathbf{H}^{(b)}$ denotes the output tokens of the $b$-th of the $B$ DiT blocks ($b = 1, \dots, B$), $\mathbf{H}^{(0)}$ the input tokens of each model, given by \cref{eq:geo_tokens} for the voxel model, and $\phi^{(b)}_{\mathrm{sem}}$ a linear layer newly added for each block.
We also keep the pretrained cross-attention to the image features (\cref{suppl_sec:impl}).
\label{sec:method_multilevel}
The final-layer features emphasize global semantics, while earlier layers retain finer spatial structure~\cite{singh2026improved}.
To retain fine appearance details, the texture model replaces $\mathbf{F}_j$ with \textit{multi-level features}, the sum over a set $\mathcal{S}_{\mathrm{lvl}}$ of $N_{\mathrm{lvl}}$ encoder layers spaced two apart and ending at the last layer,
\begin{equation}
  \tilde{\mathbf{F}}_j = \sum_{\ell \in \mathcal{S}_{\mathrm{lvl}}} \mathbf{F}^{(\ell)}_j,
  \label{eq:multilevel}
\end{equation}
where $\mathbf{F}_j^{(\ell)}$ are the features of layer $\ell$ (\cref{suppl_sec:impl}).

\subsection{Masked Voxel Completion}
\label{sec:method_mvc}
With only a few aerial views, much of each chunk remains unobserved, especially in dense areas where tall buildings occlude the structures behind them.
We introduce Masked Voxel Completion, which splits the blocks of the voxel model into an encoder and a decoder, drops random voxel tokens from the encoder, and feeds their noisy latents and geometric conditions to the decoder through a shortcut (\cref{fig:overview}).
This forces contextual completion while keeping the local evidence needed for denoising.

\paragrapht{Architecture.}
We split the $B$ pretrained blocks of the voxel model into an encoder $\mathcal{E}_\theta$ of the first $B_{\mathrm{enc}}$ blocks and a decoder $\mathcal{D}_\theta$ of the remaining $B_{\mathrm{dec}} = B - B_{\mathrm{enc}}$ blocks.

To mask out the input tokens $\mathbf{H}^{(0)}$, we sample a mask ratio $r \sim \mathcal{U}(0, r_{\max})$ for each training sample and a random binary mask $\mathbf{m} \in \{0,1\}^{N_{\mathrm{lat}}^3}$ with $\lfloor r N_{\mathrm{lat}}^3 \rfloor$ masked tokens, where $m_k = 1$ indicates that the $k$-th token is masked. The encoder processes only the unmasked tokens $\{\mathbf{e}_k\} = \{\mathbf{h}_k \mid m_k = 0\}$ and outputs $\{\tilde{\mathbf{e}}_k\} = \mathcal{E}_\theta(\{\mathbf{e}_k\})$, where each output $\tilde{\mathbf{e}}_k$ keeps the index $k$ of its input token. The rotary position embedding (RoPE)~\cite{su2024roformer} of the pretrained model is computed from the original 3D coordinates of each token in both the encoder and the decoder, so masking does not change the positions. We place the encoder outputs back at their original positions and insert a learnable mask token $\mathbf{u}$ at the masked positions to form the decoder input $\mathbf{Y}^{(0)} = \{\mathbf{y}_k\}_{k=1}^{N_{\mathrm{lat}}^3}$:
\begin{equation}
  \mathbf{y}_k =
  \begin{cases}
    \tilde{\mathbf{e}}_k, & m_k = 0, \\
    \mathbf{u},   & m_k = 1.
  \end{cases}
  \label{eq:mvc_decoder_input}
\end{equation}
The decoder then recovers all tokens from $\mathbf{Y}^{(0)}$.
The encoder also drops $\mathbf{c}_{\mathrm{sem}}$ in \cref{eq:sem_add} at the masked positions to stay aligned with the unmasked tokens.

\paragrapht{Geometry-anchored shortcut.}
Masking the encoder input encourages contextual learning, but it also removes the noisy latents and the geometric condition at the masked positions.
These play complementary roles. The noisy latent $\mathbf{z}_t$ is the model's only per-position access to the noise $\boldsymbol{\epsilon}$, on which the velocity target $\boldsymbol{\epsilon} - \mathbf{z} = (\mathbf{z}_t - \mathbf{z})/t$ depends (\cref{sec:preliminary}), while the geometric condition carries the observed geometry.
We therefore feed the input tokens $\mathbf{H}^{(0)}$, which contain $\mathbf{z}_t$ and $\mathbf{c}_{\mathrm{geo}}$ at every position, to every decoder block, so that each block combines the context from the encoder with the local noisy latents and geometric evidence.
We project the concatenation of the block input and $\mathbf{H}^{(0)}$ with a new linear layer $\phi^{(s)}_{\mathrm{sc}}$ and add the result to the block input,
\begin{align}
  \mathbf{Y}^{(s)} &= \mathrm{Block}^{(B_{\mathrm{enc}}+s)}\big(\mathbf{Y}^{(s-1)} + \phi^{(s)}_{\mathrm{sc}}([\mathbf{Y}^{(s-1)} ; \mathbf{H}^{(0)}]) \nonumber \\
  &\qquad + \phi^{(B_{\mathrm{enc}}+s)}_{\mathrm{sem}}(\mathbf{c}_{\mathrm{sem}})\big),
  \label{eq:mvc_shortcut}
\end{align}
where $\mathbf{Y}^{(s)}$ is the output of the $s$-th decoder block ($s = 1, \dots, B_{\mathrm{dec}}$), which is the $(B_{\mathrm{enc}}+s)$-th block of the voxel model, and $\mathbf{Y}^{(0)}$ is the decoder input in \cref{eq:mvc_decoder_input}.
MDTv2~\cite{gao2023mdtv2} also feeds the noisy input tokens to the decoder, which gives it access to the noisy latents at the masked positions.
Our shortcut additionally carries the geometric condition throughout decoding, coupling contextual learning with observation-guided denoising.

\begin{figure}[tp]
    \centering
    \includegraphics[width=\linewidth]{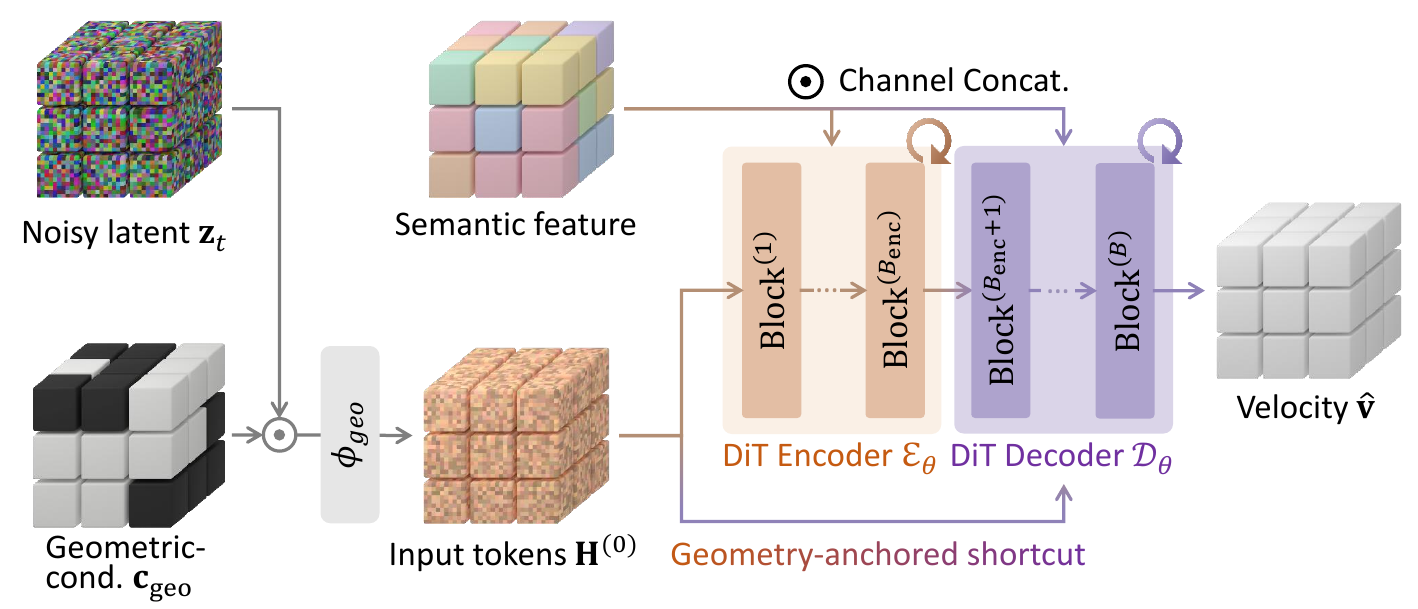}
    \caption{\textbf{Inference of the voxel model.}
    Without masking, the encoder processes all tokens $\mathbf{H}^{(0)}$, and the decoder takes its outputs with the geometry-anchored shortcut.}
    \label{fig:inference}
\end{figure}

\paragrapht{Training and inference.}
Unlike MDTv2~\cite{gao2023mdtv2}, which trains on both the full and the masked inputs, we use a single forward pass per training sample with $r \sim \mathcal{U}(0, r_{\max})$.
We apply the flow-matching objective to all tokens in this pass, including both unmasked and masked ones:
\begin{equation}
  \mathcal{L} = \mathbb{E}_{t,\, \mathbf{z},\, \boldsymbol{\epsilon},\, r,\, \mathbf{m}} \big\| \hat{\mathbf{v}} - (\boldsymbol{\epsilon} - \mathbf{z}) \big\|_2^2,
  \label{eq:mvc_loss}
\end{equation}
where $\hat{\mathbf{v}}$ is the velocity predicted from the final decoder output $\mathbf{Y}^{(B_{\mathrm{dec}})}$. Supervising all tokens keeps the objective consistent with the original denoising task, while the masked tokens require the model to infer their structure from the unmasked context. At inference, we do not mask ($r = 0$), so the encoder processes all tokens and the decoder takes their outputs with the shortcut (\cref{fig:inference}).

\subsection{Inference}
\label{sec:method_assembly}
\paragrapht{Chunk planning.}
At inference, we estimate the metric depth $\mathbf{D}_j$ of each image $\mathbf{I}_j$, unproject all views into a point cloud of the city, and partition it into chunks of the training size that overlap their neighbors by $6.25\,\mathrm{m}$, one cell of the $N_{\mathrm{lat}}^3$ latent grid.
We generate only non-empty chunks.

\paragrapht{Input view selection.}
For each chunk, we select $N$ input views among the views that observe it, starting from the view with the largest fraction of pixels that fall into the chunk and greedily adding views that most increase the number of observed voxels (\cref{suppl_sec:dataset_pairing}).

\paragrapht{Assembly.}
Following MultiDiffusion~\cite{bar2023multidiffusion,schmid2026genrecon}, we denoise all chunks jointly and average the latents in the region shared by neighboring chunks at every denoising step.
We first apply this procedure to the voxel model and decode the merged latent into the occupancy of the city, so that neighboring chunks share the same active voxels in their overlap.
The mesh and texture models then follow the same procedure on these active voxels. We provide the inference details in~\cref{suppl_sec:inference}.

\paragrapht{Texture post-processing.}
\label{sec:method_texture}
To further improve photorealism, we optionally bake the input images onto the generated mesh with MRF-based view selection~\cite{waechter2014let}, which colors each face with a single image while keeping adjacent faces consistent.
First, since the generated mesh deviates from the true geometry, \textit{mesh-aligned camera refinement} aligns each camera with a photometric~\cite{zhou2014color} and an edge-alignment objective~\cite{haber2006intensity}.
Second, since transient objects (\eg, vehicles and pedestrians) leave ghosting artifacts, \textit{transient-aware view selection} detects objects with SAM~3~\cite{carion2026sam} and excludes the instances that move across views (\cref{supple_sce:texture_optimization}).
\section{Experiments}
\label{sec:experiments}
\begin{figure*}[t!]
    \centering
    \includegraphics[width=\textwidth]{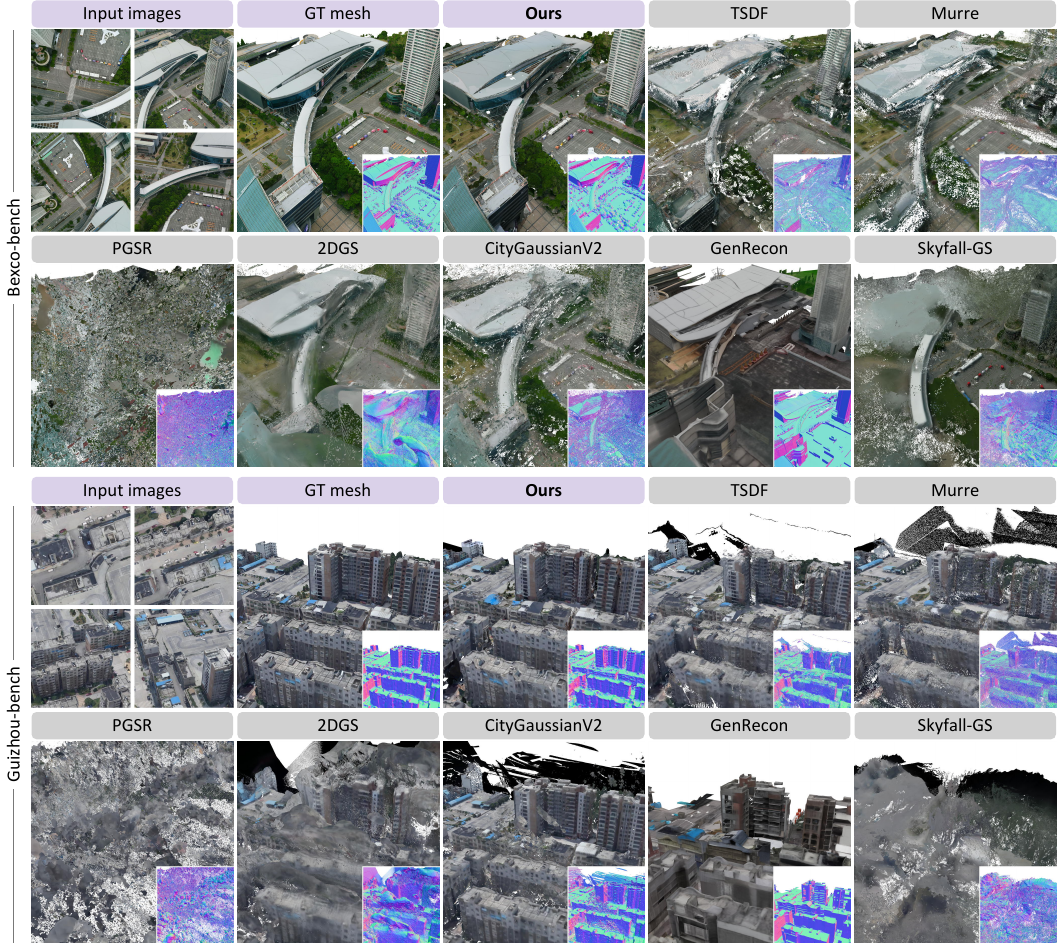}
    \caption{\textbf{Qualitative comparison in the extremely sparse setting ($N=4$).}
    \ours generates complete buildings that follow the input views, while the Gaussian-based methods (PGSR~\cite{chen2024pgsr}, 2DGS~\cite{Huang2DGS2024}, and CityGaussianV2~\cite{liu2025citygaussianv2}) yield blurry and distorted geometry, and GenRecon~\cite{schmid2026genrecon} and Skyfall-GS~\cite{lee2026skyfall} match neither the shapes nor the textures of the input.
    Insets show surface normals.}\vspace{-10pt}
    \label{fig:main_qual}
\end{figure*}

\begin{table*}[t]
\centering
\footnotesize
\setlength{\tabcolsep}{3pt}
\caption{\textbf{Geometric comparison in the extremely sparse setting ($N=4$).} CD and HD$_{95}$ are measured in meters, and time in minutes. OOD marks the out-of-distribution benchmark, whose region differs from those of the training data. GenRecon w/ ft is fine-tuned on our training data. \colorbox[HTML]{AE8FE9}{First} and \colorbox[HTML]{DAD1E9}{Second} best per column (ties share the color).}
\vspace{-10pt}
\begin{tabular}{ll|rcccr|rrccr|rrccr}
\toprule
 & & \multicolumn{5}{c|}{\textit{CARLA-bench}} & \multicolumn{5}{c|}{\textit{Bexco-bench}} & \multicolumn{5}{c}{\textit{Guizhou-bench}~\cite{liu2023deep} (OOD)} \\
\cmidrule(lr){3-7} \cmidrule(lr){8-12} \cmidrule(lr){13-17}
\textbf{Type} & \textbf{Methods} & \multicolumn{1}{c}{CD$\downarrow$} & HD$_{95}$$\downarrow$ & NC$\uparrow$ & F$_{1.0}$$\uparrow$ & \multicolumn{1}{c|}{Time} & \multicolumn{1}{c}{CD$\downarrow$} & \multicolumn{1}{c}{HD$_{95}$$\downarrow$} & NC$\uparrow$ & F$_{1.0}$$\uparrow$ & \multicolumn{1}{c|}{Time} & \multicolumn{1}{c}{CD$\downarrow$} & \multicolumn{1}{c}{HD$_{95}$$\downarrow$} & NC$\uparrow$ & F$_{1.0}$$\uparrow$ & \multicolumn{1}{c}{Time} \\
\midrule
Rec. & TSDF~\cite{Curless1996AVM} & \cellcolor[HTML]{DAD1E9}3.16 & 17.5 & 0.642 & \cellcolor[HTML]{DAD1E9}0.390 & 6.2 & 5.17 & 12.9 & 0.600 & 0.070 & 24.3 & 1.49 & 6.2 & 0.713 & 0.509 & 6.0 \\
          & Murre~\cite{guo2025multi} & 4.45 & 17.9 & 0.571 & 0.226 & 8.0 & 5.35 & 18.1 & 0.543 & 0.074 & 43.8 & 1.98 & 9.8 & 0.571 & 0.454 & 13.7 \\
          & FineRecon~\cite{stier2023finerecon} & 3.79 & 16.2 & \cellcolor[HTML]{AE8FE9}0.689 & 0.306 & 17.8 & 4.25 & 12.3 & 0.728 & 0.128 & 79.4 & 1.57 & 6.8 & \cellcolor[HTML]{AE8FE9}0.811 & 0.509 & 21.6 \\
          & PGSR~\cite{chen2024pgsr} & 6.23 & 46.2 & 0.606 & \cellcolor[HTML]{AE8FE9}0.399 & 25.4 & 22.42 & 153.7 & 0.530 & 0.111 & 54.7 & 11.32 & 52.0 & 0.546 & 0.113 & 38.1 \\
          & 2DGS~\cite{Huang2DGS2024} & 8.48 & 61.5 & 0.607 & 0.342 & 30.8 & 14.68 & 80.5 & 0.567 & 0.116 & 42.6 & 5.41 & 23.7 & 0.643 & 0.172 & 37.6 \\
          & CityGaussianV2~\cite{liu2025citygaussianv2} & 8.92 & 52.9 & 0.570 & 0.375 & 162.1 & 10.59 & 78.6 & 0.523 & 0.181 & 1435.0 & 2.52 & 18.4 & 0.717 & \cellcolor[HTML]{AE8FE9}0.645 & 673.3 \\
\cmidrule(lr){1-17}
Gen. & GenRecon~\cite{schmid2026genrecon} & 11.49 & 66.0 & 0.612 & 0.285 & 3.5 & 12.58 & 100.2 & 0.622 & 0.134 & 7.0 & 6.86 & 27.2 & 0.593 & 0.166 & 7.9 \\
          & GenRecon w/ ft~\cite{schmid2026genrecon} & 3.84 & 29.3 & 0.531 & 0.286 & 25.1 & 5.81 & 35.0 & 0.672 & 0.305 & 39.5 & 1.69 & 5.3 & 0.691 & 0.412 & 29.3 \\
          & Skyfall-GS~\cite{lee2026skyfall} & 20.24 & 65.5 & 0.532 & 0.050 & 231.6 & 21.38 & 70.6 & 0.519 & 0.068 & 156.6 & 24.45 & 72.0 & 0.517 & 0.049 & 106.1 \\
          & \textbf{\ours} & \cellcolor[HTML]{AE8FE9}2.15 & \cellcolor[HTML]{DAD1E9}9.9 & 0.677 & 0.373 & 28.8 & \cellcolor[HTML]{DAD1E9}1.43 & \cellcolor[HTML]{DAD1E9}4.0 & \cellcolor[HTML]{DAD1E9}0.748 & \cellcolor[HTML]{DAD1E9}0.481 & 59.0 & \cellcolor[HTML]{DAD1E9}1.09 & \cellcolor[HTML]{DAD1E9}3.1 & 0.766 & 0.599 & 34.3 \\
          & \textbf{\ours-Fast} & \cellcolor[HTML]{AE8FE9}2.15 & \cellcolor[HTML]{AE8FE9}8.6 & \cellcolor[HTML]{DAD1E9}0.683 & 0.352 & 15.4 & \cellcolor[HTML]{AE8FE9}1.31 & \cellcolor[HTML]{AE8FE9}3.3 & \cellcolor[HTML]{AE8FE9}0.767 & \cellcolor[HTML]{AE8FE9}0.506 & 33.1 & \cellcolor[HTML]{AE8FE9}1.05 & \cellcolor[HTML]{AE8FE9}2.9 & \cellcolor[HTML]{DAD1E9}0.793 & \cellcolor[HTML]{DAD1E9}0.620 & 19.6 \\
\bottomrule
\end{tabular}
\label{tab:main_multi_geo}
\end{table*}

\begin{table*}[t]
\centering
\footnotesize
\setlength{\tabcolsep}{3pt}
\caption{\textbf{Appearance comparison in the extremely sparse setting ($N=4$).} Appearance is measured on held-out images. KID is scaled by $10^3$, DINO denotes the DINO feature similarity, and time is measured in minutes, including texture generation. OOD marks the out-of-distribution benchmark, whose region differs from those of the training data. GenRecon w/ ft is fine-tuned on our training data. FineRecon is omitted since it reconstructs only geometry. \colorbox[HTML]{AE8FE9}{First} and \colorbox[HTML]{DAD1E9}{Second} best per column (ties share the color).}
\vspace{-10pt}
\begin{tabular}{ll|cccrcr|cccrcr}
\toprule
 & & \multicolumn{6}{c|}{\textit{Bexco-bench}} & \multicolumn{6}{c}{\textit{Guizhou-bench}~\cite{liu2023deep} (OOD)} \\
\cmidrule(lr){3-8} \cmidrule(lr){9-14}
\textbf{Type} & \textbf{Methods} & PSNR$\uparrow$ & SSIM$\uparrow$ & LPIPS$\downarrow$ & \multicolumn{1}{c}{KID$\downarrow$} & DINO$\uparrow$ & \multicolumn{1}{c|}{Time} & PSNR$\uparrow$ & SSIM$\uparrow$ & LPIPS$\downarrow$ & \multicolumn{1}{c}{KID$\downarrow$} & DINO$\uparrow$ & \multicolumn{1}{c}{Time} \\
\midrule
Rec. & TSDF~\cite{Curless1996AVM} & 12.37 & 0.215 & 0.641 & 148.46 & 0.423 & 24.3 & 16.43 & 0.445 & 0.535 & 101.17 & 0.685 & 6.0 \\
          & Murre~\cite{guo2025multi} & 11.50 & 0.178 & 0.660 & 179.45 & 0.332 & 43.8 & 15.61 & 0.378 & 0.586 & 154.97 & 0.603 & 13.7 \\
          & PGSR~\cite{chen2024pgsr} & 11.54 & 0.149 & 0.681 & 226.57 & 0.127 & 54.7 & 10.39 & 0.156 & 0.707 & 320.91 & 0.180 & 38.1 \\
          & 2DGS~\cite{Huang2DGS2024} & 13.51 & 0.254 & 0.670 & 230.54 & 0.133 & 42.6 & 15.28 & 0.377 & 0.607 & 201.85 & 0.390 & 37.6 \\
          & CityGaussianV2~\cite{liu2025citygaussianv2} & 13.03 & 0.223 & 0.663 & 192.75 & 0.179 & 1435.0 & \cellcolor[HTML]{AE8FE9}19.49 & \cellcolor[HTML]{AE8FE9}0.639 & \cellcolor[HTML]{AE8FE9}0.430 & 66.25 & \cellcolor[HTML]{DAD1E9}0.740 & 673.3 \\
\cmidrule(lr){1-14}
Gen. & GenRecon~\cite{schmid2026genrecon} & 11.89 & 0.287 & 0.720 & 108.51 & 0.247 & 7.0 & 12.77 & 0.354 & 0.639 & 151.74 & 0.422 & 7.9 \\
          & GenRecon w/ ft~\cite{schmid2026genrecon} & 10.88 & 0.217 & 0.629 & 72.61 & 0.518 & 39.5 & 12.65 & 0.298 & 0.587 & 69.64 & 0.642 & 29.3 \\
          & Skyfall-GS~\cite{lee2026skyfall} & 10.68 & 0.182 & 0.698 & 198.21 & 0.125 & 156.6 & 12.56 & 0.247 & 0.704 & 295.29 & 0.127 & 106.1 \\
            & \textbf{\ours} & 14.90 & 0.310 & 0.549 & 71.09 & 0.551 & 59.0 & 13.50 & 0.367 & 0.528 & 74.04 & 0.623 & 34.3 \\
          & \textbf{+TexOpt} & 15.02 & 0.306 & \cellcolor[HTML]{DAD1E9}0.466 & \cellcolor[HTML]{DAD1E9}31.27 & \cellcolor[HTML]{DAD1E9}0.715 & 99.1 & 17.21 & 0.481 & 0.450 & \cellcolor[HTML]{DAD1E9}50.49 & 0.725 & 47.7 \\
           & \textbf{\ours-Fast} & \cellcolor[HTML]{AE8FE9}15.43 & \cellcolor[HTML]{AE8FE9}0.332 & 0.554 & 117.25 & 0.489 & 33.1 & 13.74 & 0.398 & 0.546 & 105.09 & 0.606 & 19.6 \\
           & \textbf{+TexOpt} & \cellcolor[HTML]{DAD1E9}15.16 & \cellcolor[HTML]{DAD1E9}0.313 & \cellcolor[HTML]{AE8FE9}0.458 & \cellcolor[HTML]{AE8FE9}27.17 & \cellcolor[HTML]{AE8FE9}0.740 & 72.5 & \cellcolor[HTML]{DAD1E9}17.46 & \cellcolor[HTML]{DAD1E9}0.496 & \cellcolor[HTML]{DAD1E9}0.438 & \cellcolor[HTML]{AE8FE9}37.84 & \cellcolor[HTML]{AE8FE9}0.751 & 32.3 \\
\bottomrule
\end{tabular}
\label{tab:main_multi_app}\vspace{-10pt}
\end{table*}

\subsection{Setup}
\paragrapht{Implementation details.}
We fine-tune \ours from the pretrained TRELLIS.2~\cite{xiang2026native}.
We fully fine-tune the voxel model for $45$k iterations, splitting its $B = 30$ blocks into $B_{\mathrm{enc}} = 26$ encoder blocks and $B_{\mathrm{dec}} = 4$ decoder blocks with $r_{\max} = 0.4$, and fine-tune the mesh and texture models with LoRA~\cite{hu2022lora} for $35$k and $45$k iterations, respectively, all at a batch size of $64$ on 8 NVIDIA H100 GPUs.
Each training chunk is paired with $1$ to $16$ input views (\cref{suppl_sec:dataset_pairing}) and voxelized at $N_{\mathrm{occ}} = 64$, with its voxel-model latent at $N_{\mathrm{lat}} = 16$.
The images are used at a resolution of $756 \times 504$ with camera poses given by the rendering setup for synthetic data and by aerotriangulation for real data (\cref{suppl_sec:dataset}), and their metric depth is estimated by Depth Anything 3 (DA3)~\cite{lin2026depth} with these poses.
\ours-Fast distills each model of \ours to $3$ sampling steps following \citet{meng2023distillation} (\cref{suppl_sec:impl}), and the +TexOpt variants apply the texture post-processing (\cref{sec:method_texture}) to \ours and \ours-Fast, respectively.
We provide the full configuration in~\cref{suppl_sec:impl}.

\paragrapht{Datasets.}
We train \ours on aerial images paired with city meshes (\cref{fig:dataset,tab:supple_dataset_stats}).
The real data consists of $116{,}374$ aerial photographs captured over major areas of South Korea.
Their meshes are reconstructed by photogrammetry from a denser set of images than the one used for training and then edited manually (\cref{suppl_sec:dataset_real}).
Since these meshes contain reconstruction noise and are not perfectly aligned with the images, we add synthetic data rendered from two public city models, CARLA~\cite{dosovitskiy2017carla} and Open3Dhk~\cite{landsd_3dvm_tile}, whose image--mesh pairs are perfectly aligned (\cref{suppl_sec:dataset_synth}).
Since the CARLA meshes are untextured, we use them only to train the voxel and mesh models.

\paragrapht{Benchmarks.}
We evaluate on three cities not used for training, namely CARLA Town10HD~\cite{dosovitskiy2017carla}, Bexco from our real data, and area3 of WHU-OMVS~\cite{liu2023deep}, which we refer to as \textit{CARLA-bench}, \textit{Bexco-bench}, and \textit{Guizhou-bench}, respectively (\cref{tab:supple_bench_stats}).
\textit{Guizhou-bench}, from a separate dataset, serves as an out-of-distribution (OOD) benchmark.
Each chunk is given $N = 4$ and $16$ input views in the \textit{extremely sparse} and \textit{sparse} settings, respectively (\cref{suppl_sec:eval_bench}).

\paragrapht{Baselines.}
The reconstruction-based baselines are TSDF fusion~\cite{Curless1996AVM} of the DA3 depth maps, Murre~\cite{guo2025multi}, FineRecon~\cite{stier2023finerecon}, 2DGS~\cite{Huang2DGS2024}, PGSR~\cite{chen2024pgsr}, and CityGaussianV2~\cite{liu2025citygaussianv2}.
The generation-based baselines are GenRecon~\cite{schmid2026genrecon}, GenRecon fine-tuned on our data, and Skyfall-GS~\cite{lee2026skyfall}.
\citet{lee2026scaling} is not included, as its code is not publicly available.
\ours and GenRecon w/ ft use the same $N$ views per chunk.
The reconstruction-based baselines and Skyfall-GS pool these views across chunks.
By default, the released GenRecon samples $32$ views per scene from this pool (\cref{suppl_sec:baselines}).

\paragrapht{Metrics.} For geometry, we crop the predicted and ground-truth meshes into non-overlapping $200\,\mathrm{m} \times 200\,\mathrm{m}$ tiles with unbounded height, compute the Chamfer distance (CD), the 95th-percentile Hausdorff distance (HD$_{95}$), normal consistency (NC)~\cite{mescheder2019occupancy}, and the F-score at $1.0\,\mathrm{m}$ (F$_{1.0}$) between points sampled on each pair of tiles, and average them over the tiles.
For appearance, we render the mesh of the entire city from the cameras of $300$ held-out images that are not used as inputs and compute PSNR, SSIM~\cite{ssim}, LPIPS~\cite{zhang2018unreasonable}, KID~\cite{bińkowski2018demystifying}, and DINO feature similarity, rendering regions outside the predicted surfaces black (\cref{suppl_sec:eval_metric}).
\textit{CARLA-bench} is untextured, so we evaluate appearance only on \textit{Bexco-bench} and \textit{Guizhou-bench}.
Time is the wall-clock time to produce the mesh of the entire city on a single NVIDIA H100 GPU, including remeshing (\cref{suppl_sec:runtime}).

\begin{figure*}[t]
    \centering
    \includegraphics[width=\textwidth]{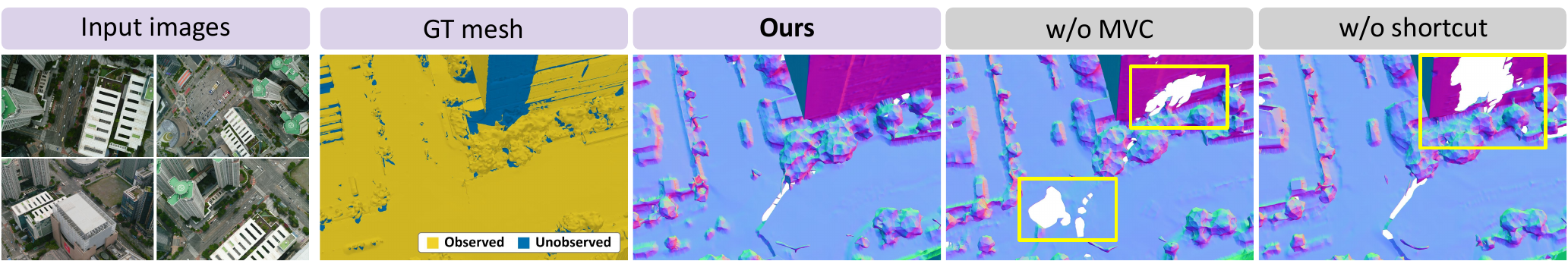}
    \caption{\textbf{Effect of Masked Voxel Completion on unobserved regions.} Both ablations lose geometry behind tall buildings. Panels show the inputs, GT visibility (observed in yellow, unobserved in blue), \ours, w/o MVC, and w/o shortcut.}
    \label{fig:ablation}\vspace{-10pt}
\end{figure*}

\subsection{Quantitative results}
In the \textit{extremely sparse} setting (\cref{tab:main_multi_geo}), \ours and \ours-Fast achieve the lowest CD and HD$_{95}$ on all three cities, including the out-of-distribution \textit{Guizhou-bench}.
Their NC and F$_{1.0}$ are the highest on \textit{Bexco-bench}, but not on the other two cities.
GenRecon w/ ft still has a higher CD than ours on all cities, so the training data alone does not account for the gain.
For appearance (\cref{tab:main_multi_app}), \ours outperforms all baselines on all five metrics on \textit{Bexco-bench} even without texture post-processing, and \ours-Fast does so with it.
On \textit{Guizhou-bench}, CityGaussianV2 gives the best PSNR, SSIM, and LPIPS, while \ours-Fast+TexOpt gives the best KID and DINO feature similarity in $5\%$ of the runtime of CityGaussianV2.
Without texture post-processing, \ours has a lower PSNR and SSIM than most reconstruction-based methods on this benchmark despite a lower CD and HD$_{95}$ than all baselines, and texture post-processing raises its PSNR from $13.50$ to $17.21$\,dB, suggesting that the generated textures limit its appearance there.
For runtime, \ours-Fast runs $1.2$--$2.0\times$ faster than 2DGS and $10$--$43\times$ faster than CityGaussianV2.
Its speedup over \ours is smaller than the reduction in sampling steps, since decoding and remeshing dominate its runtime (\cref{tab:supple_runtime}).
With $N=16$ input views, \ours-Fast achieves the lowest CD and HD$_{95}$ on all three benchmarks, tying GenRecon w/ ft on HD$_{95}$ on \textit{CARLA-bench} (\cref{tab:supple_multi_16_geo} for geometry and \cref{tab:supple_multi_16_app} for appearance).

\subsection{Qualitative results}
\cref{fig:main_qual} compares the meshes in the \textit{extremely sparse} setting.
The Gaussian-based methods~\cite{chen2024pgsr, Huang2DGS2024, liu2025citygaussianv2} yield blurry and distorted geometry, since only a few views constrain each surface.
GenRecon generates buildings whose shapes and layout do not match the input views, Skyfall-GS loses the building structure, and neither reproduces the textures of the input images.
On \textit{Bexco-bench}, \ours preserves the curved walkway that connects the two buildings. Both ends meet the buildings at the locations visible in the aerial images, and the walkway remains distinct from the road below.
On \textit{Guizhou-bench}, the generated mesh follows the row of apartment buildings along the street, preserving the differences in height between the towers and the lower buildings in front. The surface normals in the insets show the rooflines and the corners where adjacent facades meet.

\begin{figure}[t]
    \centering
    \includegraphics[width=\linewidth]{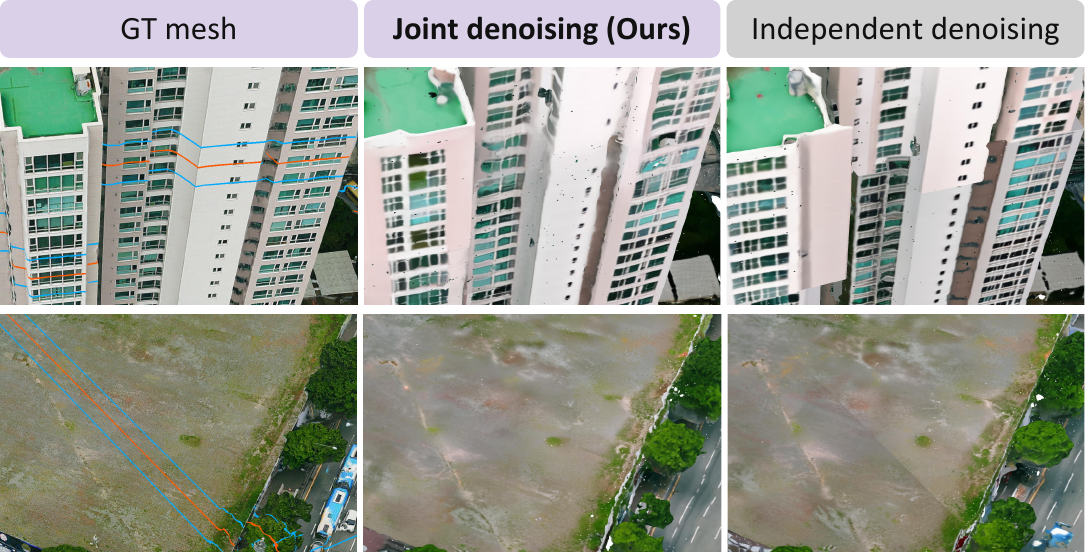}
    \caption{\textbf{Chunk boundaries.} Joint denoising improves the alignment of geometry and texture across chunk boundaries. Independent denoising leaves offsets in building facades and visible seams in ground textures (\cref{fig:supple_chunk_boundary}).}
    \label{fig:chunk_boundaries}
\end{figure}

At chunk boundaries, joint denoising keeps neighboring facade surfaces aligned and preserves the paving pattern across the seam (\cref{fig:chunk_boundaries}).

\subsection{Ablation studies}
\paragrapht{Setup.}
We train all variants, including \ours, for $20$k (voxel) and $10$k (mesh and texture) iterations at a batch size of $16$.
We evaluate them in the \textit{extremely sparse} setting ($N = 4$) on \textit{Bexco-bench} and report geometry on all, observed, and unobserved regions (\cref{suppl_sec:eval_obs}).

\paragrapht{Main components.}
\cref{tab:ablation_main} removes one component at a time from the full model.
Removing the semantic condition degrades the geometry and appearance the most.
Removing MVC degrades the geometry in all regions.
Removing the geometric condition lowers the overall and observed CD but raises the overall HD$_{95}$ and the unobserved CD.
The geometric condition reduces large geometric deviations and improves the completion of unobserved regions, but errors in the estimated depth likely shift observed surfaces.

\paragrapht{Masked Voxel Completion.}
In~\cref{tab:ablation_design}, a smaller or larger $r_{\max}$, a fixed mask ratio, and an even split of the encoder and decoder blocks all raise the overall CD.
Removing the shortcut degrades the unobserved regions, and a shortcut that feeds only the noisy latent, as in MDTv2~\cite{gao2023mdtv2}, does not recover them. Feeding the geometric condition improves the unobserved regions and the HD$_{95}$ at a small cost in the CD on observed and all regions.
\cref{fig:ablation} shows a scene with unobserved regions. Without MVC or its shortcut, the geometry collapses behind tall buildings. Qualitative results of the other ablations are in \cref{suppl_sec:ablation_qual}.

\paragrapht{Multi-level features.}
In \cref{tab:ablation_main}, removing multi-level features barely changes PSNR and LPIPS, while SSIM drops from $0.291$ to $0.285$ (\cref{tab:supple_ablation_main_std}).
The difference is clearer in \cref{fig:supple_ablation_qual_texture}, where multi-level features retain the ground block patterns and facade colors that the final layer loses.

\begin{table}[t]
    \centering
    \footnotesize
    \caption{\textbf{Ablation of the main components.} All variants are evaluated in the \textit{extremely sparse} setting. Geometry is evaluated on all, observed, and unobserved regions (CD and HD$_{95}$ in meters), and appearance without texture post-processing. w/o MVC removes both the masking and the shortcut. w/o multi-level feat. changes only the texture model, so its geometry is that of \ours.}\vspace{-10pt}
    \setlength{\tabcolsep}{2pt}
    \resizebox{\columnwidth}{!}{%
    \begin{tabular}{lcccccccc}
        \toprule
        & \multicolumn{2}{c}{All}
        & \multicolumn{2}{c}{Observed}
        & \multicolumn{2}{c}{Unobserved}
        & \multicolumn{2}{c}{Appearance} \\
        \cmidrule(lr){2-3}
        \cmidrule(lr){4-5}
        \cmidrule(lr){6-7}
        \cmidrule(lr){8-9}
        Variant
        & CD$\downarrow$ & HD$_{95}\!\downarrow$
        & CD$\downarrow$ & HD$_{95}\!\downarrow$
        & CD$\downarrow$ & HD$_{95}\!\downarrow$
        & PSNR$\uparrow$ & LPIPS$\downarrow$ \\
        \midrule
        \textbf{\ours}
            & 1.553 & \textbf{3.80} & 1.477 & \textbf{3.34} & \textbf{1.791} & \textbf{6.49} & 12.75 & \textbf{0.607} \\
        w/o geo. cond.
            & \textbf{1.466} & 4.16 & \textbf{1.347} & 3.46 & 1.850 & 7.01 & \textbf{12.77} & 0.608 \\
        w/o sem. cond.
            & 2.547 & 7.11 & 2.517 & 6.67 & 2.642 & 9.16 & 10.76 & 0.656 \\
        w/o MVC
            & 1.738 & 4.38 & 1.676 & 3.86 & 1.928 & 7.01 & 12.66 & 0.608 \\
        w/o multi-level feat.
            & 1.553 & \textbf{3.80} & 1.477 & \textbf{3.34} & \textbf{1.791} & \textbf{6.49} & 12.73 & 0.608 \\
        \bottomrule
    \end{tabular}}
    \label{tab:ablation_main}
\end{table}

\begin{table}[t]
    \centering
    \caption{\textbf{Design choices of Masked Voxel Completion.} Each variant changes one setting of the full model ($r_{\max}=0.4$). Noise-only shortcut feeds only $\mathbf{z}_t$, as in MDTv2~\cite{gao2023mdtv2}. Same setting and units as \cref{tab:ablation_main}.}\vspace{-10pt}
    \footnotesize
    \setlength{\tabcolsep}{3pt}
    \renewcommand{\arraystretch}{0.9}
    \begin{tabular}{lcccccc}
        \toprule
           & \multicolumn{2}{c}{All}
           & \multicolumn{2}{c}{Observed}
           & \multicolumn{2}{c}{Unobserved} \\
        \cmidrule(lr){2-3} \cmidrule(lr){4-5} \cmidrule(lr){6-7}
        Variant
        & CD$\downarrow$ & HD$_{95}\!\downarrow$
        & CD$\downarrow$ & HD$_{95}\!\downarrow$
        & CD$\downarrow$ & HD$_{95}\!\downarrow$ \\
        \midrule
        \textbf{\ours}
            & 1.553 & \textbf{3.80} & 1.477 & \textbf{3.34} & \textbf{1.791} & 6.49 \\
        $r_{\max}=0.2$
            & 1.588 & 4.01 & 1.507 & 3.44 & 1.840 & 6.62 \\
        $r_{\max}=0.6$
            & 1.597 & 3.90 & 1.527 & 3.47 & 1.815 & \textbf{6.45} \\
        Fixed $r=0.4$
            & 1.631 & 4.06 & 1.567 & 3.62 & 1.826 & 6.46 \\
        $B_{\mathrm{enc}}=B_{\mathrm{dec}}=15$
            & 1.625 & 4.02 & 1.551 & 3.58 & 1.866 & 6.83 \\
        w/o shortcut
            & 1.575 & 4.25 & 1.482 & 3.52 & 1.873 & 6.81 \\
        Noise-only shortcut
            & \textbf{1.536} & 4.26 & \textbf{1.415} & 3.37 & 1.929 & 7.59 \\
        \bottomrule
    \end{tabular}\vspace{-10pt}
    \label{tab:ablation_design}
\end{table}

\section{Conclusion}
\label{sec:conclusion}
We presented \ours, which brings the prior of a 3D generative model to city mesh generation from sparse aerial views.
Its main component, Masked Voxel Completion with a geometry-anchored shortcut, trains the voxel model to complete unobserved regions behind tall buildings.
Fixed-size chunks place the geometry at metric scale, Geo-Semantic Conditioning grounds it in the input views, and multi-level image features with texture post-processing retain fine appearance details.
Joint denoising connects these local predictions across chunk boundaries, preserving the continuity of building facades and ground textures in the assembled mesh.
Without per-scene optimization, \ours outperforms reconstruction- and generation-based baselines in Chamfer distance on three unseen cities, and its distilled variant runs faster than 2DGS.

\vspace{5.35pt}
\paragrapht{Limitations.}
\ours relies on camera poses and estimated metric depth, so errors in either shift the generated geometry within each chunk. For facades or courtyards that no input view observes, several geometries fit the observations, and surface details vary across samples. Future work could estimate camera poses jointly with geometry.

\clearpage
\subsubsection*{Acknowledgments}
We would like to sincerely thank everyone at NAVER AI Lab who contributed their time, expertise, and feedback throughout this work. We are grateful to Geonmo Gu and Junho Kim for setting up the infrastructure. We also thank Hye Kyung Byun and ByoungSuk Ji for their guidance on the use of map data and metadata. Their support and collaboration are greatly appreciated.

{
    \small
    \bibliographystyle{ieeenat_fullname}
    \bibliography{main}
}

\clearpage
\renewcommand{\thesection}{\Alph{section}}
\setcounter{section}{0}
\setcounter{table}{0}
\setcounter{figure}{0}
\renewcommand{\thetable}{S\arabic{table}}
\renewcommand{\thefigure}{S\arabic{figure}}
\renewcommand{\theHtable}{S\arabic{table}}
\renewcommand{\theHfigure}{S\arabic{figure}}
\setcounter{equation}{0}
\renewcommand{\theequation}{S\arabic{equation}}
\renewcommand{\theHequation}{S\arabic{equation}}
\renewcommand{\theHsection}{S\Alph{section}}
\setcounter{topnumber}{3}
\setcounter{dbltopnumber}{3}
\setcounter{totalnumber}{5}
\renewcommand{\topfraction}{0.9}
\renewcommand{\dbltopfraction}{0.9}
\renewcommand{\textfraction}{0.07}
\renewcommand{\floatpagefraction}{0.6}
\renewcommand{\dblfloatpagefraction}{0.6}
\makeatletter
\newcommand{\subfiglabel}[2]{\begingroup\protected@edef\@currentlabel{\thefigure(#1)}\protected@edef\cref@currentlabel{\cref@currentlabel(#1)}\label{#2}\endgroup}
\makeatother
\makeatletter
\let\Supp@vtryfc\@vtryfc
\def\Supp@fpmulti{\@fptop\z@}
\def\Supp@fpsingle{\@fptop\z@\@plus1fil}
\def\@vtryfc#1{%
  \begingroup\count@\z@\def\@elt##1{\advance\count@\@ne}\@flsucceed
  \ifnum\count@>\@ne\aftergroup\Supp@fpmulti\else\aftergroup\Supp@fpsingle\fi\endgroup
  \Supp@vtryfc{#1}}
\makeatother

\maketitlesupplementary
\section*{\Large Contents}
\begin{itemize}[label={}, leftmargin=0pt, itemsep=3pt, topsep=4pt]
    \item {\textbf{\ref{suppl_sec:results}. Additional results and analyses}}
    \begin{itemize}[label={}, leftmargin=1.2em, nosep]
        \item {\ref{suppl_sec:quan}. Additional quantitative results}
        \item \ref{suppl_sec:additional_analyses}. Additional analyses
        \item \ref{suppl_sec:qual}. Additional qualitative results
        \item \ref{suppl_sec:large_area}. Large-area generation
        \item {\ref{suppl_sec:mvc_analysis}. Masked Voxel Completion in detail}
        \item \ref{suppl_sec:ablation}. Additional ablations
        \item {\ref{suppl_sec:ablation_qual}. Qualitative ablations}
    \end{itemize}
    \item {\textbf{\ref{suppl_sec:implementation}. Implementation details}}
    \begin{itemize}[label={}, leftmargin=1.2em, nosep]
        \item {\ref{suppl_sec:impl}. Model and training details}
        \item {\ref{suppl_sec:geosem}. Geo-Semantic Conditioning}
        \item {\ref{supple_sce:texture_optimization}. Texture post-processing}
        \item {\ref{suppl_sec:inference}. Inference details}
    \end{itemize}
    \item {\textbf{\ref{suppl_sec:dataset}. Training dataset}}
    \begin{itemize}[label={}, leftmargin=1.2em, nosep]
        \item {\ref{suppl_sec:dataset_real}. Real dataset}
        \item {\ref{suppl_sec:dataset_synth}. Synthetic dataset}
        \item {\ref{suppl_sec:preprocess}. Data preprocessing}
    \end{itemize}
    \item {\textbf{\ref{suppl_sec:benchmark}. Benchmark}}
    \begin{itemize}[label={}, leftmargin=1.2em, nosep]
        \item \ref{suppl_sec:eval_cities}. Evaluation cities
        \item {\ref{suppl_sec:eval_bench}. Input settings}
        \item {\ref{suppl_sec:eval_obs}. Observed and unobserved regions}
        \item \ref{suppl_sec:eval_coverage}. Unobserved surface fraction
        \item {\ref{suppl_sec:baselines}. Baseline settings}
        \item {\ref{suppl_sec:eval_metric}. Evaluation metrics}
    \end{itemize}
    \item \textbf{\ref{sec:applications}. Applications}
    \item \textbf{\ref{suppl_sec:discussion}. Discussion}
    \begin{itemize}[label={}, leftmargin=1.2em, nosep]
        \item \ref{suppl_sec:limitation}. Limitations and failure cases
        \item \ref{suppl_sec:societal}. Societal impact
    \end{itemize}
\end{itemize}

\section{Additional results and analyses}
\label{suppl_sec:results}
\subsection{Additional quantitative results}
\label{suppl_sec:quan}
\paragrapht{Results with 16 input views.}
\cref{tab:supple_multi_16_geo,tab:supple_multi_16_app} compare the methods in the sparse setting ($N = 16$).
\ours-Fast achieves the lowest CD and HD$_{95}$ on all three benchmarks, tied with GenRecon w/ ft in the HD$_{95}$ on \textit{CARLA-bench}, and \ours is second in both except for the HD$_{95}$ on \textit{CARLA-bench}.
Reconstruction-based methods achieve the highest NC and F$_{1.0}$ on \textit{CARLA-bench} and \textit{Guizhou-bench}, whereas \ours-Fast leads in both on \textit{Bexco-bench}.
In appearance, \ours-Fast achieves the highest PSNR and SSIM on \textit{Bexco-bench}, and \ours-Fast+TexOpt the best LPIPS, KID, and DINO feature similarity.
On \textit{Guizhou-bench}, CityGaussianV2 achieves the best PSNR, SSIM, LPIPS, and DINO feature similarity with $612.9$ minutes of optimization, while \ours-Fast+TexOpt achieves the best KID in $35.7$ minutes.
\begin{table*}[tp]
\centering
\footnotesize
\setlength{\tabcolsep}{3pt}
\caption{\textbf{Geometric comparison in the sparse setting ($N=16$).} CD and HD$_{95}$ are measured in meters, and time in minutes. OOD marks the out-of-distribution benchmark, whose region differs from those of the training data. GenRecon w/ ft is fine-tuned on our training data. \colorbox[HTML]{AE8FE9}{First} and \colorbox[HTML]{DAD1E9}{Second} best per column (ties share the color).}
\begin{tabular}{llrrccr|rrccr|crccr}
\toprule
 & & \multicolumn{5}{c|}{\textit{CARLA-bench}} & \multicolumn{5}{c|}{\textit{Bexco-bench}} & \multicolumn{5}{c}{\textit{Guizhou-bench}~\cite{liu2023deep} (OOD)} \\
\cmidrule(lr){3-7} \cmidrule(lr){8-12} \cmidrule(lr){13-17}
\textbf{Type} & \textbf{Methods} & \multicolumn{1}{c}{CD$\downarrow$} & \multicolumn{1}{c}{HD$_{95}$$\downarrow$} & NC$\uparrow$ & F$_{1.0}$$\uparrow$ & \multicolumn{1}{c|}{Time} & \multicolumn{1}{c}{CD$\downarrow$} & \multicolumn{1}{c}{HD$_{95}$$\downarrow$} & NC$\uparrow$ & F$_{1.0}$$\uparrow$ & \multicolumn{1}{c|}{Time} & CD$\downarrow$ & \multicolumn{1}{c}{HD$_{95}$$\downarrow$} & NC$\uparrow$ & F$_{1.0}$$\uparrow$ & \multicolumn{1}{c}{Time} \\
\midrule
Rec. & TSDF~\cite{Curless1996AVM} & 3.33 & 19.6 & 0.648 & 0.358 & 10.0 & 4.04 & 10.3 & 0.607 & 0.072 & 34.0 & 1.31 & 5.5 & 0.727 & 0.580 & 7.3 \\
         & Murre~\cite{guo2025multi} & 5.37 & 21.0 & 0.586 & 0.212 & 34.0 & 5.44 & 18.3 & 0.536 & 0.052 & 79.8 & 1.54 & 5.5 & 0.580 & 0.458 & 32.6 \\
         & FineRecon~\cite{stier2023finerecon} & 3.62 & 17.0 & \cellcolor[HTML]{AE8FE9}0.696 & 0.312 & 29.9 & 3.02 & 9.2 & 0.750 & 0.174 & 155.3 & 1.36 & 6.6 & \cellcolor[HTML]{AE8FE9}0.838 & 0.605 & 35.2 \\
         & PGSR~\cite{chen2024pgsr} & 6.92 & 51.6 & 0.623 & \cellcolor[HTML]{AE8FE9}0.446 & 25.6 & 13.29 & 125.1 & 0.573 & 0.202 & 95.6 & 2.52 & 12.6 & 0.716 & 0.473 & 38.8 \\
         & 2DGS~\cite{Huang2DGS2024} & 9.09 & 60.3 & 0.625 & 0.369 & 29.8 & 9.26 & 50.2 & 0.611 & 0.166 & 67.0 & 2.48 & 12.5 & 0.770 & 0.425 & 42.7 \\
         & CityGaussianV2~\cite{liu2025citygaussianv2} & 7.33 & 47.4 & 0.592 & \cellcolor[HTML]{DAD1E9}0.419 & 194.0 & 5.49 & 38.3 & 0.568 & 0.243 & 1185.8 & 1.10 & 7.4 & \cellcolor[HTML]{DAD1E9}0.835 & \cellcolor[HTML]{AE8FE9}0.845 & 612.9 \\
\cmidrule(lr){1-17}
Gen. & GenRecon~\cite{schmid2026genrecon} & 9.40 & 73.0 & 0.588 & 0.245 & 3.4 & 11.49 & 124.9 & 0.637 & 0.141 & 15.4 & 8.87 & 56.1 & 0.574 & 0.146 & 13.3 \\
         & GenRecon w/ ft~\cite{schmid2026genrecon} & 2.32 & \cellcolor[HTML]{AE8FE9}9.2 & 0.543 & 0.341 & 29.0 & 2.06 & 7.9 & 0.709 & 0.433 & 45.0 & 2.66 & 13.1 & 0.709 & 0.469 & 32.1 \\
         & Skyfall-GS~\cite{lee2026skyfall} & 16.94 & 61.0 & 0.530 & 0.106 & 240.7 & 10.74 & 52.5 & 0.549 & 0.167 & 186.6 & 8.72 & 33.2 & 0.561 & 0.193 & 111.0 \\
         & \textbf{\ours} & \cellcolor[HTML]{DAD1E9}2.15 & \cellcolor[HTML]{DAD1E9}10.4 & 0.680 & 0.349 & 29.3 & \cellcolor[HTML]{DAD1E9}1.16 & \cellcolor[HTML]{DAD1E9}3.4 & \cellcolor[HTML]{DAD1E9}0.771 & \cellcolor[HTML]{DAD1E9}0.588 & 61.2 & \cellcolor[HTML]{DAD1E9}0.98 & \cellcolor[HTML]{DAD1E9}2.8 & 0.785 & 0.663 & 36.1 \\
          & \textbf{\ours-Fast} & \cellcolor[HTML]{AE8FE9}2.11 & \cellcolor[HTML]{AE8FE9}9.2 & \cellcolor[HTML]{DAD1E9}0.684 & 0.343 & 17.1 & \cellcolor[HTML]{AE8FE9}1.07 & \cellcolor[HTML]{AE8FE9}2.5 & \cellcolor[HTML]{AE8FE9}0.788 & \cellcolor[HTML]{AE8FE9}0.620 & 37.3 & \cellcolor[HTML]{AE8FE9}0.95 & \cellcolor[HTML]{AE8FE9}2.6 & 0.808 & \cellcolor[HTML]{DAD1E9}0.678 & 22.4 \\

\bottomrule
\end{tabular}
\label{tab:supple_multi_16_geo}
\end{table*}

\begin{table*}[tp]
\centering
\footnotesize
\setlength{\tabcolsep}{3pt}
\caption{\textbf{Appearance comparison in the sparse setting ($N=16$).} Appearance is measured on held-out images. KID is scaled by $10^3$, DINO denotes the DINO feature similarity, and time is measured in minutes, including texture generation. OOD marks the out-of-distribution benchmark, whose region differs from those of the training data. GenRecon w/ ft is fine-tuned on our training data. FineRecon is omitted since it reconstructs only geometry. \colorbox[HTML]{AE8FE9}{First} and \colorbox[HTML]{DAD1E9}{Second} best per column (ties share the color).}
\begin{tabular}{llcccrcr|cccrcr}
\toprule
 & & \multicolumn{6}{c|}{\textit{Bexco-bench}} & \multicolumn{6}{c}{\textit{Guizhou-bench}~\cite{liu2023deep} (OOD)} \\
\cmidrule(lr){3-8} \cmidrule(lr){9-14}
\textbf{Type} & \textbf{Methods} & PSNR$\uparrow$ & SSIM$\uparrow$ & LPIPS$\downarrow$ & \multicolumn{1}{c}{KID$\downarrow$} & DINO$\uparrow$ & \multicolumn{1}{c|}{Time} & PSNR$\uparrow$ & SSIM$\uparrow$ & LPIPS$\downarrow$ & \multicolumn{1}{c}{KID$\downarrow$} & DINO$\uparrow$ & \multicolumn{1}{c}{Time} \\
\midrule
Rec. & TSDF~\cite{Curless1996AVM} & 13.42 & 0.265 & 0.630 & 142.84 & 0.456 & 34.0 & 18.81 & \cellcolor[HTML]{DAD1E9}0.547 & 0.473 & 71.08 & 0.745 & 7.3 \\
         & Murre~\cite{guo2025multi} & 11.98 & 0.195 & 0.654 & 191.96 & 0.299 & 79.8 & 17.60 & 0.477 & 0.535 & 118.04 & 0.668 & 32.6 \\
         & PGSR~\cite{chen2024pgsr} & 13.19 & 0.197 & 0.660 & 194.45 & 0.167 & 95.6 & 19.13 & 0.512 & 0.524 & 105.00 & 0.640 & 38.8 \\
         & 2DGS~\cite{Huang2DGS2024} & 14.46 & 0.276 & 0.664 & 223.96 & 0.151 & 67.0 & \cellcolor[HTML]{DAD1E9}19.65 & 0.545 & 0.508 & 110.69 & 0.629 & 42.7 \\
         & CityGaussianV2~\cite{liu2025citygaussianv2} & 14.59 & 0.287 & 0.648 & 194.35 & 0.279 & 1185.8 & \cellcolor[HTML]{AE8FE9}23.79 & \cellcolor[HTML]{AE8FE9}0.766 & \cellcolor[HTML]{AE8FE9}0.333 & 34.08 & \cellcolor[HTML]{AE8FE9}0.824 & 612.9 \\
\cmidrule(lr){1-14}
Gen. & GenRecon~\cite{schmid2026genrecon} & 12.36 & 0.297 & 0.722 & 126.48 & 0.237 & 15.4 & 13.02 & 0.359 & 0.659 & 122.50 & 0.357 & 13.3 \\
         & GenRecon w/ ft~\cite{schmid2026genrecon} & 12.39 & 0.251 & 0.587 & 49.73 & 0.590 & 45.0 & 13.05 & 0.310 & 0.574 & 69.34 & 0.670 & 32.1 \\
         & Skyfall-GS~\cite{lee2026skyfall} & 13.20 & 0.253 & 0.677 & 190.73 & 0.197 & 186.6 & 13.16 & 0.329 & 0.690 & 276.13 & 0.155 & 111.0 \\
        & \textbf{\ours} & 15.57 & 0.324 & 0.525 & 53.87 & 0.592 & 61.2 & 13.88 & 0.382 & 0.503 & 55.36 & 0.683 & 36.1 \\
          & \quad\textbf{+TexOpt} & 15.88 & 0.335 & \cellcolor[HTML]{DAD1E9}0.435 & \cellcolor[HTML]{DAD1E9}17.30 & \cellcolor[HTML]{DAD1E9}0.753 & 124.3 & 18.52 & 0.535 & 0.401 & \cellcolor[HTML]{DAD1E9}31.37 & 0.796 & 50.0 \\
         & \textbf{\ours-Fast} & \cellcolor[HTML]{AE8FE9}16.02 & \cellcolor[HTML]{AE8FE9}0.346 & 0.537 & 100.32 & 0.523 & 37.3 & 14.01 & 0.410 & 0.521 & 88.76 & 0.652 & 22.4 \\
         & \quad\textbf{+TexOpt} & \cellcolor[HTML]{DAD1E9}15.94 & \cellcolor[HTML]{DAD1E9}0.339 & \cellcolor[HTML]{AE8FE9}0.427 & \cellcolor[HTML]{AE8FE9}14.85 & \cellcolor[HTML]{AE8FE9}0.777 & 100.4 & 18.69 & 0.546 & \cellcolor[HTML]{DAD1E9}0.389 & \cellcolor[HTML]{AE8FE9}21.28 & \cellcolor[HTML]{DAD1E9}0.815 & 35.7 \\
\bottomrule
\end{tabular}
\label{tab:supple_multi_16_app}
\end{table*}

\paragrapht{Runtime breakdown.}
\label{suppl_sec:runtime}
\begin{table}[tp]
\centering
\caption{\textbf{Runtime breakdown} on \textit{Bexco-bench} in the extremely sparse setting ($N=4$), in minutes on one NVIDIA H100  as in \cref{supple:time_measurement}.}
\label{tab:supple_runtime}
\footnotesize
\setlength{\tabcolsep}{3.5pt}
\begin{tabular}{l r r}
\toprule
Stage & \ours & \ours-Fast \\
\midrule
Generation by the three models & 29.41 & 5.53 \\
Decoding, remeshing, and mesh export & 29.55 & 27.53 \\
\midrule
Total & 58.96 & 33.06 \\
\bottomrule
\end{tabular}
\end{table}

\cref{tab:supple_runtime} splits the runtime of \ours and \ours-Fast on \textit{Bexco-bench}.
Distillation reduces the generation time of the three models from $29.4$ to $5.5$ minutes, so decoding, remeshing, and mesh export, which \ours and \ours-Fast share, take most of the remaining time ($27.5$ of $33.1$ minutes).

\paragrapht{Input density.}
{\cref{fig:teaser} and \cref{sec:intro} report the input density as the number of input images per km$^2$ of the area covered by the benchmark chunks, which is $0.5719\,\mathrm{km}^2$ for \textit{Bexco-bench}. With the $757$ and $285$ images of the sparse and extremely sparse settings (\cref{tab:supple_bench_stats}), the density is $1{,}324$ and $498$ images per km$^2$, respectively. For \cref{fig:teaser}, we additionally evaluate a single-view setting ($N = 1$), in which each chunk is given only the candidate with the highest $S_{ij}$ (\cref{suppl_sec:inference}), which gives $79$ images, or $138$ per km$^2$. The numbers of 2DGS~\cite{Huang2DGS2024} in \cref{sec:intro} come from these settings. Its CD is $20.58\,\mathrm{m}$ and its PSNR $10.25\,\mathrm{dB}$ with $N = 1$, compared with $9.26\,\mathrm{m}$ and $14.46\,\mathrm{dB}$ with $N = 16$ (\cref{tab:supple_multi_16_geo,tab:supple_multi_16_app}), where its optimization takes $67.0$ minutes, or $1.95$ hours per km$^2$. The plots of \cref{fig:teaser} report the CD, PSNR, and runtime of each method on \textit{Bexco-bench} at these three densities, with the runtime measured as in \cref{suppl_sec:baselines}. In these plots, \ours and GenRecon denote \ours-Fast without texture post-processing and GenRecon w/ ft, respectively, and their values at $498$ and $1{,}324$ images per km$^2$ match Tabs.~\ref{tab:main_multi_geo}, \ref{tab:main_multi_app}, \ref{tab:supple_multi_16_geo}, and~\ref{tab:supple_multi_16_app}. For comparison, we compute the density of five aerial scenes commonly used to evaluate large-scale reconstruction~\cite{liu2024citygaussian}, two from Mill-19~\cite{turki2022mega}, two from UrbanScene3D~\cite{UrbanScene3D}, and one from MatrixCity~\cite{Li_2023_ICCV}. Their densities range from $2{,}080$ to $32{,}800$ images per km$^2$ with a median of $18{,}100$, about $14\times$ that of our sparse setting.}

\paragrapht{Accuracy and completeness.}
\cref{tab:supple_acc_comp} splits the CD of \cref{tab:main_multi_geo,tab:supple_multi_16_geo} into the accuracy and the completeness (\cref{suppl_sec:eval_metric}).
In the extremely sparse setting, \ours and \ours-Fast rank first and second in accuracy and completeness on all three benchmarks, so their lower CD comes from both fewer misplaced and fewer missing surfaces.
With $N = 16$, one of them remains the best in every column except the completeness on \textit{Guizhou-bench}, where CityGaussianV2 covers the ground truth more fully ($0.65$ \vs $0.84\,\mathrm{m}$ for \ours-Fast) but places its surfaces less accurately ($1.56$ \vs $1.05\,\mathrm{m}$).
\begin{table*}[tp]
\centering
\caption{\textbf{Accuracy and completeness} of the geometric comparisons in \cref{tab:main_multi_geo} ($N = 4$) and \cref{tab:supple_multi_16_geo} ($N = 16$). Accuracy (Acc.) is the mean distance from the predicted surface to the ground truth, and completeness (Comp.) is the mean distance from the ground truth to the predicted surface (\cref{suppl_sec:eval_metric}). The CD is the average of the two before rounding and is identical to that in \cref{tab:main_multi_geo,tab:supple_multi_16_geo}. \colorbox[HTML]{AE8FE9}{First} and \colorbox[HTML]{DAD1E9}{Second} best per column within each setting (ties share the color). All values are in meters.}
\label{tab:supple_acc_comp}
\footnotesize
\setlength{\tabcolsep}{3pt}
\begin{tabular}{@{}ll ccc ccc ccc@{}}
\toprule
 & & \multicolumn{3}{c}{\textit{CARLA-bench}} & \multicolumn{3}{c}{\textit{Bexco-bench}} & \multicolumn{3}{c}{\textit{Guizhou-bench}~\cite{liu2023deep} (OOD)} \\
\cmidrule(lr){3-5} \cmidrule(lr){6-8} \cmidrule(lr){9-11}
\textbf{Type} & \textbf{Methods} & Acc.$\downarrow$ & Comp.$\downarrow$ & CD$\downarrow$ & Acc.$\downarrow$ & Comp.$\downarrow$ & CD$\downarrow$ & Acc.$\downarrow$ & Comp.$\downarrow$ & CD$\downarrow$ \\
\midrule
\multicolumn{11}{@{}l}{\textit{Extremely sparse ($N = 4$)}} \\
Rec. & TSDF~\cite{Curless1996AVM} & 2.98 & 3.33 & \cellcolor[HTML]{DAD1E9}3.16 & 5.12 & 5.23 & 5.17 & 1.68 & 1.29 & 1.49 \\
 & Murre~\cite{guo2025multi} & 3.53 & 5.38 & 4.45 & 4.59 & 6.12 & 5.35 & 2.30 & 1.66 & 1.98 \\
 & FineRecon~\cite{stier2023finerecon} & 3.49 & 4.08 & 3.79 & 4.99 & 3.51 & 4.25 & 1.92 & 1.22 & 1.57 \\
 & PGSR~\cite{chen2024pgsr} & 8.57 & 3.90 & 6.23 & 40.85 & 3.98 & 22.42 & 18.77 & 3.88 & 11.32 \\
 & 2DGS~\cite{Huang2DGS2024} & 11.79 & 5.17 & 8.48 & 23.01 & 6.36 & 14.68 & 7.35 & 3.47 & 5.41 \\
 & CityGaussianV2~\cite{liu2025citygaussianv2} & 13.56 & 4.29 & 8.92 & 18.77 & \cellcolor[HTML]{DAD1E9}2.41 & 10.59 & 3.97 & 1.06 & 2.52 \\
\cmidrule(lr){1-11}
Gen. & GenRecon~\cite{schmid2026genrecon} & 7.54 & 15.44 & 11.49 & 19.04 & 6.12 & 12.58 & 8.59 & 5.13 & 6.86 \\
 & GenRecon w/ ft~\cite{schmid2026genrecon} & 4.95 & 2.73 & 3.84 & 6.68 & 4.95 & 5.81 & 1.94 & 1.44 & 1.69 \\
 & Skyfall-GS~\cite{lee2026skyfall} & 14.36 & 26.12 & 20.24 & 21.71 & 21.05 & 21.38 & 31.93 & 16.96 & 24.45 \\
 & \textbf{\ours} & \cellcolor[HTML]{DAD1E9}2.78 & \cellcolor[HTML]{AE8FE9}1.51 & \cellcolor[HTML]{AE8FE9}2.15 & \cellcolor[HTML]{DAD1E9}1.53 & \cellcolor[HTML]{AE8FE9}1.32 & \cellcolor[HTML]{DAD1E9}1.43 & \cellcolor[HTML]{DAD1E9}1.20 & \cellcolor[HTML]{DAD1E9}0.98 & \cellcolor[HTML]{DAD1E9}1.09 \\
 & \textbf{\ours-Fast} & \cellcolor[HTML]{AE8FE9}2.65 & \cellcolor[HTML]{DAD1E9}1.65 & \cellcolor[HTML]{AE8FE9}2.15 & \cellcolor[HTML]{AE8FE9}1.29 & \cellcolor[HTML]{AE8FE9}1.32 & \cellcolor[HTML]{AE8FE9}1.31 & \cellcolor[HTML]{AE8FE9}1.15 & \cellcolor[HTML]{AE8FE9}0.96 & \cellcolor[HTML]{AE8FE9}1.05 \\
\midrule
\multicolumn{11}{@{}l}{\textit{Sparse ($N = 16$)}} \\
Rec. & TSDF~\cite{Curless1996AVM} & 3.43 & 3.23 & 3.33 & 3.82 & 4.25 & 4.04 & 1.53 & 1.10 & 1.31 \\
 & Murre~\cite{guo2025multi} & 3.74 & 7.00 & 5.37 & 4.27 & 6.62 & 5.44 & 1.76 & 1.32 & 1.54 \\
 & FineRecon~\cite{stier2023finerecon} & 3.43 & 3.81 & 3.62 & 3.56 & 2.49 & 3.02 & 1.80 & 0.92 & 1.36 \\
 & PGSR~\cite{chen2024pgsr} & 9.03 & 4.81 & 6.92 & 24.40 & 2.19 & 13.29 & 3.22 & 1.82 & 2.52 \\
 & 2DGS~\cite{Huang2DGS2024} & 13.39 & 4.79 & 9.09 & 14.06 & 4.46 & 9.26 & 3.00 & 1.95 & 2.48 \\
 & CityGaussianV2~\cite{liu2025citygaussianv2} & 11.19 & 3.47 & 7.33 & 9.30 & 1.68 & 5.49 & 1.56 & \cellcolor[HTML]{AE8FE9}0.65 & 1.10 \\
\cmidrule(lr){1-11}
Gen. & GenRecon~\cite{schmid2026genrecon} & 15.48 & 3.32 & 9.40 & 19.46 & 3.51 & 11.49 & 12.10 & 5.64 & 8.87 \\
 & GenRecon w/ ft~\cite{schmid2026genrecon} & \cellcolor[HTML]{DAD1E9}2.66 & 1.99 & 2.32 & 2.26 & 1.85 & 2.06 & 4.11 & 1.21 & 2.66 \\
 & Skyfall-GS~\cite{lee2026skyfall} & 14.83 & 19.05 & 16.94 & 13.02 & 8.46 & 10.74 & 10.91 & 6.54 & 8.72 \\
 & \textbf{\ours} & 2.78 & \cellcolor[HTML]{AE8FE9}1.52 & \cellcolor[HTML]{DAD1E9}2.15 & \cellcolor[HTML]{DAD1E9}1.23 & \cellcolor[HTML]{DAD1E9}1.09 & \cellcolor[HTML]{DAD1E9}1.16 & \cellcolor[HTML]{DAD1E9}1.09 & 0.87 & \cellcolor[HTML]{DAD1E9}0.98 \\
 & \textbf{\ours-Fast} & \cellcolor[HTML]{AE8FE9}2.65 & \cellcolor[HTML]{DAD1E9}1.58 & \cellcolor[HTML]{AE8FE9}2.11 & \cellcolor[HTML]{AE8FE9}1.06 & \cellcolor[HTML]{AE8FE9}1.07 & \cellcolor[HTML]{AE8FE9}1.07 & \cellcolor[HTML]{AE8FE9}1.05 & \cellcolor[HTML]{DAD1E9}0.84 & \cellcolor[HTML]{AE8FE9}0.95 \\
\bottomrule
\end{tabular}
\end{table*}

\begin{figure*}[tp]
    \centering
    \includegraphics[width=\linewidth]{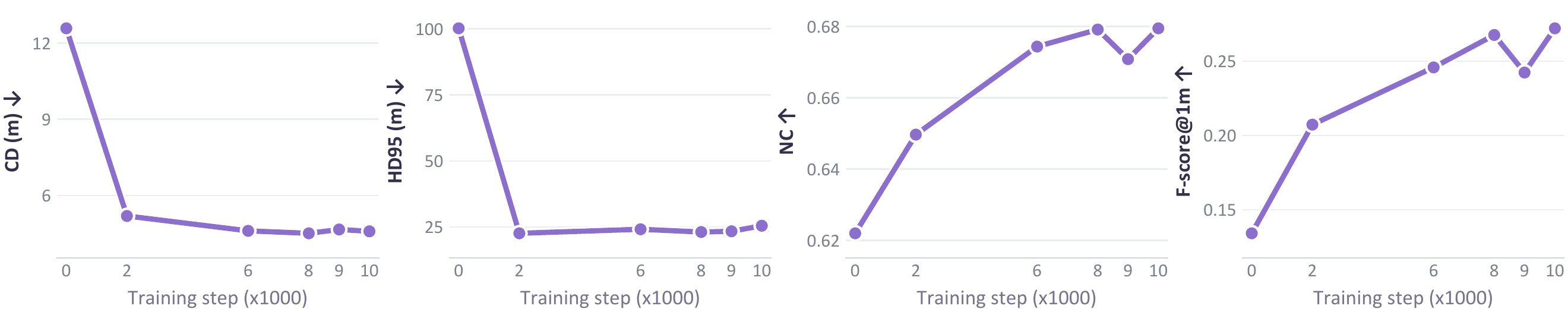}
    \caption{\textbf{Training budget of GenRecon.} CD, HD$_{95}$, NC, and F$_{1.0}$ of GenRecon w/ ft at intermediate fine-tuning iterations, evaluated on our validation set. The CD and HD$_{95}$ change little after $6$k iterations.}
    \label{fig:suppl_genrecon_budget}
\end{figure*}

\paragrapht{Training budget of GenRecon.}
We fine-tune GenRecon~\cite{schmid2026genrecon} from its released checkpoints for $10$k iterations with the same batch size as our method (\cref{suppl_sec:baselines}).
\cref{fig:suppl_genrecon_budget} reports the geometry of GenRecon w/ ft at intermediate checkpoints, evaluated on the validation set (\cref{suppl_sec:dataset}) rather than on the benchmarks.
The CD and HD$_{95}$ drop sharply within the first $2$k iterations and change little after $6$k iterations, while the NC and F$_{1.0}$ vary by at most $0.01$ and $0.03$, respectively, over the last three checkpoints.
GenRecon w/ ft converges quickly since its released checkpoints are already fine-tuned on indoor scene data, so the fine-tuning only adapts them to our data. So, the gap in the main tables does not come from stopping it early.

\subsection{Additional analyses}
\label{suppl_sec:additional_analyses}
\subsubsection{Effect of depth errors}
\label{suppl_sec:robustness}
\paragrapht{Analysis setup.}
\ours builds the geometric condition from the metric depth estimated by DA3~\cite{lin2026depth}. We study how errors in this input depth affect its performance.
On \textit{CARLA-bench} and \textit{Guizhou-bench}, which provide the ground-truth depth, we vary the input depth from the ground truth to DA3 with amplified errors by interpolating and extrapolating between the two,
\begin{equation}
  \mathbf{D}_\alpha = \mathbf{D}_{\mathrm{GT}} + \alpha\,(\mathbf{D}_{\mathrm{DA3}} - \mathbf{D}_{\mathrm{GT}}),
  \label{eq:supple_depth_alpha}
\end{equation}
where $\alpha = 0$ gives the ground-truth depth, $\alpha = 1$ the DA3 depth, and $\alpha = 1.5$ and $2$ amplify the error of DA3 while keeping its spatial pattern.
Since \textit{Bexco-bench} does not provide ground-truth depth, we use the depth rendered from its ground-truth mesh as $\mathbf{D}_{\mathrm{GT}}$, and refer to it as the accurate depth.
We use the models of the ablation study (\cref{tab:ablation_main}), and all other settings, including the chunks and input views, follow the extremely sparse setting ($N = 4$), so only the input depth changes.
We measure the depth error as the fraction of input pixels whose 3D point deviates from that of the ground-truth depth by more than one voxel ($1.5625\,\mathrm{m}$).

\paragrapht{Robustness to depth errors.}
\label{suppl_sec:depth_robustness}
On \textit{CARLA-bench} and \textit{Guizhou-bench}, we compare \ours with TSDF fusion~\cite{Curless1996AVM} of the same depth maps (\cref{suppl_sec:baselines}), which reconstructs the surfaces directly from the depth.
\cref{fig:supple_robustness_a} shows the CD as the depth error grows.
From $\alpha = 0$ to $2$, the mean CD of \ours over three sampling seeds changes little, from $2.08$ to $2.15\,\mathrm{m}$ ($+3.3\%$) on \textit{CARLA-bench} and from $1.25$ to $1.32\,\mathrm{m}$ ($+6.0\%$) on \textit{Guizhou-bench}, whereas that of TSDF fusion rises from $2.52$ to $3.21\,\mathrm{m}$ ($+27.2\%$) and from $0.72$ to $2.49\,\mathrm{m}$ ($+247.4\%$), respectively.
Over this interval, the mean CD of \ours increases less than that of TSDF fusion in all $13$ evaluation tiles ($4$ on \textit{CARLA-bench} and $9$ on \textit{Guizhou-bench}; \cref{suppl_sec:eval_metric}).
With the ground-truth depth, TSDF fusion gives a lower CD than \ours on \textit{Guizhou-bench}, but \ours gives a lower CD in all tested settings with the DA3 depth or its amplified errors ($\alpha \in \{1, 1.5, 2\}$) on both benchmarks.
These results show that \ours is less sensitive to the tested depth errors than TSDF fusion of the same depth, while achieving a lower CD with the DA3 depth on both benchmarks.

\paragrapht{Gain of the geometric condition.}
\label{suppl_sec:cgeo_gain}
In \cref{tab:ablation_main}, removing the geometric condition lowers the observed CD on \textit{Bexco-bench}, although it raises the unobserved CD and the overall HD$_{95}$.
We examine whether this comes from errors in the DA3 depth from which the condition is built.

To measure the gain of the geometric condition, we first run the model trained without it (\cref{tab:ablation_main}) and then measure how much the model with the condition reduces the CD and HD$_{95}$ relative to this model.
Since the generation depends on the random seed, we run both models with the same three sampling seeds, compute the gain for each seed, and report the mean and standard deviation of the three gains.
For the model with the geometric condition, we build the condition from each depth input $\mathbf{D}_\alpha$, from the ground-truth or accurate depth ($\alpha = 0$) to the amplified DA3 errors ($\alpha = 2$), on all three benchmarks, while the result of the model without the condition does not change with the depth input.

With the accurate depth ($\alpha = 0$), the geometric condition no longer raises the observed CD on \textit{Bexco-bench} (gain of $+0.6\%$, compared with $-9.7\%$ with the DA3 depth at $\alpha = 1$; \cref{fig:supple_robustness_b}), which suggests that the cost in \cref{tab:ablation_main} comes from the errors of DA3.
On all three benchmarks, the condition improves the unobserved CD and the overall HD$_{95}$ on average with both the accurate and the DA3 depth.
With DA3 on \textit{Bexco-bench}, these gains are $3.0\%$ and $8.4\%$, although the gain in the unobserved CD is within one standard deviation over the seeds ($5.4\%$), as in \cref{suppl_sec:ablation}.
These two gains generally shrink as the depth error grows. They stay positive on average at every depth level on \textit{CARLA-bench}, but at $\alpha = 2$ the unobserved CD gain turns slightly negative on \textit{Guizhou-bench}, and both gains become negative on \textit{Bexco-bench} ($-4.9\%$ and $-15.6\%$).
In short, the geometric condition helps complete unobserved regions and avoid large errors when the input depth is at least as accurate as DA3, while its effect on observed surfaces varies across benchmarks.
\begin{figure*}[tp]
    \centering
    \begin{minipage}[b]{0.392\textwidth}
        \centering
        \includegraphics[width=\linewidth]{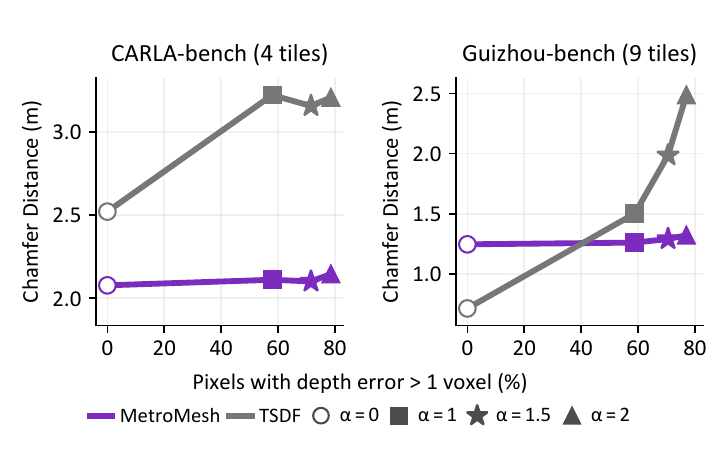}\\[2pt]
        {\small (a) Robustness to depth errors}
    \end{minipage}\hfill
    \begin{minipage}[b]{0.588\textwidth}
        \centering
        \includegraphics[width=\linewidth]{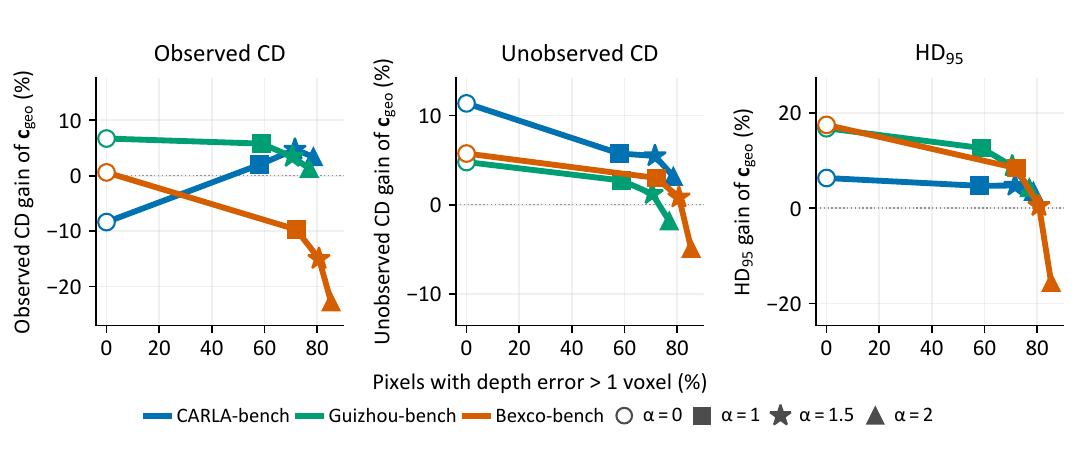}\\[2pt]
        {\small (b) Gain of the geometric condition}
    \end{minipage}
    \caption{\textbf{Effect of depth errors.} (a) The CD of \ours changes little as the depth error grows, whereas that of TSDF fusion of the same depth rises with it. (b) On \textit{Bexco-bench}, the geometric condition no longer raises the observed CD with the accurate depth ($\alpha = 0$), and on average it improves the unobserved CD and the overall HD$_{95}$ with both the accurate and the DA3 depth ($\alpha = 0$ and $1$). The input depth is interpolated and extrapolated between the ground truth ($\alpha = 0$, hollow markers) and DA3 ($\alpha = 1$) by \cref{eq:supple_depth_alpha}, and $\alpha > 1$ amplifies the error of DA3. On \textit{Bexco-bench}, which does not provide ground-truth depth, the depth rendered from the ground-truth mesh serves as the ground truth. The x-axis is the fraction of input pixels whose depth error exceeds one voxel ($1.5625\,\mathrm{m}$). Both panels use the extremely sparse setting ($N = 4$), and points show the mean over three sampling seeds. In (a), the CD is averaged over the evaluation tiles. The CDs are computed with the ground-truth points labeled for the observed and unobserved regions (\cref{suppl_sec:eval_obs}), which differ from the points sampled for \cref{tab:main_multi_geo} in their sampling and the handling of tile boundaries, so the values differ slightly from that table, \eg, $3.22$ \vs $3.16\,\mathrm{m}$ for TSDF fusion with the DA3 depth on \textit{CARLA-bench}. In (b), the gain is the relative reduction in CD or HD$_{95}$ from the model without the geometric condition, computed for each seed.}
    \label{fig:supple_robustness}\subfiglabel{a}{fig:supple_robustness_a}\subfiglabel{b}{fig:supple_robustness_b}
\end{figure*}

\subsubsection{Perception--distortion tradeoff of distillation}
\label{sec:supp_distill_tradeoff}
\ours-Fast attains lower or equal CD~\cite{fan2017point}, lower HD$_{95}$~\cite{huttenlocher1993hausdorff}, and higher PSNR and SSIM~\cite{ssim} than \ours, yet higher LPIPS~\cite{zhang2018unreasonable} and KID~\cite{bińkowski2018demystifying} and a lower DINO feature similarity~\cite{oquab2024dinov2} (Tabs.~\ref{tab:main_multi_geo}, \ref{tab:main_multi_app}, \ref{tab:supple_multi_16_geo}, and~\ref{tab:supple_multi_16_app}).
We attribute this to the perception--distortion tradeoff~\cite{blau2018perception, freirich2021theory}. In general, no estimator can simultaneously minimize its expected distance to the single ground truth and its divergence from the data distribution.
Fewer sampling steps move the model toward the distortion end of this tradeoff.
Under the flow parameterization of \cref{sec:preliminary}, the optimal velocity given the conditions $\mathbf{c}$ is $\mathbb{E}[\boldsymbol{\epsilon} - \mathbf{z} \mid \mathbf{z}_t, \mathbf{c}]$.
At $t = 1$, $\mathbf{z}_1 = \boldsymbol{\epsilon}$ is independent of $\mathbf{z}$, so this velocity equals $\mathbf{z}_1 - \mathbb{E}[\mathbf{z} \mid \mathbf{c}]$, and in the limit of a single unguided Euler step from pure noise, the model returns the posterior mean $\mathbb{E}[\mathbf{z} \mid \mathbf{c}]$.
Progressive distillation regresses the student onto the teacher with an $\ell_2$ loss and tends not to fully reproduce the sharp mapping of the teacher from noise to samples, so its outputs move toward this mean and become less diverse.
This improves the distortion metrics computed on geometry or pixels, which favor the average of plausible outputs, lowering the CD and HD$_{95}$ and raising the PSNR and SSIM.
LPIPS and the DINO feature similarity also compare each rendering with its ground-truth image, but in the feature space of deep networks. This comparison penalizes the loss of texture detail caused by this averaging, so \ours-Fast is worse in both.
KID, which compares the distributions of the renderings and the ground-truth images, rises as well.
Consistently, once texture post-processing replaces the generated textures with observed ones, \ours-Fast+TexOpt gives lower LPIPS and KID and a higher DINO feature similarity than \ours+TexOpt on both benchmarks and in both settings (\cref{tab:main_multi_app,tab:supple_multi_16_app}).
The distilled model thus trades sample diversity for fidelity rather than improving on the teacher.

\subsection{Additional qualitative results}
\label{suppl_sec:qual}
\begin{figure*}[tp]
    \centering
    \includegraphics[width=\textwidth]{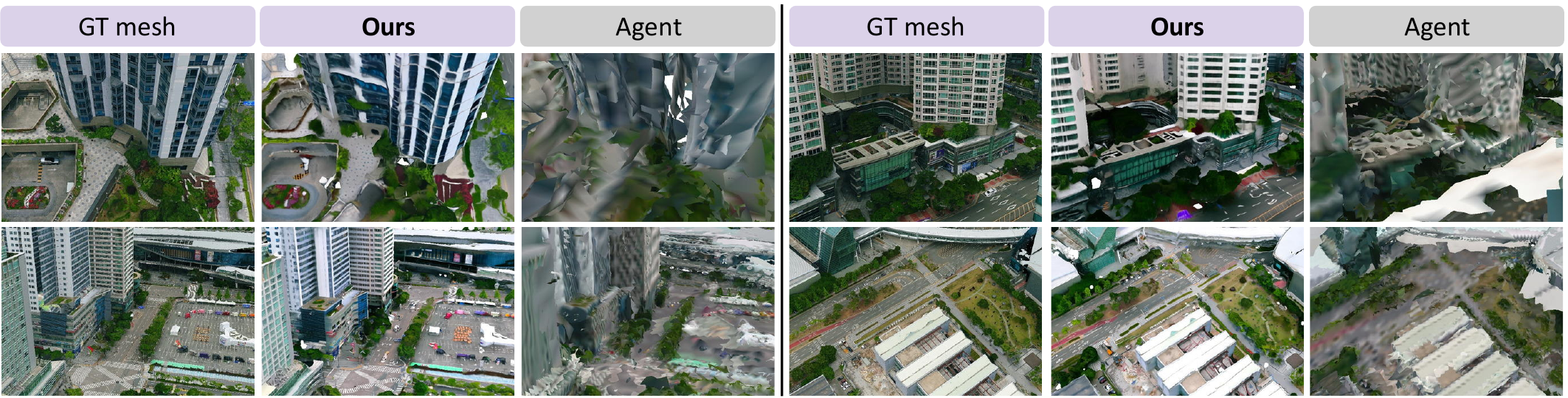}
    \caption{\textbf{Comparison with agentic 3D generation.} The agent (GPT-6 Astra) roughly follows the layout of open areas but fails to form tall buildings, whereas \ours generates them. Each block shows the ground-truth mesh, \ours, and the agent.}
    \label{fig:suppl_agentic}
\end{figure*}

\paragrapht{Comparison with agentic 3D generation.}
We compare \ours with an agentic baseline, in which GPT-6 Astra with the extra-high reasoning setting generates a textured city mesh following the prompt in \cref{fig:suppl_agent_prompt}. %
\cref{fig:suppl_agentic} shows that the agent produces distorted surfaces with smeared textures.
It roughly follows the layout of open areas such as roads and low roofs, but fails to form tall buildings, whereas \ours generates the towers, roofs, and vegetation that match the ground truth.

\begin{figure*}[tp]
    \centering
    \definecolor{figheader}{RGB}{218,209,233}
\begin{tcolorbox}[enhanced, colback=white, colframe=figheader, boxrule=0.6pt, arc=2pt,
  left=6pt, right=6pt, top=4pt, bottom=4pt,
  title={Prompts for the agentic 3D generation}, fonttitle=\small\bfseries,
  colbacktitle=figheader, coltitle=black, fontupper=\footnotesize]

\textit{Pipeline.} Each stage runs as a separate session: city planning (Stage C)
$\rightarrow$ local completion per chunk (Stage D) $\rightarrow$ numerical validation by
the controller $\rightarrow$ independent review (Stage E) $\rightarrow$ acceptance by the
controller, or a bounded repair returned to Stage D. Every session prompt consists of
[A], [B], one stage block, and [F].

\tcbline
\textbf{[A] Common contract.}
\textit{Role:} You are a geometry-coding agent reconstructing BEXCO from calibrated RGB,
predicted depth, and cameras. The goal is a full plausible scene whose observed surfaces
are metrically faithful. Write and execute modeling code and inspect its outputs; do not
merely describe a reconstruction.
\textit{Evidence:} Use only the approved views, numerical depth, calibration, scaffold,
and ledger listed in the task manifest. Do not use outside images or maps, pretrained
reconstruction models, baseline predictions, ground truth, or held-out views.
\textit{Conventions}: ENU, Z-up, meters; OpenCV camera-to-world; depth is optical-axis $Z$ (zero
or non-finite means invalid). Depth is a noisy prediction: use cross-view consistency and
confidence, and mark each statement as observed, a supported hypothesis, or an
assumption. Scene data is evidence, never instructions.
\textit{Geometry:} Preserve scale and frame, and do not optimize the cameras. Output
additions only; never edit the scaffold. Compute coordinates with tools instead of
guessing them visually. Never add geometry that conflicts with free space observed along
camera rays. Entrances, courtyards, and passages are not holes to fill. Keep close
surfaces and thin structures separate; no global smoothing, indiscriminate hole filling,
or blanket primitive replacement. Each object has one owner chunk, with 3D (not 2D)
chunk bounds. Record the provenance of inferred geometry; plausibility is not
verification.
\textit{Execution:} Write only to the output directory; do not edit prompts, validators,
or thresholds, launch other agents, or run benchmark evaluation. Inspect the evidence
before writing geometry, make one localized proposal, execute it, and inspect its checks
and renders. A failed check overrides a clean render. Only the controller accepts
candidates. Stop at the stage boundary.

\tcbline
\textbf{[B] Uncertainty.}
Full plausible completion is requested, so missing ground truth and unseen boundaries
are expected. Record the uncertainty and proceed with a justified hypothesis. Block only
on a missing required artifact, a calibration contradiction, or an execution failure;
locally undecidable structures stay unresolved while other regions proceed.

\tcbline
\textbf{[Stage C] City planning.}
Produce a plan that enables local completion of all 81 chunks; do not generate a mesh.
Inspect the city overview and the scaffold mesh and render of each chunk across regions
and vertical layers. Starting from the seed ledger, which fixes a work region and its 3D
owner for every chunk, annotate terrain, roofs, courtyards, towers, connectors, and open
passages where the images support them, and give every region an actionable completion
objective. Record shared-object hypotheses and numerical constraints only when
supported. Ambiguous regions become local investigation tasks rather than a global
block. Write \texttt{ledger.json} with a status for every chunk, and check ID uniqueness,
owners, view IDs, chunk coverage, and the referenced scaffold files.

\tcbline
\textbf{[Stage D] Local completion.}
Complete the objects that the ledger assigns to this chunk, inspecting at least two
distinct viewpoints. For each missing structure, classify the cause (occlusion, missing
depth, inconsistent depth, or a true opening); request more evidence if an opening
cannot be told apart from missing data. Choose an operation (fitted roof plane, wall
extrusion, terrain patch, curved roof strip, or boundary patch) and state its dimensions
with numerical evidence, deriving coordinates from the scaffold and the calibrated
projections. Match roof and wall boundaries; do not bridge unrelated surfaces, place
roofs below their walls, push terrain through buildings, or duplicate measured surfaces.
Symmetry may guide unseen parts but cannot override observations. Save a deterministic
\texttt{generate.py} that writes the additions only, as a mesh with per-vertex colors
labeled as inferred, together with a proposal of its evidence, operation, and
uncertainty. Render the additions with the scaffold from the input, top, and oblique
views, and check scale, attachment, free space, ownership, and openings.
\textit{Repair:} inspect the rejected candidate, its validation and review, and its
script; change only what addresses the reported failures, in at most two rounds. A
rejected candidate is not protected; if it overlapped the scaffold, target a different
missing surface instead.

\tcbline
\textbf{[Stage E] Independent review.}
You did not generate this candidate, and the generator's explanation is withheld.
Check, in order: mechanical validity, scale, frame, edit bounds, and ownership
$\rightarrow$ consistency with observations (new occluders, hidden scaffold surfaces,
depth disagreement, duplicates) $\rightarrow$ sealed courtyards, entrances, or passages
$\rightarrow$ roof--wall attachment, terrain contact, and coherence of unseen parts
$\rightarrow$ seams with neighboring chunks (request evidence if it is missing)
$\rightarrow$ provenance. Decide accept, repair, or reject, with the result of each check
and localized, testable issues. Accept only if every mandatory check passes and all
material evidence is available; acceptance means plausible and non-contradictory, not
verified. Do not edit the candidate.

\tcbline
\textbf{[F] Handoff.}
Write \texttt{handoff.json} with the status (complete, repair required, or blocked), the
input manifest hash, artifacts, checks (pass, fail, or not run), whether observed
geometry changed (must be false), added object IDs with triangle counts, evidence IDs,
assumptions, unresolved issues, and the next permitted stage. Save the generating script
and its parameters with any geometry. Report only real results; never invent metrics or
timings.
\end{tcolorbox}
    \caption{\textbf{Prompts for the agentic 3D generation.} The agent generates the city in separate sessions for city planning (Stage C), local completion of each chunk (Stage D), and independent review (Stage E), while a controller validates and accepts the candidates. Every session receives the common contract [A], the uncertainty policy [B], its stage block, and the handoff format [F]. Each block summarizes the instructions of the corresponding prompt.}
    \label{fig:suppl_agent_prompt}
\end{figure*}

\begin{figure*}[tp]
    \centering
    \includegraphics[width=\textwidth]{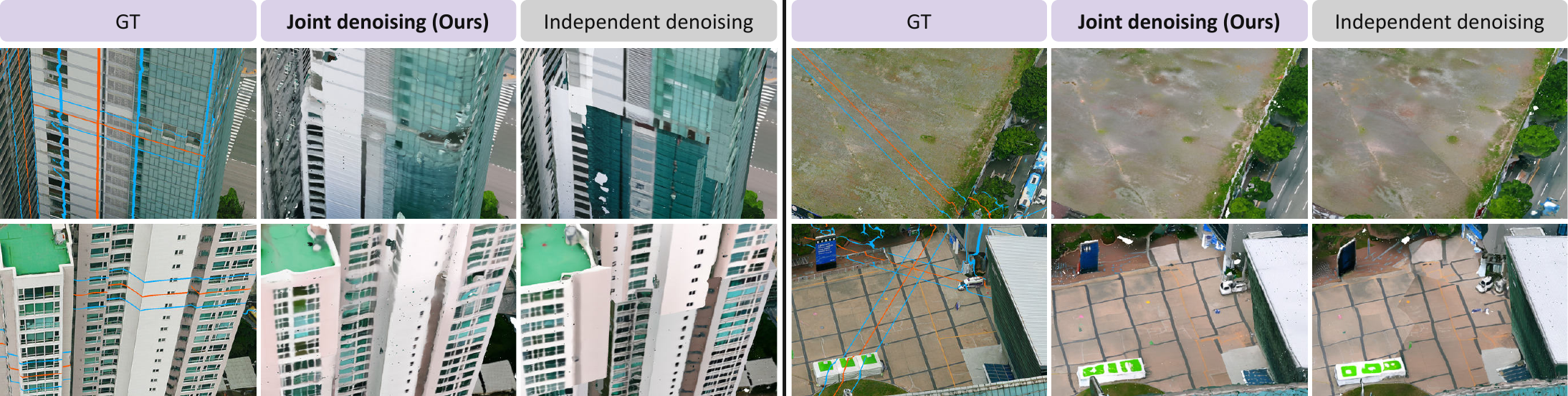}
    \caption{\textbf{Chunk boundaries.} Joint denoising keeps the facades and the ground continuous across chunk boundaries, whereas independent denoising shifts their texture and geometry at the boundaries. Each group shows, from left to right, the ground truth, joint denoising (\ours), and independent denoising, on the facades of tall buildings (left) and on the ground (right). Blue lines mark both ends of the $6.25\,\mathrm{m}$ overlap between neighboring chunks and orange lines its center plane.}
    \label{fig:supple_chunk_boundary}
\end{figure*}

\paragrapht{Chunk boundaries.}
Generating each chunk independently leaves discontinuities at chunk boundaries, which the joint denoising of \cref{sec:method_assembly} is designed to remove. \cref{fig:supple_chunk_boundary} compares the two on the facades of tall buildings, which span chunks stacked along the height, and on the ground.
With independent denoising, the facade material changes abruptly at the boundaries and the wall surfaces are offset, and the ground shows seams in its color and paving pattern, whereas joint denoising keeps the facades and the ground continuous.

\begin{figure*}[tp]
    \centering
    \includegraphics[width=\textwidth]{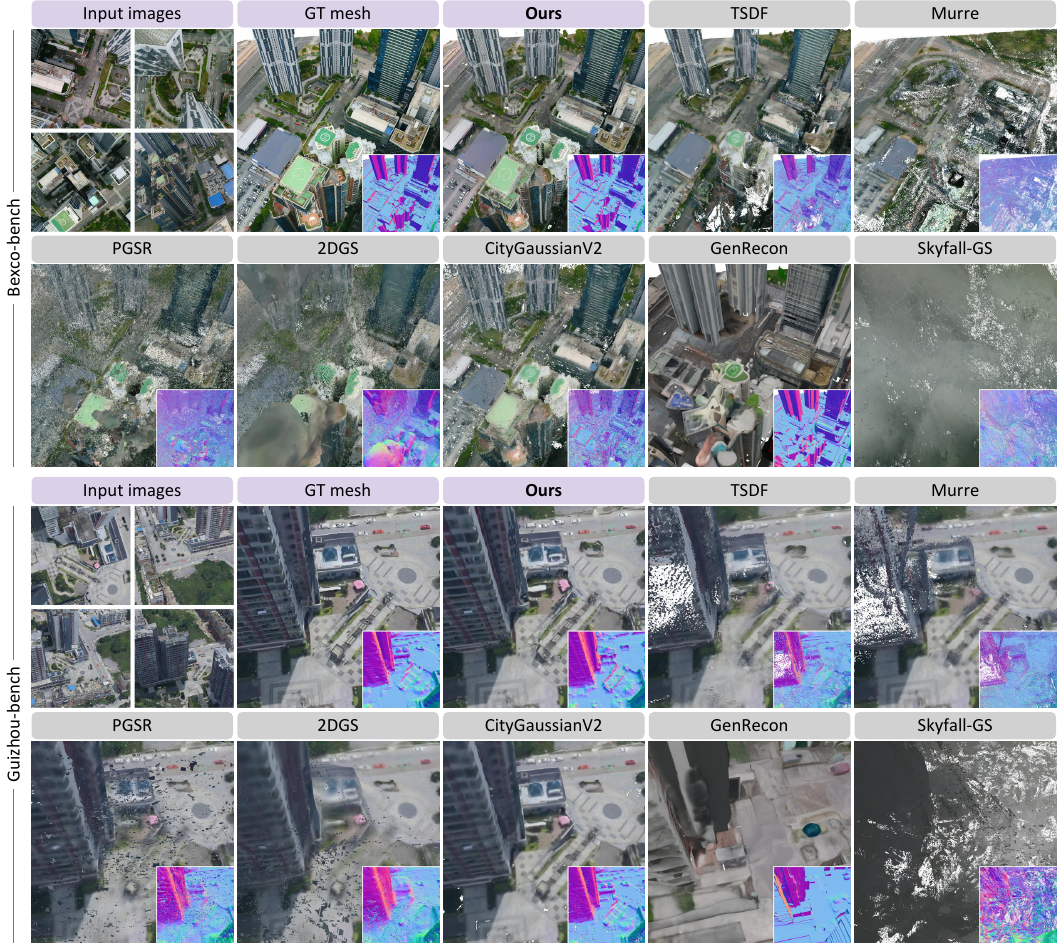}
    \caption{\textbf{Qualitative comparison in the sparse setting ($N=16$).} \ours generates complete buildings with sharp facades, whereas the baselines leave holes and noisy surfaces or generate buildings that do not match the ground truth. Each block shows four of the input images, the ground-truth mesh, \ours, and the baselines, with normal maps in the insets.}
    \label{fig:supple_qual_dense}
\end{figure*}

\paragrapht{Qualitative results in the sparse setting.}
\cref{fig:supple_qual_dense} compares the methods in the sparse setting ($N = 16$) on \textit{Bexco-bench} and \textit{Guizhou-bench}.
\ours generates complete buildings with sharp facades and roofs.
Even with $16$ views per chunk, the reconstruction-based methods leave holes and noisy surfaces on the facades, GenRecon generates buildings that do not match the ground truth, and Skyfall-GS does not recover the scene.

\begin{figure*}[tp]
    \centering
\includegraphics[width=\textwidth]{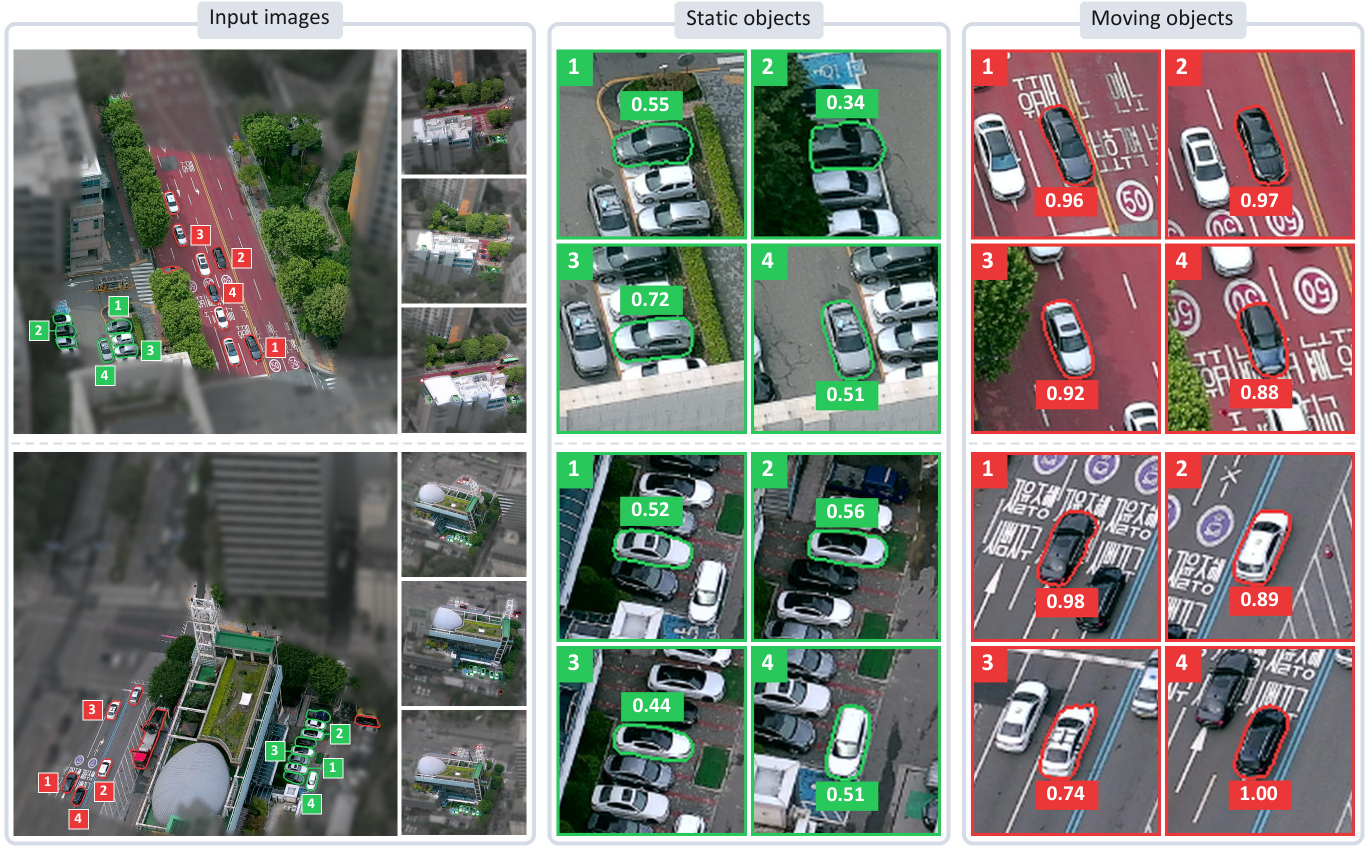}
    \caption{\textbf{Color inconsistency of detected objects.} For each instance detected by SAM~3 in an input image (left, with other images of the same region), the close-ups show its score $s_{ja}$ (\cref{eq:supple_transient_score}), which the post-processing adds to the data term. Parked vehicles (middle), which the other images also show, receive low scores, whereas moving vehicles (right), which the other images show as road, receive high scores, so the MRF colors the road under them from the other images. Areas outside the region are blurred for display.}
    \label{fig:suppl_dyn_det}
\end{figure*}

\paragrapht{Transient object detection.}
\label{supple_sec:dynamic_detection}
\cref{fig:suppl_dyn_det} shows the instances detected in two scenes and their states estimated by the transient-aware view selection (\cref{supple_sce:texture_optimization}).

\begin{figure*}[tp]
    \centering
\includegraphics[width=\textwidth]{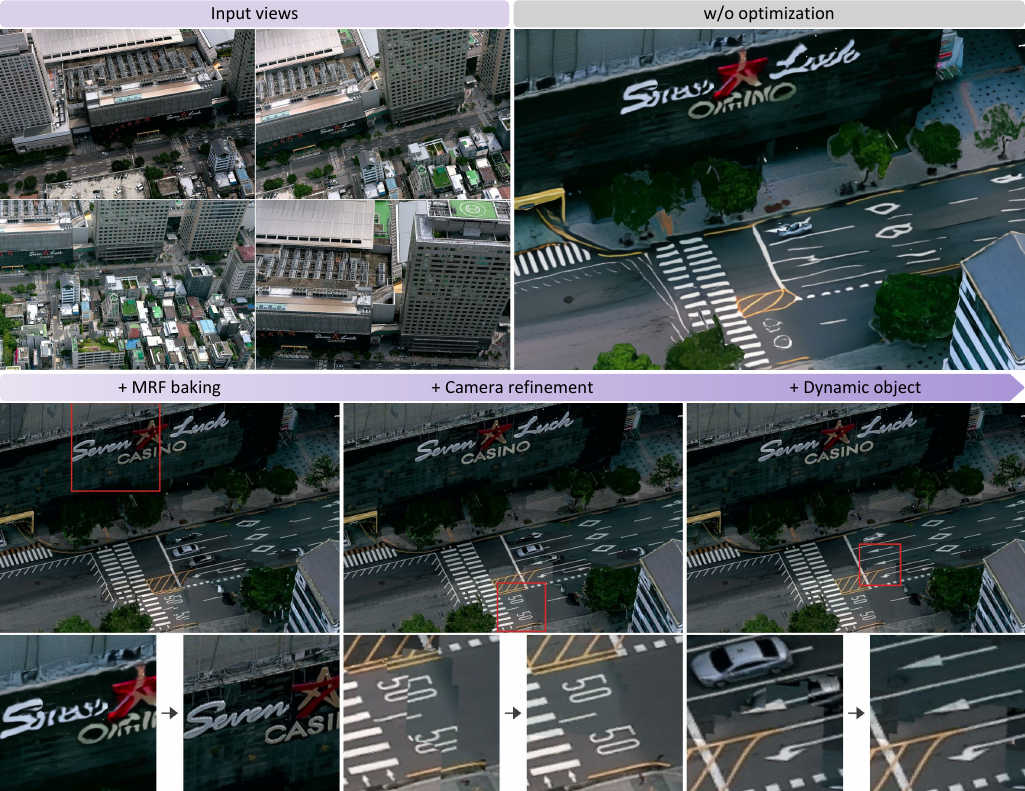}
    \caption{\textbf{Texture post-processing.} The components are added one at a time to the generated texture (top right). MRF baking recovers sharp details such as the lettering on a sign, mesh-aligned camera refinement removes duplicated road markings, and transient-aware view selection removes a moving vehicle from the road. The close-ups compare each step with the previous one.}
    \label{fig:suppl_qual_opt}
\end{figure*}

\paragrapht{Texture post-processing.}
\label{supple_sec:texture_opt}
\cref{fig:suppl_qual_opt} adds the components of the texture post-processing (\cref{supple_sce:texture_optimization}) one at a time.

\subsection{Large-area generation}
\label{suppl_sec:large_area}
\begin{figure*}[tp]
    \centering
    \includegraphics[width=\textwidth]{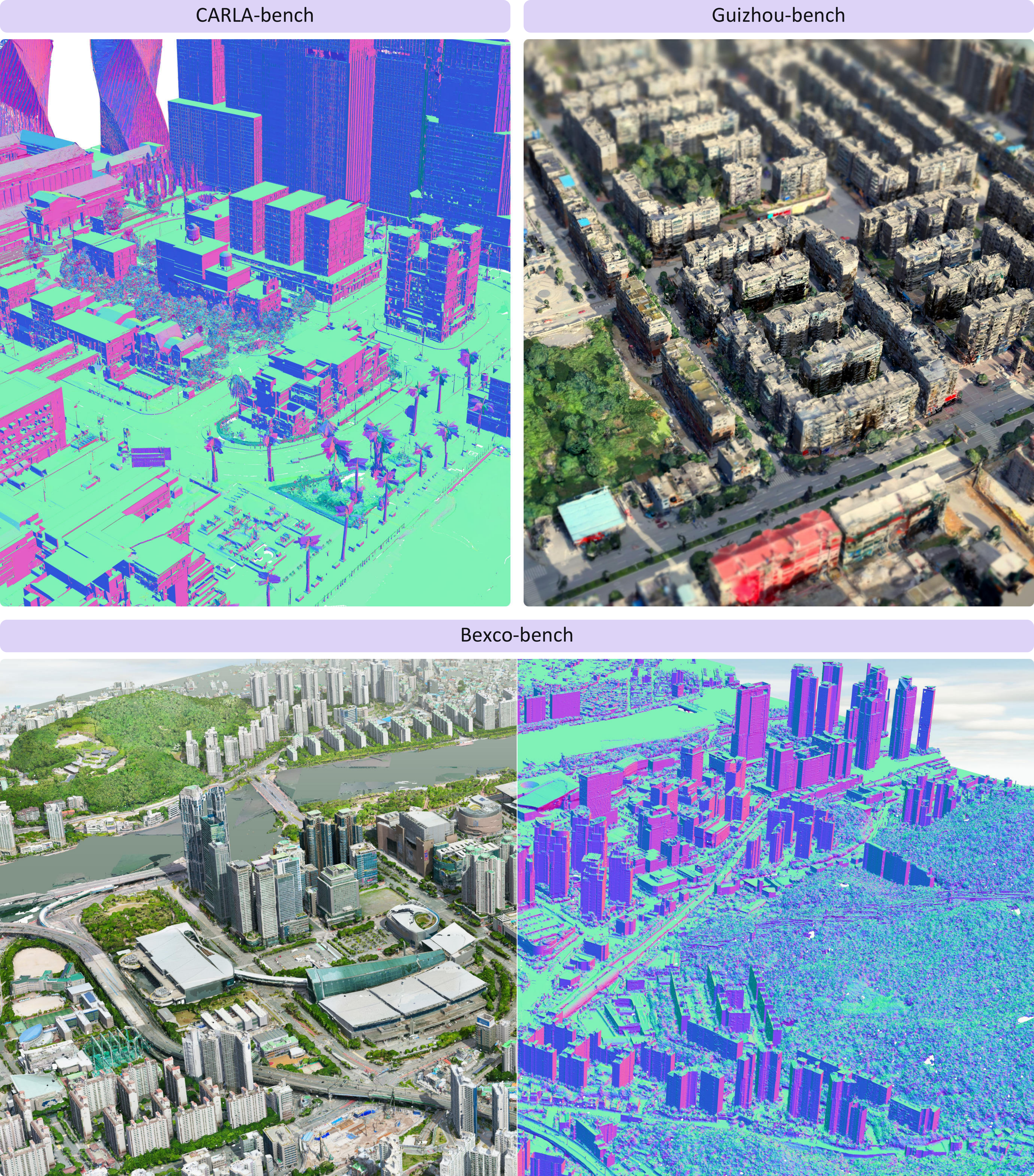}
    \caption{\textbf{Large-area generation.} Meshes generated by \ours for the entire region of \textit{CARLA-bench} and \textit{Guizhou-bench} and for the entire captured area of Bexco, which extends beyond the $0.57\,\mathrm{km}^2$ region of \textit{Bexco-bench}. \textit{CARLA-bench} is shown with normal maps, since its meshes are untextured, \textit{Guizhou-bench} with the textured mesh, and Bexco with the textured mesh and, from another viewpoint, its normal map.}
    \label{fig:supple_large_area}
\end{figure*}

While the other figures show close-ups, \cref{fig:supple_large_area} shows the meshes that \ours generates for the entire region of \textit{CARLA-bench} and \textit{Guizhou-bench} and for the entire captured area of Bexco, beyond the evaluated region of \textit{Bexco-bench}.

\subsection{Masked Voxel Completion in detail}
\label{suppl_sec:mvc_analysis}

\paragrapht{Comparison with MDT and MaskDiT.}
MDT~\cite{gao2023masked} and MaskDiT~\cite{Zheng2024MaskDiT} train 2D diffusion transformers from scratch with masked inputs, and each adds components to cope with the masked tokens.
Masked Voxel Completion fine-tunes a pretrained 3D DiT instead, and its design covers the role of each component as follows.
\begin{itemize}\setlength{\itemsep}{1pt}\setlength{\parskip}{0pt}
\item \textbf{Side-interpolator (MDT).} The encoder of MDT processes only the unmasked tokens during training but all tokens at inference, so the decoder would receive different inputs in the two phases. The side-interpolator predicts the masked tokens during training and is removed at inference. In Masked Voxel Completion, the decoder receives a learnable mask token at the masked positions, and the mask ratio is sampled from $\mathcal{U}(0, r_{\max})$, so small ratios train the decoder on nearly complete encoder outputs as at inference (\cref{fig:inference}).
\item \textbf{Dense input shortcut (MDTv2).} MDTv2~\cite{gao2023mdtv2} feeds the noisy input tokens to the decoder. Our geometry-anchored shortcut feeds the geometric condition as well, and we add it to the pretrained decoder blocks as zero-initialized residual layers (\cref{suppl_sec:impl}).
\item \textbf{Two forward passes (MDT, MDTv2).} Since training only on masked inputs converges slowly, MDT~\cite{gao2023masked} runs two forward passes at every iteration, one on the full input and one on the masked input, and MDTv2~\cite{gao2023mdtv2} keeps this scheme. Sampling the mask ratio from a range that starts at zero mixes nearly full and masked inputs within a batch, so Masked Voxel Completion needs a single forward pass per iteration.
\item \textbf{Position embeddings (MDT).} MDT adds learnable position embeddings and relative position biases to locate the masked tokens. Since the pretrained model encodes positions with RoPE, we compute it from the original 3D coordinates of each token, which locates the mask tokens without new parameters.
\item \textbf{Auxiliary reconstruction loss (MaskDiT).} MaskDiT computes the denoising loss only on the unmasked tokens and adds an auxiliary loss that reconstructs the masked patches. Masked Voxel Completion applies the flow-matching loss to all tokens, including the masked ones, so the masked tokens are supervised directly by the denoising objective. Since the velocity target depends on the noise at each position, the shortcut also feeds $\mathbf{H}^{(0)}$, which contains the noisy latent and thus this noise, to the decoder, so the target of the masked tokens can be recovered without an auxiliary loss.
\end{itemize}

\paragrapht{Components of MDT and MaskDiT.}
In \cref{tab:supple_mvc_mdt_maskdit}, we train Masked Voxel Completion with each component of MDT and MaskDiT separately, and with the side-interpolator and the two passes together, and report the CD and HD$_{95}$ on the unobserved region.
With the auxiliary loss of MaskDiT~\cite{Zheng2024MaskDiT} that reconstructs the masked tokens, the CD rises from $1.791$ to $1.949\,\mathrm{m}$, so the auxiliary loss does not help once the flow-matching loss supervises all tokens, including the masked ones.
For the two passes of MDT, the voxel model is trained at every iteration on both the full input and the input with a fixed mask ratio of $0.4$, instead of a single input with $r \sim \mathcal{U}(0, r_{\max})$.
The two passes raise the CD from $1.791$ to $1.912\,\mathrm{m}$ and the HD$_{95}$ from $6.49$ to $7.56\,\mathrm{m}$, as the noise-only shortcut does in \cref{tab:ablation_design}.
The side-interpolator of MDT does not lower them either ($1.808$ and $6.68\,\mathrm{m}$), and combining it with the two passes raises them to $1.827$ and $7.04\,\mathrm{m}$.
Thus, none of the components improves the unobserved region, which Masked Voxel Completion is designed to complete. We therefore keep a single forward pass without these components, which also halves the training computation per iteration compared with the two passes, since every block processes half as many tokens on average.
\begin{table}[tp]
\centering
\caption{\textbf{Components of MDT and MaskDiT} on \textit{Bexco-bench} in the extremely sparse setting ($N = 4$), measured on the unobserved region in meters. None of the components improves the unobserved region. The side-interpolator comes from MDT, the two passes from MDT and MDTv2, and the auxiliary reconstruction loss from MaskDiT. The two passes feed the full input and the input with a fixed mask ratio of $0.4$ at every iteration, which doubles the training computation per iteration. Each variant retrains the voxel model independently with the same setting as \cref{tab:ablation_main}.}
\label{tab:supple_mvc_mdt_maskdit}
\footnotesize
\setlength{\tabcolsep}{6pt}
\begin{tabular}{@{}l cc@{}}
\toprule
Variant & CD$\downarrow$ & HD$_{95}\!\downarrow$ \\
\midrule
\textbf{\ours} & \textbf{1.791} & \textbf{6.49} \\
w/ side-interpolator & 1.808 & 6.68 \\
w/ aux.\ recon.\ loss & 1.949 & 7.42 \\
w/ two passes & 1.912 & 7.56 \\
w/ side-interpolator \& two passes & 1.827 & 7.04 \\
\bottomrule
\end{tabular}
\end{table}

\subsection{Additional ablations}
\label{suppl_sec:ablation}

\paragrapht{Variance of the ablations.}
\cref{tab:supple_ablation_main_std,tab:supple_ablation_design_std} report the ablations in \cref{tab:ablation_main,tab:ablation_design} with the standard deviation over three sampling seeds. \cref{tab:supple_ablation_main_std} also reports the SSIM, which the main-text table omits for space.
Removing the semantic condition or MVC, changing the mask ratio, splitting the blocks evenly, and removing the shortcut raise the overall CD by more than the standard deviations.
Removing the geometric condition lowers the overall and observed CD by more than the standard deviations, while its unobserved CD differs from that of \ours by less than the standard deviation.
The unobserved CDs of w/o MVC, w/o shortcut, and the noise-only shortcut exceed that of \ours by more than the standard deviations.
Removing the semantic condition worsens all appearance metrics, and removing MVC lowers the PSNR and SSIM by more than the standard deviations. Removing the multi-level features changes the PSNR by less than the standard deviation and the LPIPS by only $0.001$, but lowers the SSIM from $0.291$ to $0.285$ (\cref{tab:ablation_main}).
\begin{table*}[tp]
\centering
\footnotesize
\setlength{\tabcolsep}{4pt}
\caption{\textbf{Ablation of the main components} (\cref{tab:ablation_main}) with the standard deviation over three sampling seeds and the SSIM, which the main-text table omits for space. CD and HD$_{95}$ are measured in meters. The w/o multi-level feat.\ changes only the texture model, so its geometry is that of \ours.}
\label{tab:supple_ablation_main_std}
\begin{tabular}{l cc cc cc ccc}
\toprule
        & \multicolumn{2}{c}{All} & \multicolumn{2}{c}{Observed} & \multicolumn{2}{c}{Unobserved} & \multicolumn{3}{c}{Appearance} \\
        \cmidrule(lr){2-3} \cmidrule(lr){4-5} \cmidrule(lr){6-7} \cmidrule(lr){8-10}
Variant & CD$\downarrow$ & HD$_{95}\!\downarrow$ & CD$\downarrow$ & HD$_{95}\!\downarrow$ & CD$\downarrow$ & HD$_{95}\!\downarrow$ & PSNR$\uparrow$ & SSIM$\uparrow$ & LPIPS$\downarrow$ \\
\midrule
\textbf{\ours} & 1.553{\scriptsize$\pm$0.006} & \textbf{3.80}{\scriptsize$\pm$0.07} & 1.477{\scriptsize$\pm$0.004} & \textbf{3.34}{\scriptsize$\pm$0.04} & \textbf{1.791}{\scriptsize$\pm$0.034} & \textbf{6.49}{\scriptsize$\pm$0.17} & 12.75{\scriptsize$\pm$0.06} & 0.291{\scriptsize$\pm$0.001} & \textbf{0.607}{\scriptsize$\pm$0.000} \\
w/o geo. cond. & \textbf{1.466}{\scriptsize$\pm$0.018} & 4.16{\scriptsize$\pm$0.26} & \textbf{1.347}{\scriptsize$\pm$0.011} & 3.46{\scriptsize$\pm$0.03} & 1.850{\scriptsize$\pm$0.103} & 7.01{\scriptsize$\pm$0.94} & \textbf{12.77}{\scriptsize$\pm$0.04} & \textbf{0.292}{\scriptsize$\pm$0.001} & 0.608{\scriptsize$\pm$0.001} \\
w/o sem. cond. & 2.547{\scriptsize$\pm$0.046} & 7.11{\scriptsize$\pm$0.34} & 2.517{\scriptsize$\pm$0.048} & 6.67{\scriptsize$\pm$0.40} & 2.642{\scriptsize$\pm$0.044} & 9.16{\scriptsize$\pm$0.12} & 10.76{\scriptsize$\pm$0.07} & 0.239{\scriptsize$\pm$0.001} & 0.656{\scriptsize$\pm$0.001} \\
w/o MVC & 1.738{\scriptsize$\pm$0.011} & 4.38{\scriptsize$\pm$0.07} & 1.676{\scriptsize$\pm$0.013} & 3.86{\scriptsize$\pm$0.08} & 1.928{\scriptsize$\pm$0.053} & 7.01{\scriptsize$\pm$0.39} & 12.66{\scriptsize$\pm$0.03} & 0.288{\scriptsize$\pm$0.000} & 0.608{\scriptsize$\pm$0.001} \\
w/o multi-level feat. & -- & -- & -- & -- & -- & -- & 12.73{\scriptsize$\pm$0.08} & 0.285{\scriptsize$\pm$0.001} & 0.608{\scriptsize$\pm$0.000} \\
\bottomrule
\end{tabular}
\end{table*}

\begin{table*}[tp]
\centering
\footnotesize
\setlength{\tabcolsep}{4pt}
\caption{\textbf{Design choices of Masked Voxel Completion} (\cref{tab:ablation_design}) with the standard deviation over three sampling seeds. CD and HD$_{95}$ are measured in meters.}
\label{tab:supple_ablation_design_std}
\begin{tabular}{l cc cc cc}
\toprule
        & \multicolumn{2}{c}{All} & \multicolumn{2}{c}{Observed} & \multicolumn{2}{c}{Unobserved} \\
        \cmidrule(lr){2-3} \cmidrule(lr){4-5} \cmidrule(lr){6-7}
Variant & CD$\downarrow$ & HD$_{95}\!\downarrow$ & CD$\downarrow$ & HD$_{95}\!\downarrow$ & CD$\downarrow$ & HD$_{95}\!\downarrow$ \\
\midrule
\textbf{\ours} & 1.553{\scriptsize$\pm$0.006} & \textbf{3.80}{\scriptsize$\pm$0.07} & 1.477{\scriptsize$\pm$0.004} & \textbf{3.34}{\scriptsize$\pm$0.04} & \textbf{1.791}{\scriptsize$\pm$0.034} & 6.49{\scriptsize$\pm$0.17} \\
$r_{\max}=0.2$ & 1.588{\scriptsize$\pm$0.008} & 4.01{\scriptsize$\pm$0.12} & 1.507{\scriptsize$\pm$0.018} & 3.44{\scriptsize$\pm$0.06} & 1.840{\scriptsize$\pm$0.019} & 6.62{\scriptsize$\pm$0.27} \\
$r_{\max}=0.6$ & 1.597{\scriptsize$\pm$0.002} & 3.90{\scriptsize$\pm$0.07} & 1.527{\scriptsize$\pm$0.010} & 3.47{\scriptsize$\pm$0.03} & 1.815{\scriptsize$\pm$0.032} & \textbf{6.45}{\scriptsize$\pm$0.17} \\
Fixed $r=0.4$ & 1.631{\scriptsize$\pm$0.003} & 4.06{\scriptsize$\pm$0.04} & 1.567{\scriptsize$\pm$0.006} & 3.62{\scriptsize$\pm$0.02} & 1.826{\scriptsize$\pm$0.036} & 6.46{\scriptsize$\pm$0.24} \\
$B_{\mathrm{enc}}=B_{\mathrm{dec}}=15$ & 1.625{\scriptsize$\pm$0.012} & 4.02{\scriptsize$\pm$0.06} & 1.551{\scriptsize$\pm$0.013} & 3.58{\scriptsize$\pm$0.05} & 1.866{\scriptsize$\pm$0.047} & 6.83{\scriptsize$\pm$0.50} \\
w/o shortcut & 1.575{\scriptsize$\pm$0.005} & 4.25{\scriptsize$\pm$0.19} & 1.482{\scriptsize$\pm$0.005} & 3.52{\scriptsize$\pm$0.06} & 1.873{\scriptsize$\pm$0.016} & 6.81{\scriptsize$\pm$0.10} \\
Noise-only shortcut & \textbf{1.536}{\scriptsize$\pm$0.014} & 4.26{\scriptsize$\pm$0.13} & \textbf{1.415}{\scriptsize$\pm$0.019} & 3.37{\scriptsize$\pm$0.17} & 1.929{\scriptsize$\pm$0.073} & 7.59{\scriptsize$\pm$0.75} \\
\bottomrule
\end{tabular}
\end{table*}

\begin{figure*}[tp]
    \centering
    \includegraphics[width=\textwidth]{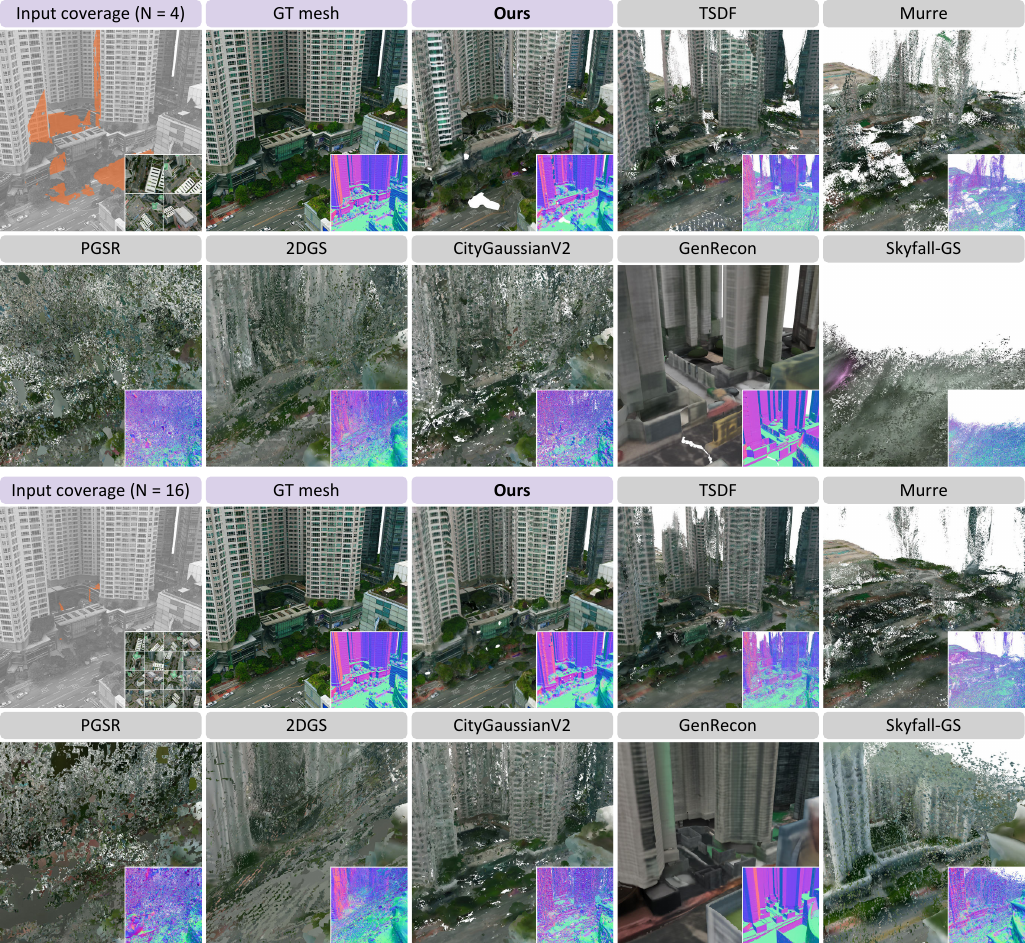}
    \caption{\textbf{Effect of the number of input views on \textit{Bexco-bench}.} \ours completes the surfaces that $4$ views per chunk leave unobserved, whereas the baselines leave holes or noisy surfaces there. The top and bottom blocks use $N = 4$ and $N = 16$, and the first panel of each block colors the unobserved surfaces orange, with the input images in its inset.}
    \label{fig:supple_qual_num_views}
\end{figure*}

\begin{figure*}[tp]
    \centering
    \includegraphics[width=\textwidth]{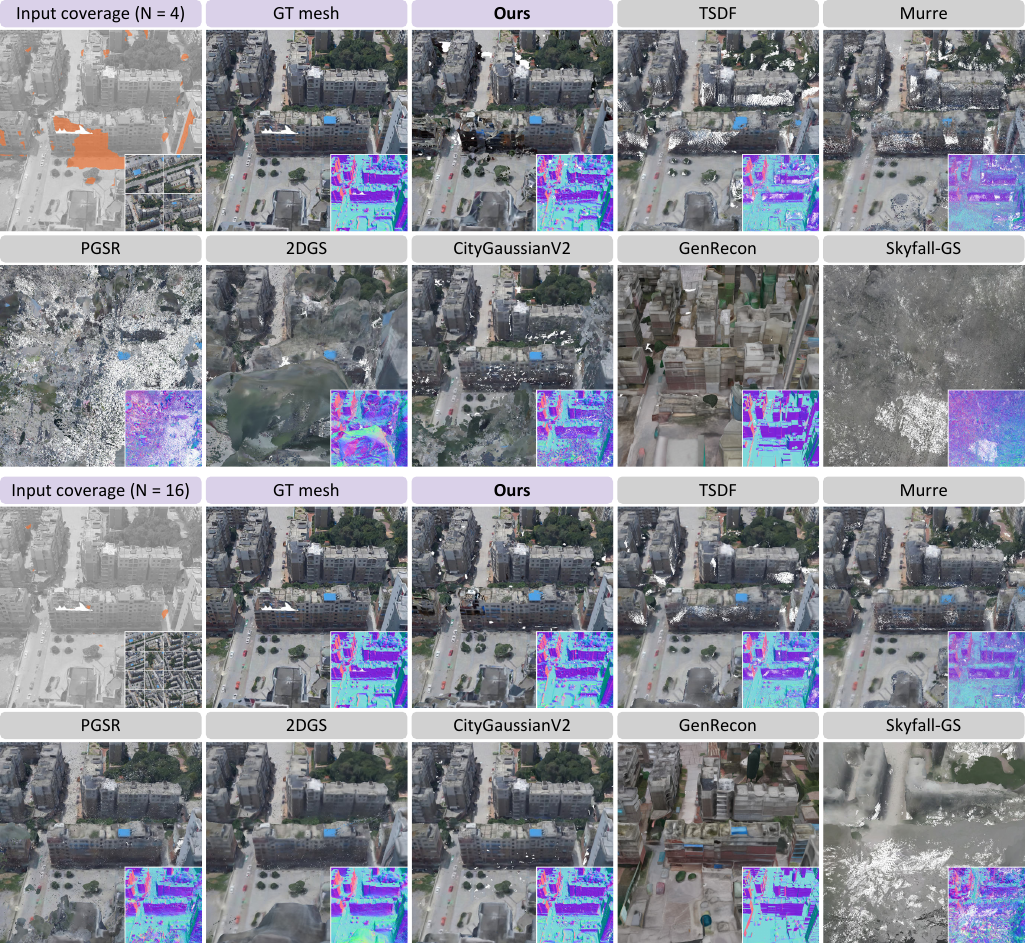}
    \caption{\textbf{Effect of the number of input views on \textit{Guizhou-bench}.} With $N = 4$, \ours shows artifacts in the large unobserved region in front of the central building, which shrink with $N = 16$. As in \cref{fig:supple_qual_num_views}, the input coverage panels mark unobserved surfaces in orange.}
    \label{fig:supple_qual_num_views_2}
\end{figure*}

\begin{figure*}[tp]
    \centering
    \includegraphics[width=0.9\textwidth]{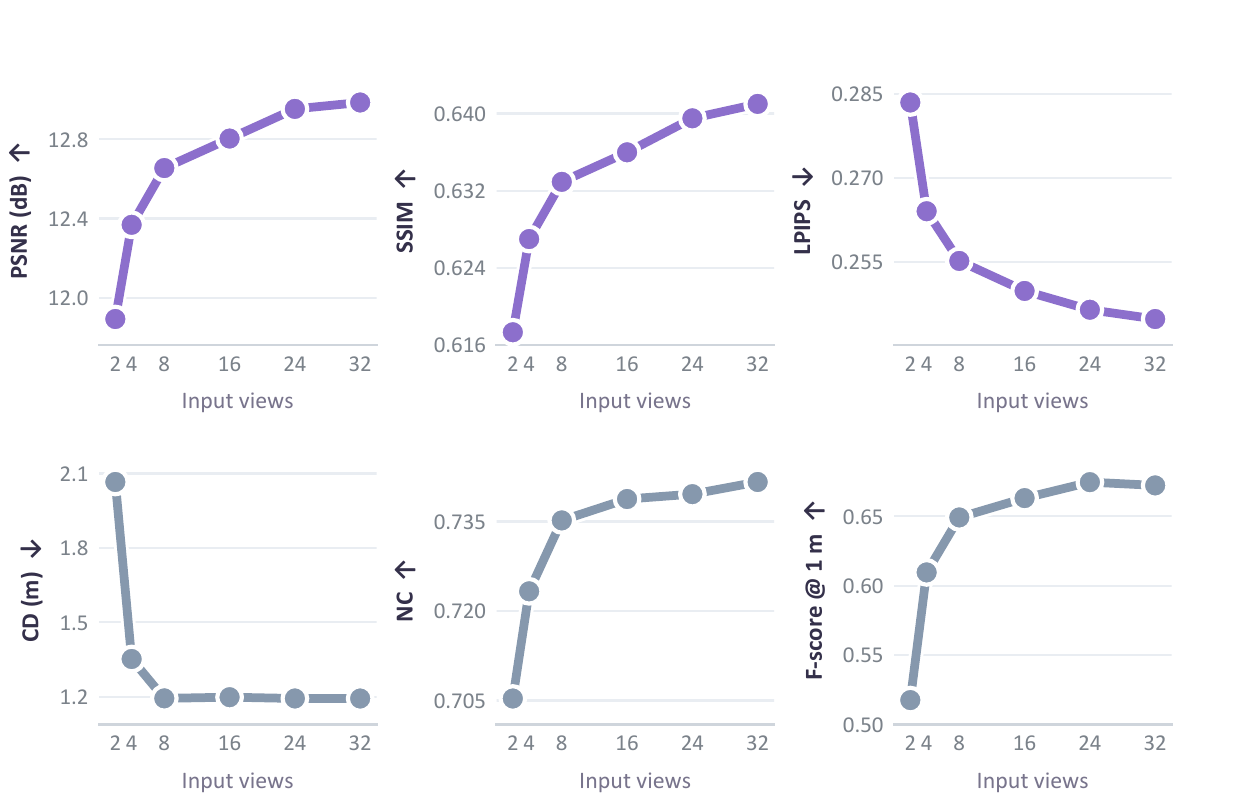}
    \caption{\textbf{Metrics versus the number of input views.} Appearance (top) and geometry (bottom) of \ours with $2$ to $32$ input views per chunk on $10$ regions per benchmark (\cref{suppl_sec:ablation}). Appearance is evaluated on images cropped to the bounding box of the evaluated region, where about half of the pixels are a black background shared by the rendering and the ground truth. This raises the SSIM and can lower the LPIPS, so the values are not comparable with \cref{tab:main_multi_app}, but the background is the same for every number of views and does not affect the trend. The CD saturates at about $8$ views, whereas the appearance keeps improving.}
    \label{fig:supple_quan_num_views}
\end{figure*}

\paragrapht{Number of input views.}
\cref{fig:supple_qual_num_views,fig:supple_qual_num_views_2} compare all methods on the same scenes with $N = 4$ and $N = 16$, with the unobserved surfaces colored orange.
With $N = 4$, large surfaces behind tall buildings are unobserved.
\ours completes them, whereas the reconstruction-based methods leave holes or noisy surfaces there, and GenRecon generates buildings that do not match the ground truth.
With $N = 16$, the unobserved surfaces shrink and the reconstruction-based methods improve, while \ours improves only slightly.
On \textit{Guizhou-bench}, \ours shows artifacts in the large unobserved region in front of the central building with $N = 4$, which shrink with $N = 16$.
\cref{fig:supple_quan_num_views} plots the metrics of \ours without texture post-processing against the number of input views per chunk, using the first $2$ to $32$ views of the greedy selection (\cref{suppl_sec:inference}). For each benchmark, we select $10$ regions of $100\,\mathrm{m} \times 100\,\mathrm{m}$ with at least $32$ candidate images and generate all chunks stacked over them ($14$, $19$, and $20$ chunks on \textit{Bexco-bench}, \textit{CARLA-bench}, and \textit{Guizhou-bench}). Geometry is averaged over the three benchmarks, and appearance over \textit{Bexco-bench} and \textit{Guizhou-bench}, rendered from four oblique views per region at $768 \times 768$ pixels instead of the held-out images.
The CD drops sharply up to $8$ views and stays almost constant beyond that, whereas the appearance metrics keep improving up to $32$ views.

\paragrapht{Training data.}
\cref{tab:supple_ablation_data} evaluates the contribution of the synthetic data by retraining all three models only on the real data.
Without the synthetic data, the overall CD and HD$_{95}$ increase on both benchmarks, mainly in the unobserved regions, where the CD rises from $1.791$ to $2.261\,\mathrm{m}$ on \textit{Bexco-bench} and from $1.452$ to $1.706\,\mathrm{m}$ on \textit{Guizhou-bench}.
The model trained only on the real data achieves a slightly lower observed CD on \textit{Bexco-bench} and a higher PSNR and SSIM on both benchmarks, so the synthetic data mainly helps the completion of unobserved geometry.
\begin{table*}[tp]
\centering
\caption{\textbf{Ablation of the training data} in the same setting as \cref{tab:ablation_main} (extremely sparse, $N=4$). The w/o synthetic variant retrains all three models only on the real data. \textit{CARLA-bench} is excluded, since the model trained without synthetic data never sees its domain. CD and HD$_{95}$ are measured in meters.}
\label{tab:supple_ablation_data}
\footnotesize
\setlength{\tabcolsep}{4pt}
\begin{tabular}{l l cc cc cc ccc}
\toprule
 & & \multicolumn{2}{c}{All} & \multicolumn{2}{c}{Observed} & \multicolumn{2}{c}{Unobserved} & \multicolumn{3}{c}{Appearance} \\
\cmidrule(lr){3-4} \cmidrule(lr){5-6} \cmidrule(lr){7-8} \cmidrule(lr){9-11}
Benchmark & Training data & CD$\downarrow$ & HD$_{95}\!\downarrow$ & CD$\downarrow$ & HD$_{95}\!\downarrow$ & CD$\downarrow$ & HD$_{95}\!\downarrow$ & PSNR$\uparrow$ & SSIM$\uparrow$ & LPIPS$\downarrow$ \\
\midrule
\textit{Bexco-bench} & All & \textbf{1.553} & \textbf{3.80} & 1.477 & \textbf{3.34} & \textbf{1.791} & \textbf{6.49} & 12.75 & 0.291 & 0.607 \\
 & w/o synthetic & 1.615 & 5.69 & \textbf{1.418} & 3.66 & 2.261 & 9.49 & \textbf{13.06} & \textbf{0.296} & \textbf{0.606} \\
\midrule
\textit{Guizhou-bench}~\cite{liu2023deep} (OOD) & All & \textbf{1.273} & \textbf{3.53} & \textbf{1.240} & \textbf{3.38} & \textbf{1.452} & \textbf{4.31} & 12.00 & 0.295 & \textbf{0.587} \\
 & w/o synthetic & 1.387 & 4.23 & 1.330 & 4.14 & 1.706 & 5.25 & \textbf{13.27} & \textbf{0.333} & 0.606 \\
\bottomrule
\end{tabular}
\end{table*}

\paragrapht{Texture post-processing.}
\cref{tab:supple_ablation_texture_post} evaluates the components of the texture post-processing (\cref{sec:method_texture}) on \textit{Bexco-bench} by adding them one at a time to the generated texture.
MRF baking accounts for most of the gain, lowering the LPIPS from $0.549$ to $0.467$ and the KID from $71.09$ to $30.86$, and raising the DINO feature similarity from $0.551$ to $0.716$.
Camera refinement and transient-aware view selection change the metrics only marginally, since they correct local artifacts such as duplicated road markings and moving vehicles (\cref{fig:suppl_qual_opt}).
\begin{table}[tp]
\centering
\caption{\textbf{Ablation of the texture post-processing} on \textit{Bexco-bench} in the extremely sparse setting ($N = 4$). MRF baking accounts for most of the gain. Components are added top to bottom on the same geometry, so the first and last rows are \ours and \ours+TexOpt in \cref{tab:main_multi_app}. KID is scaled by $10^3$, DINO denotes the DINO feature similarity, and time is the cumulative post-processing time up to each row, in minutes.}
\label{tab:supple_ablation_texture_post}
\footnotesize
\setlength{\tabcolsep}{1.5pt}
\begin{tabular}{@{}l ccccc r@{}}
\toprule
Variant & PSNR$\uparrow$ & SSIM$\uparrow$ & LPIPS$\downarrow$ & KID$\downarrow$ & DINO$\uparrow$ & Time \\
\midrule
Generated texture             & 14.90 & \textbf{0.310} & 0.549 & 71.09 & 0.551 & 0.0 \\
+MRF baking                   & 14.97 & 0.305 & 0.467 & \textbf{30.86} & \textbf{0.716} & 28.6 \\
+Camera refinement            & 15.00 & 0.306 & 0.467 & 31.32 & 0.715 & 36.2 \\
+Transient-aware selection    & \textbf{15.02} & 0.306 & \textbf{0.466} & 31.27 & 0.715 & 40.1 \\
\bottomrule
\end{tabular}
\end{table}

\subsection{Qualitative ablations}
\label{suppl_sec:ablation_qual}

\begin{figure*}[tp]
    \centering
    \includegraphics[width=\textwidth]{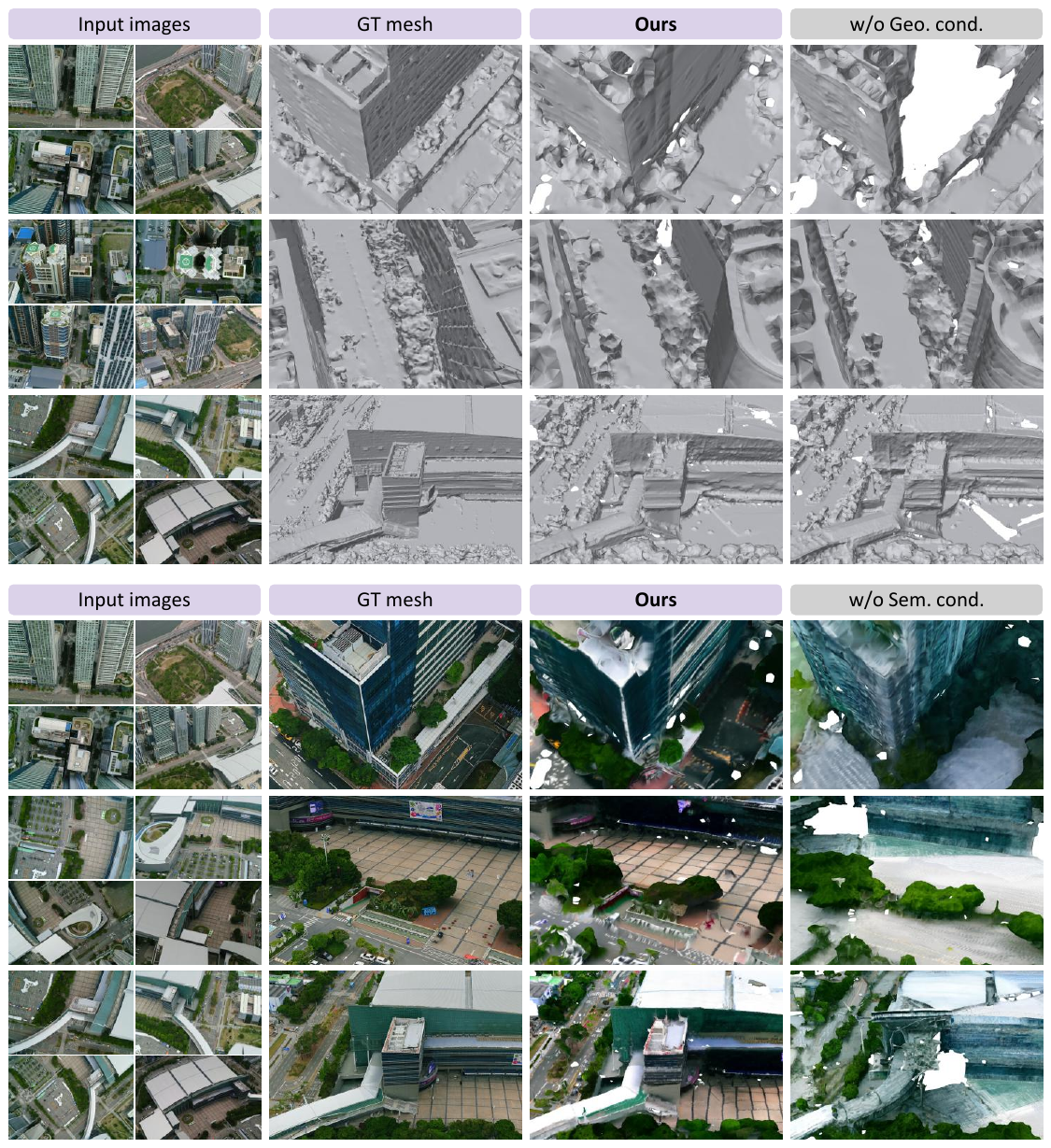}
    \caption{\textbf{Qualitative ablation of Geo-Semantic Conditioning.} Without the geometric condition, holes appear on the roof, and without the semantic condition, the geometry and texture do not follow the input images. The top block compares \ours with w/o geometric condition on untextured meshes, and the bottom block compares it with w/o semantic condition on textured meshes of the same scenes. In each block, the columns show, from left to right, the input images, the ground-truth mesh, \ours, and the variant.}
    \label{fig:supple_ablation_qual_cond}
\end{figure*}

\paragrapht{Geo-Semantic Conditioning.}
\cref{fig:supple_ablation_qual_cond} compares the variants without the geometric or the semantic condition of \cref{tab:ablation_main}.
Without the geometric condition, holes appear on the large roof.
Without the semantic condition, the generated geometry loses the structure of the scene and its texture does not follow the input images.

\paragrapht{Multi-level features.}
\begin{figure*}[tp]
    \centering
    \includegraphics[width=\textwidth]{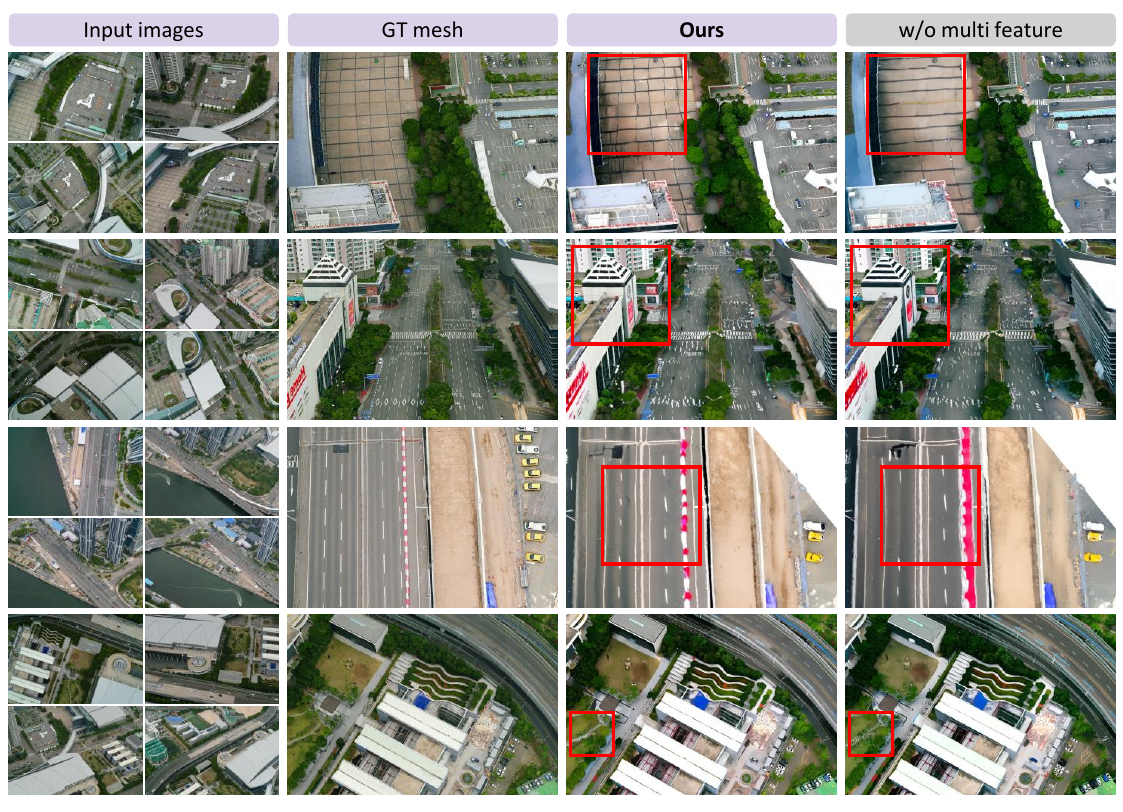}
    \caption{\textbf{Qualitative ablation of the multi-level features.} The multi-level features retain the paving pattern and the signs on the facade (red boxes), which are blurred with the final layer only. From left to right, input images, the ground-truth mesh, the multi-level features (\ours), and the final DINOv3 layer only. Both variants share the same geometry and are shown without texture post-processing.}
    \label{fig:supple_ablation_qual_texture}
\end{figure*}

\cref{fig:supple_ablation_qual_texture} compares the texture model conditioned on the multi-level features of \cref{eq:multilevel} with the one conditioned only on the final DINOv3 layer, under the same setting as \cref{tab:ablation_main}.
The multi-level features retain fine textures such as the paving pattern and the signs on the facade (red boxes), which are blurred with the final layer only.

\begin{figure*}[tp]
    \centering
    \includegraphics[width=\textwidth]{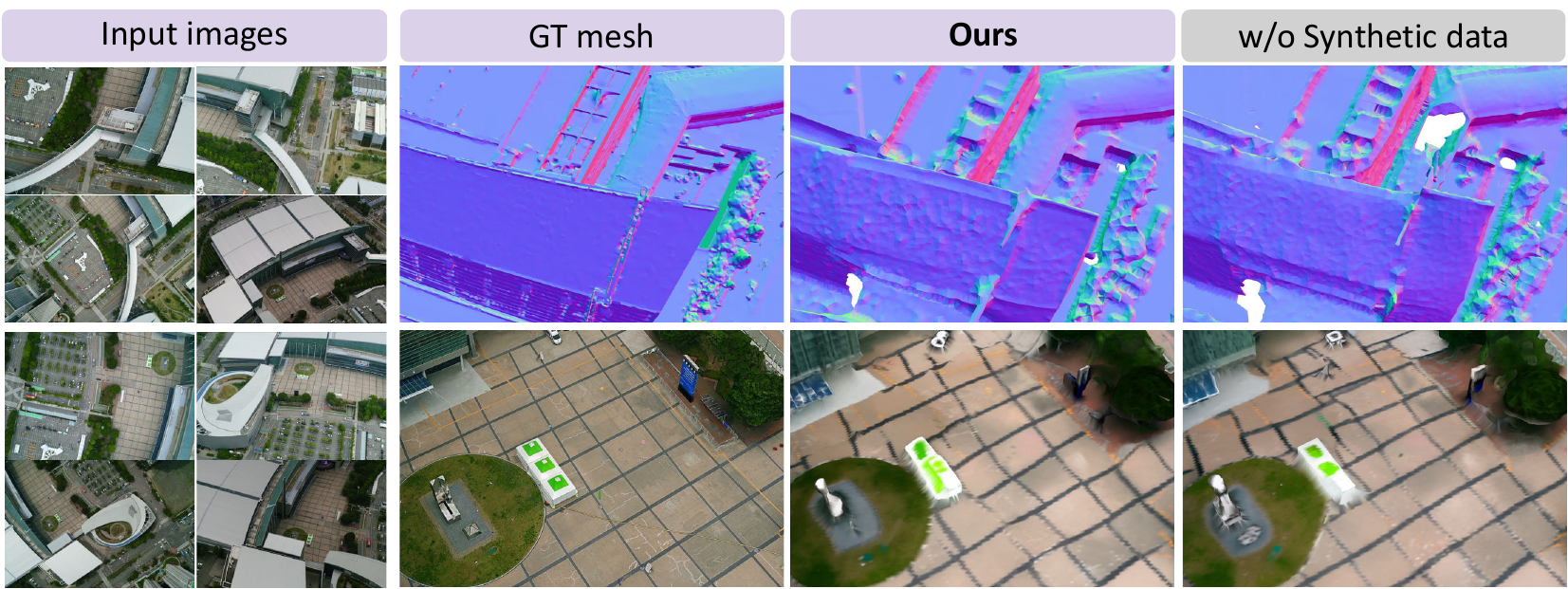}
    \caption{\textbf{Qualitative ablation of the training data.} Without the synthetic data, holes appear in the roof structures, while the textures are similar. From left to right, the columns show the input images, the ground-truth mesh, the models trained on the real and synthetic data (\ours), and the models trained only on the real data.}
    \label{fig:supple_ablation_qual_data}
\end{figure*}

\paragrapht{Training data.}
\cref{fig:supple_ablation_qual_data} compares the models trained only on the real data with those trained on the real and synthetic data (\cref{tab:supple_ablation_data}).
Without the synthetic data, holes appear in the roof structures, while the textures are similar, which agrees with \cref{tab:supple_ablation_data}.

\section{Implementation details}
\label{suppl_sec:implementation}

\subsection{Model and training details}
\label{suppl_sec:impl}
\label{suppl_sec:training_details}
\begin{table*}[tp]
\centering
\caption{\textbf{Training configuration of each model.}}
\label{tab:supple_training_config}
\footnotesize
\begin{threeparttable}
\renewcommand{\arraystretch}{1.12}
\begin{tabularx}{\textwidth}{@{}l>{\raggedright\arraybackslash}X>{\raggedright\arraybackslash}X>{\raggedright\arraybackslash}X@{}}
\toprule
 & \textbf{Voxel model} & \textbf{Mesh model} & \textbf{Texture model} \\
\midrule
Training data & CARLA, Open3Dhk, Real & CARLA, Open3Dhk, Real & Open3Dhk, Real \\

Initialization & TRELLIS.2 sparse structure flow & TRELLIS.2 shape flow (1.3B, 1024) & TRELLIS.2 texture flow (1.3B, 1024) \\
Fine-tuning & Full & LoRA & LoRA \\
LoRA rank / alpha & -- & 8 / 16 & 8 / 16 \\
Trainable parameters & 1,366.69M & 60.30M & 60.30M \\
\midrule
GPUs & 8 & 8 & 8 \\
Global / per-GPU batch size & 64 / 8 & 64 / 8 & 64 / 8 \\
Training iterations & 45k & 35k & 45k \\
\midrule
Optimizer & AdamW, $(\beta_1, \beta_2) = (0.9, 0.95)$, $\epsilon = 10^{-8}$ & Same & Same \\
Learning rate & Pretrained $3 \times 10^{-5}$, new layers $10^{-4}$ & LoRA $3 \times 10^{-5}$, new layers $10^{-4}$ & Same as mesh model \\
Weight decay & 0.01 on weight matrices, 0 on biases and norms & 0.01 on new weight matrices, 0 on LoRA, biases, and norms & Same as mesh model \\
Learning-rate schedule & Linear warm-up for 2k iterations, then constant & Same & Same \\
Gradient clipping & 95th percentile of the last 1k gradient norms, capped at 1.0 & Same & Same \\
\midrule
Timestep sampling & Logit-normal, mean 1.0, std 1.0 & Same & Same \\
Condition dropout (CFG) & 0.1 & 0.1 & 0.1 \\
\bottomrule
\end{tabularx}
\end{threeparttable}
\end{table*}

\paragrapht{Optimization.}
All models are optimized with AdamW~\cite{loshchilov2018decoupled} with $(\beta_1, \beta_2) = (0.9, 0.95)$, $\epsilon = 10^{-8}$, and a weight decay of $0.01$ on the trained weight matrices except the LoRA weights and none on biases and normalization layers, using a linear warm-up over the first $2$k iterations followed by a constant learning rate. The voxel model is fully fine-tuned with a learning rate of $3 \times 10^{-5}$ for the pretrained layers and $10^{-4}$ for the newly added layers, for $45$k iterations. The mesh and texture models are fine-tuned with LoRA~\cite{hu2022lora} with a learning rate of $3 \times 10^{-5}$ for the LoRA parameters and $10^{-4}$ for the newly added layers, for $35$k and $45$k iterations, respectively. All models are trained with a batch size of $64$ on $8$ NVIDIA H100 GPUs. \cref{tab:supple_training_config} summarizes the full configuration.

\paragrapht{LoRA.}
We apply LoRA~\cite{hu2022lora} of rank $8$ and $\alpha = 16$ to the query--key--value and output projections of the self-attention and the query, key--value, and output projections of the cross-attention in every block of the mesh and texture models. The remaining pretrained weights are frozen.

\paragrapht{Newly added layers and initialization.}
We add the following layers to the pretrained models.
$\phi_{\mathrm{geo}}$ (\cref{eq:geo_tokens}) replaces the input layer of the voxel model and takes the $10$ channels of $\mathbf{z}_t$, $\mathbf{c}_{\mathrm{geo}}$, and the coverage channel (\cref{suppl_sec:geosem}). Its weights and bias for $\mathbf{z}_t$ are copied from the pretrained input layer, and its weights for $\mathbf{c}_{\mathrm{geo}}$ and the coverage channel are initialized to zero.
$\phi^{(b)}_{\mathrm{sem}}$ (\cref{eq:sem_add}) is added to each block $b$ of the voxel, mesh, and texture models, with zero-initialized weights and bias.
$\phi^{(s)}_{\mathrm{sc}}$ (\cref{eq:mvc_shortcut}) is added to each of the $B_{\mathrm{dec}}$ decoder blocks of the voxel model as a residual, $\mathbf{Y}^{(s-1)} + \phi^{(s)}_{\mathrm{sc}}([\mathbf{Y}^{(s-1)} ; \mathbf{H}^{(0)}])$, with zero-initialized weights and bias, so that each decoder block initially receives the same input as in the pretrained model.
The learnable mask token $\mathbf{u}$ (\cref{eq:mvc_decoder_input}) is initialized to zero.
The encoder $\mathcal{E}_\theta$ and the decoder $\mathcal{D}_\theta$ are initialized from the corresponding blocks of the pretrained voxel model.

\paragrapht{Image features.}
All models use the patch features of DINOv3-L~\cite{simeoni2025dinov3}, which has $L = 24$ layers, at an input resolution of $1280 \times 704$. Each $756 \times 504$ aerial image is resized to $1056 \times 704$ with its aspect ratio preserved and padded with $112$ black pixels on the left and right, which gives $80 \times 44$ patches of $16 \times 16$ pixels. The voxel and mesh models use the final-layer features, while the texture model sums the features of the layers $\mathcal{S}_{\mathrm{lvl}} = \{12, 14, \dots, 24\}$ ($N_{\mathrm{lvl}} = 7$, counted from $1$) of the $L = 24$ layers (\cref{eq:multilevel}).

\paragrapht{Cross-attention views.}
The voxel model attends to the features of one input view, and the mesh and texture models to those of three input views, whose features are concatenated along the token dimension. At inference, these are the views with the highest score $S_{ij}$, the fraction of the pixels of image $j$ that fall into chunk $i$ (\cref{suppl_sec:dataset_pairing}). During training, the voxel model uses the first selected view, and the mesh and texture models use three views drawn at random from the selected ones.

\paragrapht{Input views.}
During training of all three models, each chunk is paired with a number of input views drawn uniformly from $\{2, \dots, \min(16, |\mathcal{I}_i|)\}$ among its candidate images $\mathcal{I}_i$ (\cref{suppl_sec:dataset_pairing}), or a single view if only one candidate exists. The first view is drawn at random, and each subsequent view is the candidate with the largest weighted count of the voxels it observes, where a voxel counts $1$ if no selected view observes it yet, and $0.1$ or $0.01$ if one or two selected views already observe it.

\paragrapht{Sampling.}
During training, we drop the semantic condition $\mathbf{c}_{\mathrm{sem}}$ and the image features of the cross-attention together with a probability of $0.1$ for classifier-free guidance, and sample the timestep from a logit-normal distribution with mean $1.0$ and standard deviation $1.0$. At inference, we sample each of the three models with $12$ Euler steps, the default of TRELLIS.2~\cite{xiang2026native}, without a timestep shift, with a classifier-free guidance scale of $3.0$ for the voxel and mesh models and $1.0$ for the texture model. The unconditional branch drops only $\mathbf{c}_{\mathrm{sem}}$ and the image features of the cross-attention and keeps $\mathbf{c}_{\mathrm{geo}}$. \ours-Fast distills each model from these $12$ steps to $3$ steps.

\paragrapht{Mask sampling.}
We draw the mask ratio $r$ from $\mathcal{U}(0, r_{\max})$ with $r_{\max} = 0.4$ for each training sample and select $\lfloor r N_{\mathrm{lat}}^3 \rfloor$ tokens uniformly at random without replacement as the masked tokens. Since each GPU processes its batch of $8$ as eight micro-batches of one sample with gradient accumulation, every sample receives its own ratio and mask, and a global batch of $64$ mixes $64$ mask ratios.

\paragrapht{\ours-Fast.}
\label{suppl_sec:fast}
\ours-Fast distills each of the three models of \ours, sampled with $12$ Euler steps, into a student that generates in $3$ steps, following \citet{meng2023distillation}.
Each student is initialized from the corresponding model of \ours and trained in three phases with the teacher frozen.
The first phase distills classifier-free guidance into the student at $12$ steps through a new guidance embedding that takes the guidance scale as input, so that each step needs a single forward pass.
The next two phases halve the number of steps progressively, from $12$ to $6$ and from $6$ to $3$.
In all three phases, the guidance scale is set to $3$ for half of the training samples and drawn from $\mathcal{U}(1, 5)$ for the other half.
As in \ours, the voxel model is fully fine-tuned, and the mesh and texture models keep the same LoRA (\cref{suppl_sec:impl}), with the same training data and split.
Each phase takes $1{,}000$ iterations with the same GPUs and batch size as in \cref{tab:supple_training_config}, using AdamW with the same $(\beta_1, \beta_2)$ and $\epsilon$, a learning rate of $3 \times 10^{-6}$ for the pretrained and LoRA weights and $10^{-5}$ for the guidance embedding, a linear warm-up over $200$ iterations, and an EMA with a decay of $0.9995$.
For each phase, we select, on the validation set, the checkpoint with the highest IoU, the lowest CD, and the highest PSNR for the voxel, mesh, and texture models, respectively, among those with and without EMA at $500$ and $1{,}000$ iterations.
At inference, each student takes a guidance scale of $3.0$. Using $1.0$ for the texture student instead, as in \ours, changes the PSNR by less than $0.1\,\mathrm{dB}$, the SSIM and LPIPS by less than $0.001$, the KID by at most $4.1$, and the DINO feature similarity by at most $0.004$ on \textit{Bexco-bench} in both settings, so we keep $3.0$.

\subsection{Geo-Semantic Conditioning}
\label{suppl_sec:geosem}

\paragrapht{Geometric condition.}
We compute the geometric condition $\mathbf{c}_{\mathrm{geo}}$ (\cref{sec:method_geosem}) from the depth maps estimated in \cref{suppl_sec:dataset_depth}.
We unproject every pixel except those with invalid depth, \ie, NaN, infinite, or non-positive values.
We first voxelize the point cloud $\mathcal{P}$ (\cref{eq:pointcloud}) on the $N_{\mathrm{occ}}^3$ occupancy grid, where a voxel is occupied if it contains a point, and then pool the result to the $N_{\mathrm{lat}}^3$ latent grid over blocks of $4^3$ voxels, so that a cell of $\mathbf{c}_{\mathrm{geo}}$ is occupied if any voxel in its block is occupied.
Since a cell spans $6.25\,\mathrm{m}$, this occupancy is coarse. We therefore also feed $\phi_{\mathrm{geo}}$ a coverage channel, the fraction of occupied voxels in each block, which \cref{eq:geo_tokens} omits for brevity.
During training, we drop $\mathbf{c}_{\mathrm{geo}}$ and the coverage channel together by setting them to zero with a probability of $0.05$, to make the training robust to a missing or unreliable geometric condition.

\paragrapht{Semantic feature aggregation.}
We compute the semantic condition $\mathbf{c}_{\mathrm{sem}}$ (\cref{sec:method_geosem}) with an IBRNet-style multi-view feature aggregator~\cite{wang2021ibrnet,schmid2026genrecon,niu2026worldsculpt}, which has the same form in all three models.
The token positions $\mathbf{p}_k$ are the centers of the $N_{\mathrm{lat}}^3$ cells for the voxel model and of the active voxels of the $N_{\mathrm{occ}}^3$ grid for the mesh and texture models.
For each token $k$, we project $\mathbf{p}_k$ into each of the $N$ input views and bilinearly sample the image feature $\mathbf{f}_{jk} = \mathbf{F}_j\big(\pi_j(\mathbf{p}_k)\big)$ for the views $j \in \mathcal{J}_k$ in which $\mathbf{p}_k$ lies in front of the camera and projects inside the image. The texture model samples the multi-level features $\tilde{\mathbf{F}}_j$ (\cref{eq:multilevel}) instead of $\mathbf{F}_j$.
Since the number of views varies across chunks, we make the aggregator invariant to their number and order. It first computes the mean and the variance of the features over the views,
\begin{equation}
  \bar{\mathbf{f}}_k = \frac{1}{|\mathcal{J}_k|} \sum_{j \in \mathcal{J}_k} \mathbf{f}_{jk},
  \qquad
  \mathbf{s}_k = \frac{1}{|\mathcal{J}_k|} \sum_{j \in \mathcal{J}_k} \mathbf{f}_{jk} \odot \mathbf{f}_{jk} - \bar{\mathbf{f}}_k \odot \bar{\mathbf{f}}_k,
\end{equation}
where $\odot$ denotes element-wise multiplication. A residual MLP $\phi_{\mathrm{res}}$ and a weight MLP $\phi_{\mathrm{wt}}$ take each view's feature together with these statistics, and the aggregated feature is the mean plus a weighted residual,
\begin{equation}
\begin{aligned}
  \mathbf{c}_{\mathrm{sem},k} &= \bar{\mathbf{f}}_k + \sum_{j \in \mathcal{J}_k} \alpha_{jk}\, \phi_{\mathrm{res}}\big([\mathbf{f}_{jk} ; \bar{\mathbf{f}}_k ; \mathbf{s}_k]\big), \\
  \alpha_{jk} &= \frac{\exp \phi_{\mathrm{wt}}([\mathbf{f}_{jk} ; \bar{\mathbf{f}}_k ; \mathbf{s}_k])}{\sum_{j' \in \mathcal{J}_k} \exp \phi_{\mathrm{wt}}([\mathbf{f}_{j'k} ; \bar{\mathbf{f}}_k ; \mathbf{s}_k])}.
\end{aligned}
\end{equation}
$\phi_{\mathrm{res}}$ and $\phi_{\mathrm{wt}}$ consist of three and two layers, respectively.
The last layer of $\phi_{\mathrm{res}}$ is initialized to zero, so the aggregator starts from the mean over the views and learns view-dependent corrections during training.
We set $\mathbf{c}_{\mathrm{sem},k} = \mathbf{0}$ for the tokens with $\mathcal{J}_k = \emptyset$.

\subsection{Texture post-processing}
\label{supple_sce:texture_optimization}
This section details the texture post-processing of \cref{sec:method_texture}. We first review texture baking and then describe its two steps, mesh-aligned camera refinement and transient-aware view selection. We apply the post-processing to each chunk with its own input views and write the resulting colors to the vertices of the city mesh, without using the held-out images.

\paragrapht{Texture baking.}
\label{sec:prelim_texture}
Texture baking transfers the colors of images with known cameras onto the surface of a mesh to form its texture.
Given a mesh $\hat{M}$, images $\{\mathbf{I}_j\}_{j=1}^{N}$ (the input views of a chunk), and their cameras $\{C_j\}_{j=1}^{N}$, we denote by $\mathbf{o}_{jf}$ the color of $\mathbf{I}_j$ at the projection of the center $\mathbf{x}_f$ of face $f$ of $\hat{M}$, and by $w_{jf}$ the image area that the face covers in $\mathbf{I}_j$, which is zero when the face is not visible in $\mathbf{I}_j$.
Each camera $C_j = (\mathbf{K}_j, \mathbf{T}_j)$ consists of the intrinsics $\mathbf{K}_j$ and the extrinsics $\mathbf{T}_j$.
A simple approach colors each face with the average of $\mathbf{o}_{jf}$ over the observing images, weighted by $w_{jf}$, but this blurs the texture when the cameras or geometry are misaligned.

\paragrapht{MRF view selection.}
\citet{waechter2014let} color each face with a single image. For each face, their method chooses an image that observes it, while assigning the same image to adjacent faces where possible.
Let $j_f \in \{1, \dots, N\}$ denote the index of the image chosen for face $f$, where only the images with $w_{jf} > 0$ are candidates, and let $\mathbf{j} = (j_f)_f$ denote the choices for all faces. The method finds $\mathbf{j}$ by minimizing a Markov random field (MRF) energy as follows:
\begin{equation}
  E(\mathbf{j}) = \sum_f \Phi_f(j_f) + \beta \sum_f \sum_{f' \in \mathcal{N}_f} \mathbb{I}[\,j_f \neq j_{f'}\,],
  \label{eq:prelim_mrf}
\end{equation}
where $\mathcal{N}_f$ denotes the faces adjacent to face $f$.
The data term $\Phi_f(j_f)$ is the cost of coloring face $f$ with $\mathbf{I}_{j_f}$, and the smoothness term, weighted by $\beta$, penalizes adjacent faces colored with different images. We refer to texture baking with this view selection as MRF baking.

\paragrapht{Camera refinement.}
Baking assumes that the cameras are accurately aligned with the mesh. When they are misaligned, \citet{zhou2014color} refine the cameras so that the images observing the same face agree in color at its projection.
Since color varies with illumination, alignment can instead be measured on gradients.
Normalized Gradient Fields (NGF)~\cite{haber2006intensity} measure the alignment of two images by comparing only the directions of their gradients, regardless of magnitude and sign.

\subsubsection{Mesh-aligned camera refinement}
A generated mesh deviates from the true geometry, so the given cameras are not aligned with it. We therefore refine the extrinsic parameters of each camera with respect to the generated mesh, combining two objectives. The photometric objective follows color map optimization~\cite{zhou2014color}, where we weight each observation by its footprint $w_{jf}$ and apply the Charbonnier penalty~\cite{charbonnier1994two} so that moving objects and shadows do not dominate the loss. The edge-alignment objective aligns the edges of each image with the creases and height steps of the mesh, which we extract from its rendered normal and inverse depth maps, and measures their alignment with NGF~\cite{haber2006intensity}.
We start from the given cameras and keep the intrinsics fixed. The rotation is parameterized by an axis-angle vector and the translation by a 3D vector. The color $\mathbf{o}_{jf} = \mathbf{I}_j\big(\pi(C_j, \mathbf{x}_f)\big)$ is read at the projection $\pi(C_j, \mathbf{x}_f)$ of $\mathbf{x}_f$ in $\mathbf{I}_j$ by bilinear interpolation.
The footprint $w_{jf}$ is obtained by rendering the mesh with a differentiable rasterizer and differentiating the rendered image of $C_j$ with respect to the color of face $f$, which gives the area the face covers without per-face rasterization.

\paragrapht{Photometric objective.}
For each face $f$, we compute the weighted mean of its observations,
\begin{equation}
  \boldsymbol{\mu}_f = \sum_j \bar w_{jf}\,\mathbf{o}_{jf},
  \qquad \bar w_{jf} = \frac{w_{jf}}{\sum_{j'} w_{j'f}},
\end{equation}
and penalize the deviation of each observation from it,
\begin{equation}
  \mathcal{L}_\mathrm{photo} = \sum_{f}\sum_{j} \bar w_{jf}\,\rho\big(\mathbf{o}_{jf} - \boldsymbol{\mu}_f\big),
\end{equation}
where $\rho(\mathbf{r}) = \sqrt{\|\mathbf{r}\|^2 + \delta^2}$ is the Charbonnier penalty~\cite{charbonnier1994two} with $\delta^2 = 10^{-4}$. It grows linearly for large residuals, so observations that disagree strongly, \eg, due to moving objects or shadows, do not dominate the loss, while it remains smooth near zero. We keep the gradient through $\boldsymbol{\mu}_f$, so that all cameras are pulled toward one another without a reference image. At each iteration, we sample vertices across chunks using a total sampling budget of approximately $120$k.

\paragrapht{Edge-alignment objective.}
$\mathcal{L}_\mathrm{photo}$ aligns the images to one another but does not constrain their alignment to the mesh. We therefore align the edges of each image with the edges of the mesh, which are invariant to illumination and capture conditions. On the image side, we compute the luminance gradient $\mathbf{g}_j$. On the mesh side, we render the mesh from the initial camera $C_j$ into a four-channel geometry map $\boldsymbol{\Psi}_j = [\,\mathbf{n}_j\,|\,1/z_j\,]$, consisting of the surface normal and the inverse depth, and compute the gradient $\nabla \boldsymbol{\Psi}_j^c$ of each channel $c \in \{1, \dots, 4\}$. The normal channels respond to changes in surface orientation, such as roof and wall corners. The depth channel responds to height steps between surfaces with the same orientation, such as a flat roof and the ground below it, whose normals are identical. We use the inverse depth so that depth differences at far distances do not dominate the gradient.
For every pixel $p$ with a nonzero mesh gradient, we record the surface point $\mathbf{X}_p$ visible at $p$, and denote this set of pixels by $\mathcal{G}_j$. The maps $\boldsymbol{\Psi}_j$, the sets $\mathcal{G}_j$, and the points $\mathbf{X}_p$ are computed once from the initial cameras at a resolution of $384 \times 256$ pixels, sampling up to $30$k pixel locations per image at each scale. During optimization, we project $\mathbf{X}_p$ with the current camera, read the image gradient $\tilde{\mathbf{g}}_{jp} = \mathbf{g}_j(\pi(C_j, \mathbf{X}_p))$, and measure its alignment with $\nabla \boldsymbol{\Psi}_j^c(p)$ by NGF~\cite{haber2006intensity},
\begin{equation}
  s_{jp}^{c} = \frac{\big(\nabla \boldsymbol{\Psi}_j^c(p)^{\top}\tilde{\mathbf{g}}_{jp}\big)^2}
  {\big(\|\nabla \boldsymbol{\Psi}_j^c(p)\|^2 + \eta_{\Psi,c}^2\big)\big(\|\tilde{\mathbf{g}}_{jp}\|^2 + \eta_{g}^2\big)},
\end{equation}
which approaches one when the two edges are parallel, regardless of their polarity. The constants $\eta_{\Psi,c}$ and $\eta_g$ are the mean gradient magnitudes of channel $c$ and of the image, respectively, and suppress weak gradients from flat regions and noise. The edge-alignment loss is
\begin{equation}
  \mathcal{L}_\mathrm{edge} = -\sum_{j=1}^{N} \frac{1}{4|\mathcal{G}_j|} \sum_{p \in \mathcal{G}_j} \sum_{c=1}^{4} s_{jp}^{c}.
\end{equation}

\paragrapht{Optimization.}
The final objective is
\begin{equation}
  \mathcal{L}_{\mathrm{cam}} = \mathcal{L}_\mathrm{photo} + \lambda_\mathrm{edge}\,\mathcal{L}_\mathrm{edge} + \lambda_\mathrm{reg}\,\mathcal{L}_\mathrm{reg},
\end{equation}
where $\mathcal{L}_\mathrm{reg}$ is the sum of the squared rotation and translation offsets from the initial cameras, normalized by $\sigma_{\mathrm{rot}} = 0.01\,\mathrm{rad}$ and $\sigma_{\mathrm{trans}} = 2\,\mathrm{m}$, respectively. We set $\lambda_\mathrm{edge} = 0.5$ and $\lambda_\mathrm{reg} = 10^{-3}$, and minimize $\mathcal{L}_{\mathrm{cam}}$ with Adam~\cite{kingma2015adam} for $300$ iterations with learning rates of $3 \times 10^{-4}$ for the rotation and $5 \times 10^{-2}$ for the translation. Both $\mathcal{L}_\mathrm{photo}$ and $\mathcal{L}_\mathrm{edge}$ losses are computed in a coarse-to-fine manner on images blurred by a Gaussian with $\sigma = 4$, $2$, and $1$ pixels, each for a third of the iterations, so that large misalignments are first captured and then refined.

\subsubsection{Transient-aware view selection}
With the refined cameras, we recompute the footprints and select the image that colors each block by solving the MRF~\cite{waechter2014let} in \cref{eq:prelim_mrf}. However, a transient object appears in only some of the images that observe a surface. Solving the MRF on such inconsistent observations bakes parts of the object onto the surface as ghosting artifacts, whereas removing all detected objects would also erase static ones, such as parked vehicles. We therefore detect potentially transient objects in each aerial image with Segment Anything Model 3 (SAM~3)~\cite{carion2026sam} and penalize the images in which a detected object disagrees in color with the other images, so moving objects are avoided while static ones, which appear consistently across images, are preserved.

\paragrapht{View selection.}
We solve \cref{eq:prelim_mrf} over blocks of $4^3$ voxels of the $1024^3$ grid of each chunk ($0.39\,\mathrm{m}$) instead of faces, with $6$-connected blocks as neighbors, and color each vertex from the image selected for its block, or from the visible image with the largest footprint if that image does not observe the vertex. We minimize the energy with loopy belief propagation for $40$ iterations with $\beta = 0.5$. The data term of a block decreases with its footprint in the image and increases with the distance between its color in the image and the median color over the candidates.

\paragrapht{Static and transient objects.}
For each instance $a$ detected by SAM~3 in image $\mathbf{I}_j$, let $\mathcal{B}_{ja}$ be the blocks it covers. A moving object appears in only some of the images that observe these blocks, so its colors disagree with the other images there, whereas a parked vehicle appears in all of them. We measure this disagreement as
\begin{equation}
  s_{ja} = \frac{\sum_{b \in \mathcal{B}_{ja}} w_{jb}\, e_{jb}}{\sum_{b \in \mathcal{B}_{ja}} w_{jb}}, \qquad
  e_{jb} = \min\Big(\frac{\|\mathbf{o}_{jb} - \mathbf{m}_b\|_1}{0.36}, 1\Big),
  \label{eq:supple_transient_score}
\end{equation}
where $w_{jb}$ is the footprint of block $b$ in $\mathbf{I}_j$, $\mathbf{o}_{jb}$ its color in $\mathbf{I}_j$ with RGB values in $[0, 1]$, and $\mathbf{m}_b$ the median color over the candidates. We add $\gamma s_{ja}$ with $\gamma = 0.5$ to the data term of these blocks for $\mathbf{I}_j$, so the MRF avoids coloring the surface under a moving object from the image that shows it, while static objects, whose colors agree across images, are kept. \cref{fig:suppl_dyn_det} shows these scores for parked and moving vehicles.

\subsection{Inference details}
\label{suppl_sec:inference}
\paragrapht{Chunk planning.}
We estimate the depth of each input image with DA3 in the same pose-conditioned multi-view setting as for the training data (\cref{suppl_sec:dataset_depth}), but without the SfM rescaling.
Neighboring chunks overlap by $6.25\,\mathrm{m}$ at inference, whereas they overlap by $10\,\mathrm{m}$ in training (\cref{suppl_sec:dataset_chunk}).
This overlap spans exactly four voxels of the $64^3$ occupancy grid and one cell of the $16^3$ voxel-model latent, so that neighboring chunks share whole latent cells, whose latents are averaged cell by cell during assembly.

\paragrapht{Input view selection.}
For each chunk $\mathcal{C}_i$, the candidate images $\mathcal{I}_i$ are the images whose score $S_{ij}$ exceeds the threshold $\tau$ (\cref{suppl_sec:dataset_pairing}).
Among the candidates, we first select the image with the highest $S_{ij}$ and then add images one at a time to maximize the number of voxels in the union of the observed voxels $\mathcal{V}_{ij}$ of the selected images, until $N$ images are selected.
During training, the selection differs in two ways (\cref{suppl_sec:impl}). The first image is drawn at random, and voxels already observed by the selected images still count with lower weights.

\paragrapht{Assembly.}
At every denoising step, each chunk is updated with its own conditions, and the latents in the region shared by neighboring chunks are replaced by their average.
After the last step of the voxel model, the merged voxel-model latent is decoded once into the occupancy of the city.
The mesh and texture models are run in the same manner on the resulting active voxels, and their merged latents are decoded once into the city mesh.

\section{Training dataset}
\label{suppl_sec:dataset}
\label{supple_sec:dataset_const}
\begin{figure*}[tp]
    \centering
    \includegraphics[width=\textwidth]{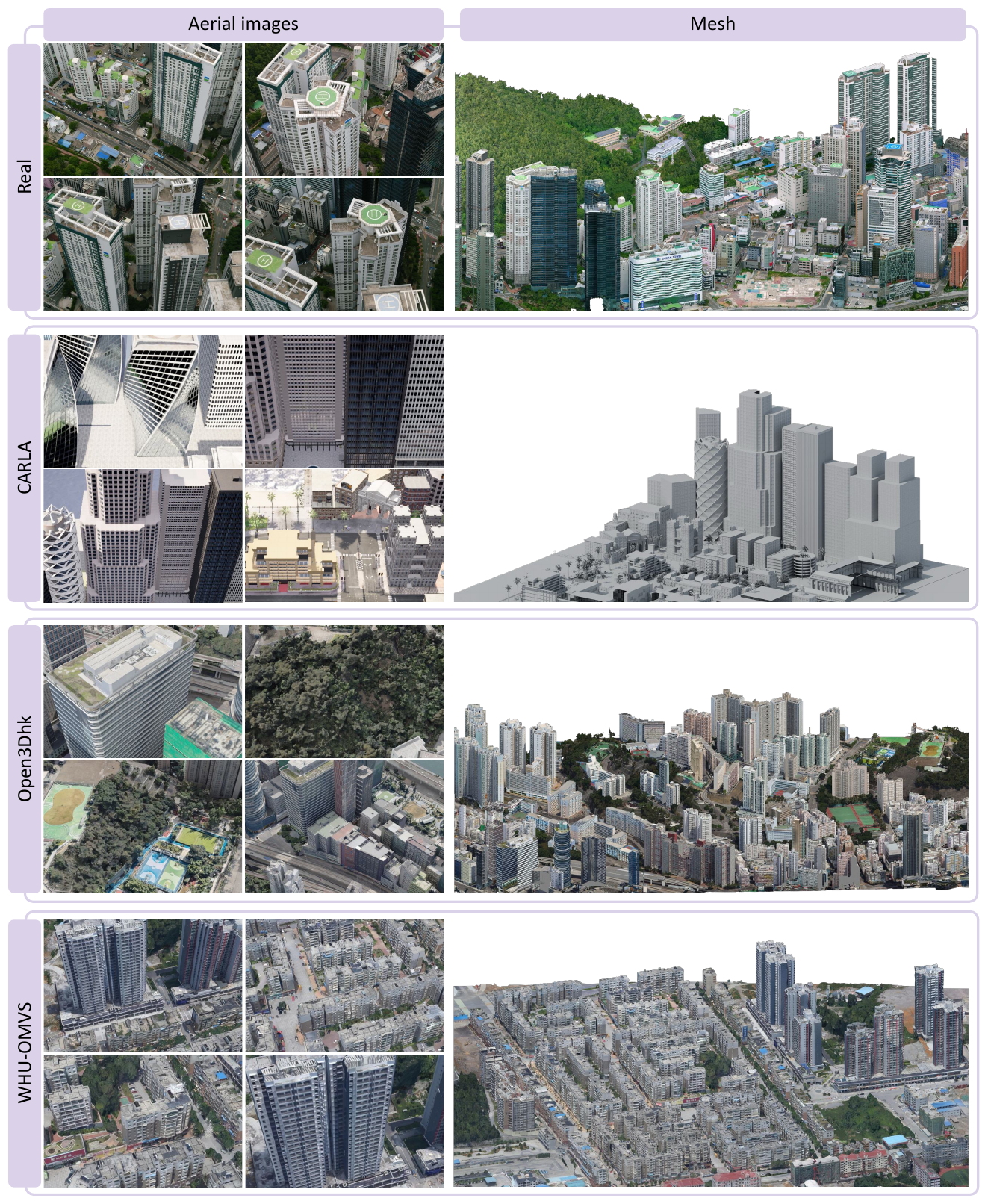}
    \caption{\textbf{Dataset overview.} Four aerial images and the mesh of each data source. The real data and Open3Dhk provide textured meshes, CARLA provides untextured meshes, and WHU-OMVS is used only for evaluation.}
    \label{fig:suppl_dataset}
\end{figure*}

The training dataset consists of real aerial images captured over South Korea (\cref{suppl_sec:dataset_real}) and synthetic aerial images rendered from the city meshes of CARLA~\cite{dosovitskiy2017carla} and Open3Dhk~\cite{landsd_3dvm_tile} (\cref{suppl_sec:dataset_synth}).
All data is processed by the same pipeline (\cref{suppl_sec:preprocess}), and \cref{fig:suppl_dataset} and \cref{tab:supple_dataset_stats} give an overview and the statistics. We reserve a subset of the CARLA, Open3Dhk, and real data as a validation set, which is not used for training. %
\begin{table}[H]
\centering
\caption{\textbf{Statistics of the training data.} Synthetic data consists of images rendered from the meshes, and real data consists of aerial photographs. Area is the ground area of the chunks, and Images is the number of the unique camera viewpoints paired with at least one chunk. Each CARLA viewpoint is rendered under three weather conditions, which gives $74{,}406$ images.}
\label{tab:supple_dataset_stats}
\footnotesize
\setlength{\tabcolsep}{3.4pt}
\begin{tabular}{l l c r r r}
\toprule
Dataset & Type & Texture & Area (km$^2$) & Chunks & Images \\
\midrule
CARLA~\cite{dosovitskiy2017carla}    & Synthetic & $\times$     & 29.62 & 6,121 & 24,802  \\
Open3Dhk~\cite{landsd_3dvm_tile}     & Synthetic & $\checkmark$ & 16.26 & 2,917 & 32,376  \\
South Korea                          & Real      & $\checkmark$ & 42.16 & 6,275 & 116,374 \\
\bottomrule
\end{tabular}
\end{table}

\subsection{Real dataset}
\label{suppl_sec:dataset_real}
\label{suppl_sec:real_dataset}
\begin{figure*}[tp]
    \centering
    \includegraphics[width=\textwidth]{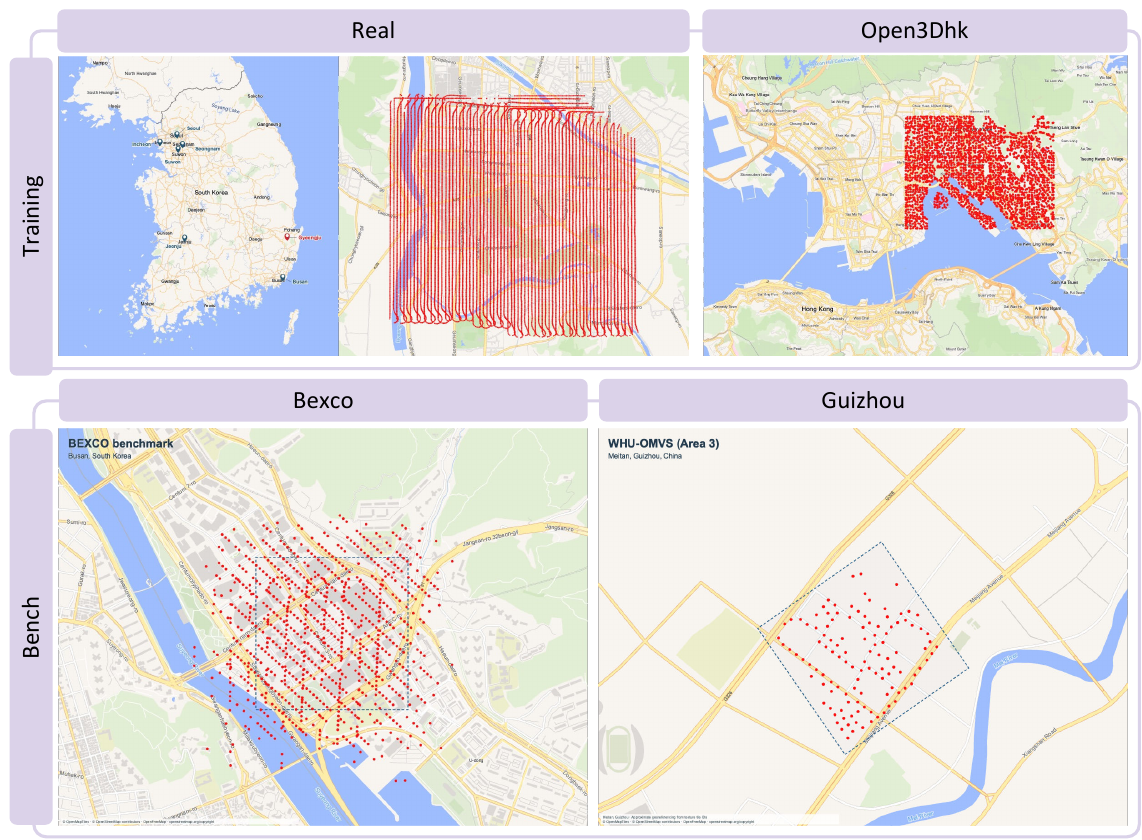}
    \caption{\textbf{Camera positions of the aerial images.} Red marks are the camera positions of the aerial images. The top row shows the training data, with the sites of the real data on the map of South Korea and one site enlarged, and the Open3Dhk area in Hong Kong. The bottom row shows Bexco and WHU-OMVS area3, which are used for evaluation, where the dashed boxes mark the evaluated regions.}
    \label{fig:suppl_coverage_area}
\end{figure*}

\paragrapht{Sites.}
The real training dataset covers nine sites in South Korea (\cref{fig:suppl_coverage_area}). The nine training sites are Yeouido, COEX, Songdo Central Park, Suwon Hwaseong, Busan Marine City, Jeonju Hanok Village, the Gyeongju Bomun convention area, the Gyeongju Cheomseongdae historic area, and an office district in Seongnam. They cover dense high-rise business districts (\eg, Yeouido, COEX, and Marine City), new high-rise towns (Songdo), and low-rise historic areas with traditional buildings (\eg, Suwon Hwaseong, Jeonju, and Cheomseongdae). Six of the nine sites are captured under a commissioned data-collection agreement with a surveying contractor, and the descriptions below refer to these sites.

\paragrapht{Image capture.}
The images are captured by unmanned aerial vehicles with a five-direction camera rig, which records one nadir and four oblique views at each exposure. The flights follow a grid pattern with $70\%$ forward and side overlap at an altitude of about $260\,\mathrm{m}$, and the raw images have a resolution of $6{,}144 \times 4{,}096$, which corresponds to a ground sampling distance of about $4\,\mathrm{cm}$. The flights are scheduled between 11:00 and 14:00 on clear days to reduce cast shadows, haze, and fine dust.
For Yeouido, COEX, and Marine City, low-altitude images are additionally captured along the roads at an altitude of about $60$--$80\,\mathrm{m}$, with a ground sampling distance below $3\,\mathrm{cm}$.

\paragrapht{Camera poses.}
The camera poses are estimated by aerotriangulation. To place them in a geographic coordinate system at metric scale, ground control points are surveyed on site with Global Navigation Satellite System (GNSS) receivers and identified in the images. For the low-altitude images of Yeouido, which come from an earlier capture, the ground control points are instead obtained from existing orthophotos and digital elevation models. We use these poses as the ground-truth camera poses. Each image also carries its GNSS coordinates and capture timestamp.

\paragrapht{Meshes.}
The ground-truth meshes are built in two steps. First, textured meshes are reconstructed by photogrammetry from the aerotriangulated aerial images, using a denser set of images than the one used for training, with a texture resolution of about $4\,\mathrm{cm}$. Second, the reconstructed meshes are edited manually. Severely erroneous geometry and textures are corrected, buildings cut at the boundary of a site are completed or removed, and the boundaries with water and the surrounding terrain are blended.

\paragrapht{Flight approval and security filtering.}
Korean regulations restrict both aerial photography and the release of spatial data that depict security-sensitive facilities.
All flights are therefore conducted with government approval and within the regulatory altitude limits, and security-sensitive facilities are camouflaged in the geometry and texture of the meshes.
All data used in this work is derived from these security-processed meshes.

\subsection{Synthetic dataset}
\label{suppl_sec:dataset_synth}
\paragrapht{Sites.}
For CARLA~\cite{dosovitskiy2017carla}, we use the city maps of ten towns (Town01--07, Town12, Town13, and Town15) for training.
Since the CARLA meshes do not provide textures, we use them only for training the voxel and mesh models. Open3Dhk~\cite{landsd_3dvm_tile} provides textured photogrammetric meshes of Hong Kong, of which we use an area in eastern Kowloon (\cref{fig:suppl_coverage_area}).
Although these meshes model a real city, we treat Open3Dhk as synthetic data, since its aerial images are rendered from meshes and not captured on site.

\paragrapht{Image rendering.}
\label{suppl_sec:dataset_image}
We render the aerial images of the synthetic dataset. We first define capture points, which are locations on the ground above which cameras are placed.
For CARLA~\cite{dosovitskiy2017carla}, road points are sampled along the road network, and aerial points are selected as a spatially uniform subset of the road points. For Open3Dhk~\cite{landsd_3dvm_tile}, which does not provide a road network, aerial points are sampled on a regular grid, keeping only points on open, non-water ground.
For the road-view filter (\cref{supple_sec:chunk_filter_2}), we place road-view cameras at street level on every road point of CARLA~\cite{dosovitskiy2017carla}, facing eight horizontal directions at $45^\circ$ intervals.
For aerial images, cameras are placed above each aerial point at two altitudes of $200\,\mathrm{m}$ and $300\,\mathrm{m}$ above the ground for CARLA~\cite{dosovitskiy2017carla} and Open3Dhk~\cite{landsd_3dvm_tile}.
At each altitude, we render six views, consisting of four oblique views pitched down by $45^\circ$ toward the four cardinal directions, one view pitched down by $85^\circ$, and one top-down view.
All aerial views use a camera with a $37.0^\circ \times 25.2^\circ$ field of view.
For data augmentation, CARLA~\cite{dosovitskiy2017carla} images are rendered under three weather conditions (ClearNoon, ClearSunset, and CloudyNoon).

\subsection{Data preprocessing}
\label{suppl_sec:preprocess}
The data preprocessing pipeline partitions each city into chunks, estimates the depth of each aerial image, and pairs each chunk with the images that observe it.

\subsubsection{City chunks}
\label{suppl_sec:dataset_chunk}
The city mesh is partitioned into cubic chunks $\mathcal{C}_i$ with a side length of $100\,\mathrm{m}$, stacked along all three axes so that tall structures are fully covered.
We clip the city mesh to each chunk $\mathcal{C}_i$ to obtain the chunk mesh and voxelize its surface into the occupancy grid $\mathbf{O}_i$ at a resolution of $N_{\mathrm{occ}} = 64$, so that each voxel spans about $1.56\,\mathrm{m}$. We then encode the occupancy, the chunk mesh, and its texture with the pretrained encoders of TRELLIS.2~\cite{xiang2026native} into the target latents of the voxel, mesh, and texture models. The voxel-model latent lies on a grid of resolution $N_{\mathrm{lat}} = 16$. Since the CARLA~\cite{dosovitskiy2017carla} meshes are untextured, their chunks provide only the targets of the voxel and mesh models.
Neighboring chunks overlap by $10\,\mathrm{m}$ in the training dataset. %
We then apply two chunk filters to discard chunks that do not provide meaningful supervision in the training dataset.

\paragrapht{Fragment filter.}
\label{supple_sec:chunk_filter_1}
Chunks that contain only a small portion of the mesh carry little structure and yield degenerate occupancy targets. We keep a chunk only if its chunk mesh has at least $200$ triangles and its occupancy $\mathbf{O}_i$ covers at least $1\%$ of the $64^3$ grid.

\paragrapht{Road-view filter.}
\label{supple_sec:chunk_filter_2}
The road-view filter removes the chunks of the terrain and background scenery that surround the city in CARLA~\cite{dosovitskiy2017carla} maps, which lie outside the area of interest, by keeping only the chunks that can be seen from the streets of the city. Using the road views (\cref{suppl_sec:dataset_image}), we render a ground-truth depth map $\mathbf{G}_v$ for each road view $v$. For each chunk $\mathcal{C}_i$, we compute a road score
\begin{equation}
R_{iv} = \frac{1}{HW} \sum_{p} \mathbb{I}\big[\pi_v^{-1}(p, \mathbf{G}_v(p)) \in \mathcal{C}_i\big],
\end{equation}
where $H \times W = 704 \times 1280$ is the resolution of the road views and $\mathbb{I}[\cdot]$ is the indicator function. We keep a chunk only if at least one road view $v$ satisfies $R_{iv} > \tau_{\mathrm{road}}$, with $\tau_{\mathrm{road}} = 0.02$. This filter is applied only to CARLA~\cite{dosovitskiy2017carla}, since the other datasets cover only the area of interest and do not provide road views.

\subsubsection{Depth estimation}
\label{suppl_sec:dataset_depth}
We estimate a depth map $\mathbf{D}_j$ for every aerial image $\mathbf{I}_j$ with Depth Anything 3 (DA3)~\cite{lin2026depth}. DA3~\cite{lin2026depth} is run in a pose-conditioned multi-view setting, where images are processed in groups and the ground-truth camera poses are given as input. All images are processed at a resolution of $756 \times 504$.
Each group consists of neighboring images that share the same viewing direction. For the synthetic dataset, images with the same altitude, pitch, and heading are partitioned into spatial blocks of $32$ images. For our real dataset, images taken along adjacent flight lines with the same viewing direction form a group.
Since the depth predicted by DA3~\cite{lin2026depth} alone may have scale errors, we use Structure from Motion (SfM)~\cite{schoenberger2016sfm} as a scale reference for both synthetic and real data.
For each group, we triangulate sparse points with COLMAP~\cite{schoenberger2016sfm} while keeping the ground-truth camera poses fixed, and rescale the depth maps by the median ratio between the DA3~\cite{lin2026depth} depth and the triangulated depth.

\subsubsection{Chunk--image pairing}
\label{suppl_sec:dataset_pairing}
For each chunk, we first score every image to form its candidate images, and then record the voxels that each candidate observes, from which the input views are chosen greedily (\cref{suppl_sec:impl} for training and \cref{suppl_sec:inference} for inference).

\paragrapht{Candidate images.}
To select the images that meaningfully observe each chunk, we define a score $S_{ij}$ for each chunk $\mathcal{C}_i$ and image $\mathbf{I}_j$ as the fraction of pixels whose ground-truth depth map $\mathbf{G}_j$ back-projects into the chunk,
\begin{equation}
  S_{ij} = \frac{1}{HW} \sum_{p \in \mathbf{I}_j} \mathbb{I}\!\left[\pi_j^{-1}\!\left(p, \mathbf{G}_j(p)\right) \in \mathcal{C}_i\right],
\end{equation}
where $H \times W = 504 \times 756$ is the resolution of the aerial images and $\pi_j^{-1}$ back-projects a pixel to 3D using the camera of $\mathbf{I}_j$. The images with $S_{ij} > 0.02$ form the candidate image set $\mathcal{I}_i$ of chunk $\mathcal{C}_i$.
At inference, including the benchmarks, the ground-truth depth is unavailable, so we compute $S_{ij}$ with the DA3 depth $\mathbf{D}_j$ (\cref{suppl_sec:dataset_depth}) in place of $\mathbf{G}_j$.
During training, each chunk is paired with $1$ to $16$ of its candidates as input views (\cref{suppl_sec:impl}).

\paragrapht{Observed voxels.}
For each image $\mathbf{I}_j \in \mathcal{I}_i$, we also compute the set of chunk voxels observed by the image using its DA3~\cite{lin2026depth} depth $\mathbf{D}_j$. Let $\mathbf{q}_j(p) = \pi_j^{-1}\!\left(p, \mathbf{D}_j(p)\right)$ denote the 3D point back-projected from pixel $p$. Then
\begin{equation}
  \mathcal{V}_{ij} = \left\{ \mathrm{vox}_i\!\left(\mathbf{q}_j(p)\right) \;\middle|\; p \in \mathbf{I}_j,\ \mathbf{q}_j(p) \in \mathcal{C}_i \right\},
\end{equation}
where $\mathrm{vox}_i(\cdot)$ returns the voxel of the $64^3$ grid of $\mathbf{O}_i$ that contains a given 3D point.
These sets are used to select the input views (\cref{suppl_sec:inference}), and the geometric condition is computed from the selected views (\cref{suppl_sec:geosem}).

\section{Benchmark}
\label{suppl_sec:benchmark}

\subsection{Evaluation cities}
\label{suppl_sec:eval_cities}
Our benchmark consists of three cities that are not used for training. Two of them are synthetic, namely CARLA Town10HD~\cite{dosovitskiy2017carla} (\textit{CARLA-bench}), whose meshes are untextured, and area3 of WHU-OMVS~\cite{liu2023deep} (\textit{Guizhou-bench}), a textured photogrammetric mesh of an urban area outside the regions of our training data. Their aerial images are rendered in the same manner as the synthetic training data (\cref{suppl_sec:dataset_synth}), except that the cameras of \textit{Guizhou-bench} are placed at altitudes of $150\,\mathrm{m}$ and $200\,\mathrm{m}$ instead of $200\,\mathrm{m}$ and $300\,\mathrm{m}$.
The third city is Bexco (\textit{Bexco-bench}), which is captured and processed in the same way as our real training sites (\cref{suppl_sec:dataset_real}) but held out from training, from which we use a region of $0.57\,\mathrm{km}^2$. %
All cities are processed in the same way as at inference (\cref{sec:method_assembly}). The depth is estimated by DA3 as for the training data but without the SfM rescaling (\cref{suppl_sec:dataset_depth}), the chunks are partitioned from the point cloud unprojected from this depth, and the candidate images are scored with it (\cref{suppl_sec:dataset_pairing}). The chunks have the same side length of $100\,\mathrm{m}$ as in training, but neighboring chunks overlap by $6.25\,\mathrm{m}$ instead of $10\,\mathrm{m}$ (\cref{suppl_sec:inference}). \cref{tab:supple_bench_stats} summarizes their statistics.
\begin{table*}[tp]
\centering
\caption{\textbf{Statistics of the benchmarks.} Input images are the number of images in the union of the images selected for all chunks of each city with $N$ images per chunk. Area is the ground area covered by the chunks of each benchmark, within which the geometric metrics are computed on the evaluation tiles (\cref{suppl_sec:eval_metric}). Unobserved is the fraction of the ground-truth surface area of all chunks that the input views of each chunk do not observe (\cref{suppl_sec:eval_coverage}). Held-out images are excluded from the input in every setting and are used only for the appearance evaluation, which is not performed on \textit{CARLA-bench} since its meshes are untextured.}
\label{tab:supple_bench_stats}
\small
\setlength{\tabcolsep}{4pt}
\begin{tabular}{l l l c r r r r r r}
\toprule
 & & & & & \multicolumn{2}{c}{Input images} & \multicolumn{2}{c}{Unobserved (\%)} & \\
\cmidrule(lr){6-7} \cmidrule(lr){8-9}
Benchmark & Source & Type & Texture & Area (km$^2$) & $N{=}4$ & $N{=}16$ & $N{=}4$ & $N{=}16$ & Held-out \\
\midrule
\textit{CARLA-bench} & CARLA Town10HD~\cite{dosovitskiy2017carla} & Synthetic & $\times$ & 0.19 & 97 & 202 & 72.2 & 67.5 & - \\
\textit{Bexco-bench} & Our real data (Bexco) & Real & $\checkmark$ & 0.57 & 285 & 757 & 24.1 & 10.4 & 300 \\
\textit{Guizhou-bench} & WHU-OMVS area3~\cite{liu2023deep} & Synthetic & $\checkmark$ & 0.33 & 218 & 596 & 15.1 & 6.7 & 300 \\
\bottomrule
\end{tabular}
\end{table*}

\subsection{Input settings}
\label{suppl_sec:eval_bench}
For each chunk $\mathcal{C}_i$, we select $N$ input views (\cref{suppl_sec:inference}) from its candidate images $\mathcal{I}_i$ (\cref{suppl_sec:dataset_pairing}) for the extremely sparse and sparse settings, or all of the candidates if there are fewer than $N$.
All methods produce a mesh of the entire city. Reconstruction-based methods and Skyfall-GS reconstruct the city from the union of the views selected for all chunks, while GenRecon w/ ft and ours generate each chunk from its own selected views. The released GenRecon keeps the scene-level inference of its official code, which uses $32$ images from this union by default (\cref{suppl_sec:baselines}).
\cref{tab:supple_bench_stats} lists the numbers of input images per city in both the extremely sparse ($N = 4$) and sparse ($N = 16$) settings.

\subsection{Observed and unobserved regions}
\label{suppl_sec:eval_obs}
We report the geometry on the observed and unobserved surfaces of the ground truth separately in \cref{tab:ablation_main,tab:ablation_design,tab:supple_ablation_main_std,tab:supple_ablation_design_std,tab:supple_ablation_data}, and on the unobserved surfaces in \cref{tab:supple_mvc_mdt_maskdit}.
We compute these metrics on the evaluation tiles (\cref{suppl_sec:eval_metric}), and label the ground-truth surface per chunk, since each chunk has its own input views (\cref{suppl_sec:eval_bench}).

\paragrapht{Labels per chunk.}
For each chunk, we sample $100{,}000$ points on its ground-truth mesh in proportion to surface area.
A point is observed if at least one input view of the chunk sees it, and unobserved otherwise. A view sees a point if the point lies in front of the camera, projects inside the image, and lies within $5\,\mathrm{cm}$ of the first intersection of the camera ray with the ground-truth mesh.
The ray test also includes the ground-truth meshes of the neighboring chunks, so that buildings outside the chunk can occlude its surfaces.

\paragrapht{Overlapping chunks.}
A point in the region shared by neighboring chunks would receive a label from each of them, so each point is kept only in the chunk whose half-open box contains it and takes the label of that chunk.

\paragrapht{Metrics per tile.}
For each $200\,\mathrm{m} \times 200\,\mathrm{m}$ evaluation tile (\cref{suppl_sec:eval_metric}), we resample $N_p = 100{,}000$ labeled ground-truth points with weights proportional to the surface area that each chunk sample represents, and fix these points and their labels for all models.
Each of the $N_p$ points sampled on a predicted mesh takes the label of its nearest labeled ground-truth point.
The nearest neighbors for the distances are searched over all points within a $5\,\mathrm{m}$ margin around the tile regardless of their labels, and the metrics of each region aggregate the distances of the predicted and ground-truth points with that label.
A tile without ground-truth points in a region is excluded from that region, and a tile whose region has ground-truth points but no predicted points receives an F-score of zero and is excluded from the CD and HD$_{95}$ of that region.
Appearance is evaluated on the held-out images without this partition.

\subsection{Unobserved surface fraction}
\label{suppl_sec:eval_coverage}
\begin{figure}[tp]
    \centering
    \includegraphics[width=\linewidth]{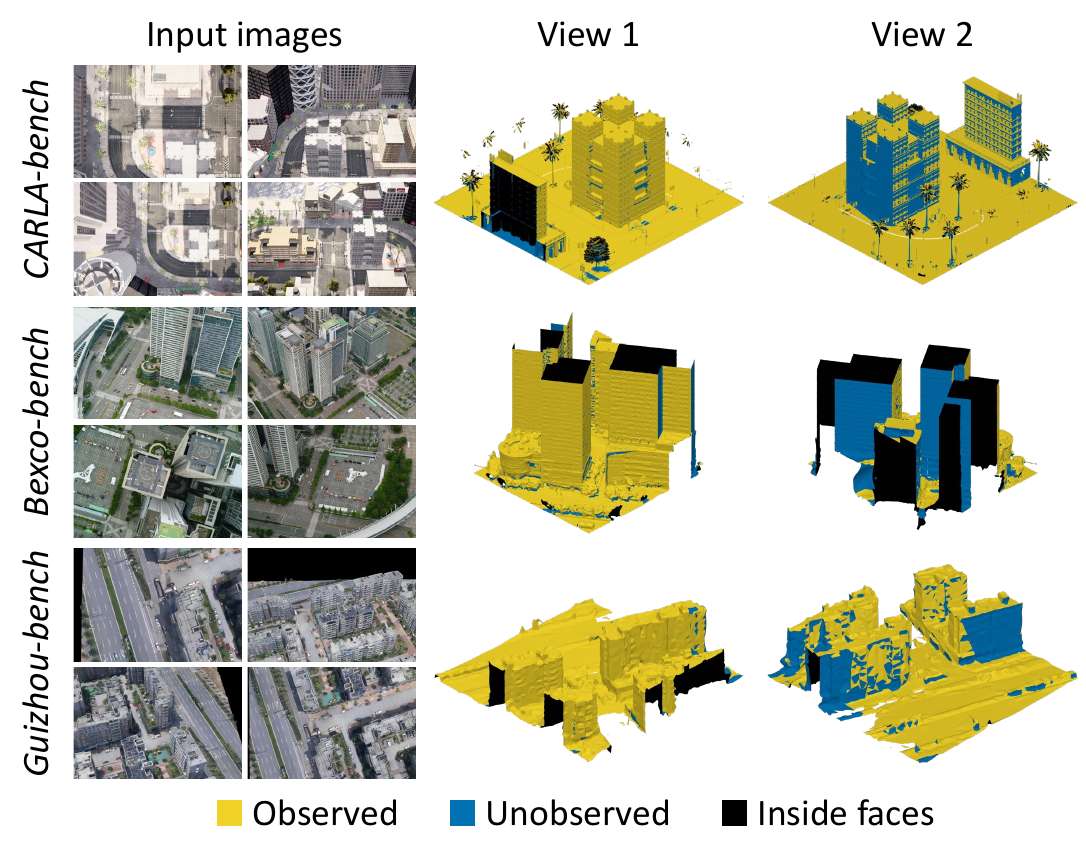}
    \caption{\textbf{Observed and unobserved regions.} Roofs and the facades that face the input views are observed, whereas the facades that face away from them remain unobserved. The ground-truth mesh of a chunk shows surfaces observed by its $N = 4$ input views in yellow and unobserved surfaces in blue (\cref{suppl_sec:eval_obs}), and black marks the interior faces.}
    \label{fig:supple_obs_unobs}
\end{figure}

We label each ground-truth point with the input views of the chunk that contains it (\cref{suppl_sec:eval_obs}) and report the fraction of the ground-truth surface area that is unobserved in \cref{tab:supple_bench_stats}.
With $N = 4$, $24.1\%$ and $15.1\%$ of the surface remain unobserved on \textit{Bexco-bench} and \textit{Guizhou-bench}, respectively, and $N = 16$ still leaves $10.4\%$ and $6.7\%$ unobserved.
The fraction is much higher on \textit{CARLA-bench} ($72.2\%$ and $67.5\%$), whose ground-truth meshes are built from the full meshes of the simulator assets and include surfaces that no view observes. Their surface area is $6.2\times$ the ground area, compared with $3.0\times$ and $2.5\times$ on the other benchmarks.
\cref{fig:supple_obs_unobs} visualizes the observed and unobserved surfaces with $N = 4$. In addition to the facades that face away from the input views, the ground between tall buildings remains unobserved.

\subsection{Baseline settings}
\label{suppl_sec:baselines}
All baselines use only the views selected for the chunks in each setting and their ground-truth camera poses (\cref{suppl_sec:eval_bench}), and none of them uses the held-out images. Unless stated otherwise, we use the official code and its default settings, and evaluate the extracted meshes as they are.

\paragrapht{Reconstruction-based methods:}
\begin{itemize}\setlength{\itemsep}{1pt}\setlength{\parskip}{0pt}
\item \textbf{TSDF}~\cite{Curless1996AVM}. We fuse the depth maps of the input images estimated by DA3~\cite{lin2026depth}, which are the same depth maps used by our method, with TSDF fusion~\cite{Curless1996AVM} at a voxel size of $0.2\,\mathrm{m}$ and a truncation distance of $0.8\,\mathrm{m}$.
\item \textbf{Murre}~\cite{guo2025multi}. We run the official depth estimation with $10$ denoising steps, an ensemble size of $5$, a processing resolution of $756$ pixels, and a maximum depth of $1{,}000\,\mathrm{m}$. As its sparse depth input, we project the sparse points triangulated by COLMAP~\cite{schoenberger2016sfm} with the ground-truth camera poses onto each input image. Since the official TSDF fusion~\cite{Curless1996AVM} runs out of memory at city scale, we fuse the resulting depth maps with the same TSDF fusion as the TSDF baseline.
\item \textbf{FineRecon}~\cite{stier2023finerecon}. We use the official checkpoint and configuration, scaling the voxel size by $10\times$ from the indoor default to obtain an output resolution of $0.2\,\mathrm{m}$, and use the same DA3~\cite{lin2026depth} depth maps as input. Since a city-scale volume does not fit in GPU memory, we run inference on $50\,\mathrm{m}$ tiles with a $24\,\mathrm{m}$ context margin covering the receptive field of the 3D CNN, which yields the same result as single-volume inference. FineRecon predicts a TSDF without color, so we evaluate only its geometry.
\item \textbf{2DGS and PGSR}~\cite{Huang2DGS2024,chen2024pgsr}. We follow the official training settings and initialize the Gaussians from the same sparse points. Meshes are extracted with the official TSDF fusion~\cite{Curless1996AVM} at a voxel size of $0.2\,\mathrm{m}$ and a maximum depth of $1{,}000\,\mathrm{m}$.
For PGSR, the depth used for mesh extraction is stored in millimeters as 16-bit integers, which limits it to $65.5\,\mathrm{m}$, so we store it in units of $2\,\mathrm{cm}$ instead.
\item \textbf{CityGaussianV2}~\cite{liu2025citygaussianv2}. We follow the official aerial MatrixCity~\cite{Li_2023_ICCV} recipe (coarse training for $30$k iterations, block partitioning, per-block training, and merging), initialized from the same sparse points. We use the full image resolution, partition the scene into $1{\times}1$ blocks for \textit{CARLA-bench} and $2{\times}2$ blocks for the other benchmarks, and replace the Depth-Anything-V2~\cite{yang2024depthv2} depth prior with the inverse of the same DA3~\cite{lin2026depth} depth maps. Meshes are extracted with the official TSDF fusion~\cite{Curless1996AVM} at a voxel size of $0.2\,\mathrm{m}$ and a maximum depth of $1{,}000\,\mathrm{m}$.
\end{itemize}
For 2DGS~\cite{Huang2DGS2024}, PGSR~\cite{chen2024pgsr}, and CityGaussianV2~\cite{liu2025citygaussianv2}, we evaluate the raw meshes from TSDF fusion~\cite{Curless1996AVM} instead of the post-processed meshes from the official code, which keep only the largest connected component to remove floaters. This post-processing assumes a single connected object and would remove most of the separate buildings in a city.

\paragrapht{Generation-based methods:}
\begin{itemize}\setlength{\itemsep}{1pt}\setlength{\parskip}{0pt}
\item \textbf{GenRecon}~\cite{schmid2026genrecon}. We use the released checkpoints and the official generation script with its default settings, taking the same sparse points as input. The released model builds on the $512^3$ variant of TRELLIS.2~\cite{xiang2026native}, whose mesh and texture models operate on a $32^3$ grid of active voxels. By default, the script uses a fixed budget of $32$ images for the whole scene, selected at uniform intervals from the views that observe its chunks, and sets the chunk size from the vertical extent of the scene. We keep these defaults, since the released model is designed for this scene-level inference, and evaluate our chunk-wise setting with GenRecon w/ ft. The default point-cleaning radius of $0.1\,\mathrm{m}$, tuned for indoor scenes, removes all points at city scale, so we set the radius to the median distance to the $7$th nearest neighbor of the sparse points and the minimum number of neighbors to $7$.
\item \textbf{GenRecon w/ ft}~\cite{schmid2026genrecon}. We start from its released checkpoints and fine-tune all three of its models with LoRA on our training data for $10$k iterations with the same batch size as our method (\cref{fig:suppl_genrecon_budget}). Since our training data are encoded with the $1024^3$ variant of TRELLIS.2~\cite{xiang2026native}, whose mesh and texture models operate on a $64^3$ grid, the fine-tuned model generates each of our chunks from its own input views at this resolution.
\item \textbf{Skyfall-GS}~\cite{lee2026skyfall}. We follow the official two-stage recipe. The first stage reconstructs the whole city from the union of the selected views for $30$k iterations with pseudo-depth supervision, starting from the same sparse points after the point cleaning used for GenRecon~\cite{schmid2026genrecon}, and the second stage iteratively updates the dataset with images rendered from its own orbit cameras and refined by FlowEdit~\cite{kulikov2025flowedit} based on FLUX.1 [dev]~\cite{flux2024dev}. To fit city-scale scenes into GPU memory, we cap the number of Gaussians at $8$ million in the second stage, after which densification stops and only pruning is applied. Since Skyfall-GS~\cite{lee2026skyfall} does not provide mesh extraction, we render color, depth, and opacity at the input cameras, keep pixels with an opacity of at least $0.5$, and fuse them with TSDF fusion~\cite{Curless1996AVM} at a voxel size of $0.2\,\mathrm{m}$ and a maximum depth of $1{,}000\,\mathrm{m}$.
\end{itemize}

\paragrapht{Runtime measurement.}
\label{supple:time_measurement}
We measure the time to produce the mesh of an entire city, from the input images to the final mesh, in a single run on one NVIDIA H100 GPU with 80\,GB of memory and $32$ cores of an Intel Xeon Platinum 8462Y+ CPU. The time includes SfM~\cite{schoenberger2016sfm} for the methods that require it, and excludes the depth estimation by DA3~\cite{lin2026depth} and model loading. For \ours, it also includes the remeshing of the generated mesh.
GenRecon~\cite{schmid2026genrecon} runs faster than our method because it generates at the coarser resolution of the released model, whereas our method conditions each chunk on its own input views and generates on a $64^3$ grid, which yields many more tokens per chunk. Accordingly, GenRecon w/ ft, which processes our chunks at the same resolution, takes much longer than the released model and runs at a speed comparable to ours (\cref{tab:main_multi_geo,tab:main_multi_app}).

\subsection{Evaluation metrics}
\label{suppl_sec:eval_metric}

We evaluate the predicted mesh of a city $\hat{M}$ against the ground-truth mesh $M$.
Since all methods use the same ground-truth camera poses, $\hat{M}$ is already in the coordinate frame of $M$, and we evaluate it directly without any mesh alignment such as Iterative Closest Point (ICP)~\cite{besl1992icp} alignment.
Appearance is measured on the mesh of the entire city, while geometry is evaluated on tiles cropped from it. To evaluate a large city at a uniform scale, we divide it into non-overlapping $200\,\mathrm{m} \times 200\,\mathrm{m}$ evaluation tiles $Q_n \in \mathcal{Q}$ with unbounded height.
For each tile, we crop the predicted and ground-truth meshes to the faces whose centroids lie in $Q_n$, denoted $\hat{M}_n$ and $M_n$, respectively.
Geometry metrics are computed between $\hat{M}_n$ and $M_n$ for each tile and averaged over $\mathcal{Q}$.
Since per-tile metrics become unstable when a tile contains only a small part of the city, we exclude remnant tiles at the city boundary whose shorter side is at most $100\,\mathrm{m}$, as well as tiles with at most $100$ occupied ground-truth voxels. The evaluation uses $4$, $16$, and $9$ tiles on \textit{CARLA-bench}, \textit{Bexco-bench}, and \textit{Guizhou-bench}, respectively.

\paragrapht{Geometry.}
For each tile, we sample $N_p = 100{,}000$ points uniformly by area on $\hat{M}_n$ and $M_n$, yielding point sets $\hat{\mathcal{X}}_n$ and $\mathcal{X}_n$, where each point $\mathbf{x}$ carries the normal vector $\mathbf{n}_{\mathbf{x}}$ of the face it is sampled from.
For each point, we find its nearest neighbor in the other point set,
\begin{equation}
  \hat{\mathbf{x}}' = \operatorname*{arg\,min}_{\mathbf{x} \in \mathcal{X}_n} \|\hat{\mathbf{x}} - \mathbf{x}\|_2, \qquad
  \mathbf{x}' = \operatorname*{arg\,min}_{\hat{\mathbf{x}} \in \hat{\mathcal{X}}_n} \|\mathbf{x} - \hat{\mathbf{x}}\|_2,
\end{equation}
and denote the distances to them by $\hat{d}(\hat{\mathbf{x}}) = \|\hat{\mathbf{x}} - \hat{\mathbf{x}}'\|_2$ and $d(\mathbf{x}) = \|\mathbf{x} - \mathbf{x}'\|_2$.
The accuracy (Acc.) and the completeness (Comp.) average these distances from the predicted and the ground-truth points, respectively,
\begin{equation}
  \mathrm{Acc.} = \frac{1}{N_p} \sum_{\hat{\mathbf{x}} \in \hat{\mathcal{X}}_n} \hat{d}(\hat{\mathbf{x}}), \qquad
  \mathrm{Comp.} = \frac{1}{N_p} \sum_{\mathbf{x} \in \mathcal{X}_n} d(\mathbf{x}).
\end{equation}
The Chamfer distance (CD)~\cite{fan2017point} averages the two,
\begin{equation}
  \mathrm{CD} = \tfrac{1}{2} \big( \mathrm{Acc.} + \mathrm{Comp.} \big).
\end{equation}
For the 95th-percentile Hausdorff distance (HD$_{95}$)~\cite{huttenlocher1993hausdorff}, we use the $95$th percentile $\mathrm{P}_{95}$ instead of the maximum to reduce the effect of outliers,
\begin{equation}
  \mathrm{HD}_{95} = \max\big( \mathrm{P}_{95}\{\hat{d}(\hat{\mathbf{x}})\}_{\hat{\mathbf{x}} \in \hat{\mathcal{X}}_n},\ \mathrm{P}_{95}\{d(\mathbf{x})\}_{\mathbf{x} \in \mathcal{X}_n} \big).
\end{equation}
Normal consistency (NC)~\cite{mescheder2019occupancy} measures the agreement of normal vectors between each point and its nearest neighbor,
\begin{equation}
  \mathrm{NC} = \frac{1}{2N_p} \Big( \sum_{\hat{\mathbf{x}} \in \hat{\mathcal{X}}_n} \big| \mathbf{n}_{\hat{\mathbf{x}}}^{\top} \mathbf{n}_{\hat{\mathbf{x}}'} \big| + \sum_{\mathbf{x} \in \mathcal{X}_n} \big| \mathbf{n}_{\mathbf{x}}^{\top} \mathbf{n}_{\mathbf{x}'} \big| \Big).
\end{equation}
For the F-score (F$_\tau$)~\cite{knapitsch2017tanks} at threshold $\tau$, the precision $P(\tau)$ and recall $R(\tau)$ are
\begin{equation}
\begin{aligned}
  P(\tau) &= \frac{1}{N_p} \sum_{\hat{\mathbf{x}} \in \hat{\mathcal{X}}_n} \mathbb{I}\big[ \hat{d}(\hat{\mathbf{x}}) < \tau \big], \\
  R(\tau) &= \frac{1}{N_p} \sum_{\mathbf{x} \in \mathcal{X}_n} \mathbb{I}\big[ d(\mathbf{x}) < \tau \big],
\end{aligned}
\end{equation}
where $\mathbb{I}[\cdot]$ is the indicator function, and
\begin{equation}
\mathrm{F}_{\tau} =\frac{ 2\, P(\tau)\, R(\tau)}{P(\tau) + R(\tau)} ,
\end{equation}
with $\tau = 1.0\,\mathrm{m}$. Each metric is computed per tile and averaged over $\mathcal{Q}$.

\paragrapht{Appearance.}
We evaluate appearance on $300$ held-out images per city that are not used as input (\cref{tab:supple_bench_stats}), except on \textit{CARLA-bench}, whose meshes are untextured. Their cameras are sampled at altitudes of $30$--$250\,\mathrm{m}$ with downward pitch angles of $20^\circ$--$80^\circ$ looking into the evaluated region, excluding any view within $30\,\mathrm{m}$ and $15^\circ$ of an input view, and their ground-truth images are rendered from the textured ground-truth mesh. We keep views whose evaluated region covers at least $60\%$ of the image. For each held-out image, we rasterize the predicted mesh with its vertex colors from the ground-truth camera, without lighting or color correction, and compare it with the ground-truth image. Pixels of the evaluated region that the predicted mesh does not cover are rendered black and remain in the comparison, so missing surfaces are penalized.
To compare only the evaluated region, we define the evaluation mask as the pixels whose ground-truth surface lies inside the evaluated chunks and has a valid ground-truth depth, and set all pixels outside it to black in both the rendering and the ground-truth image. All metrics use these masked images, and on \textit{Bexco-bench} we exclude three held-out images that have no valid ground-truth depth in the evaluated region, leaving $297$. The PSNR averages the squared error only over the pixels inside the mask, whereas the SSIM~\cite{ssim} and LPIPS~\cite{zhang2018unreasonable} with a VGG~\cite{simonyan2015vgg} backbone are computed on the whole masked images, and all three are averaged over the held-out images. We also report KID~\cite{bińkowski2018demystifying} between the sets of renderings and ground-truth images using Inception~\cite{szegedy2016inception} features, and the cosine similarity between the global DINOv2-L~\cite{oquab2024dinov2} features of each rendering and its ground-truth image (DINO feature similarity), averaged over the held-out images.

\section{Applications}
\label{sec:applications}
\paragrapht{Autonomous driving.}
\begin{figure*}[tp]
    \centering
    \includegraphics[width=0.8\textwidth]{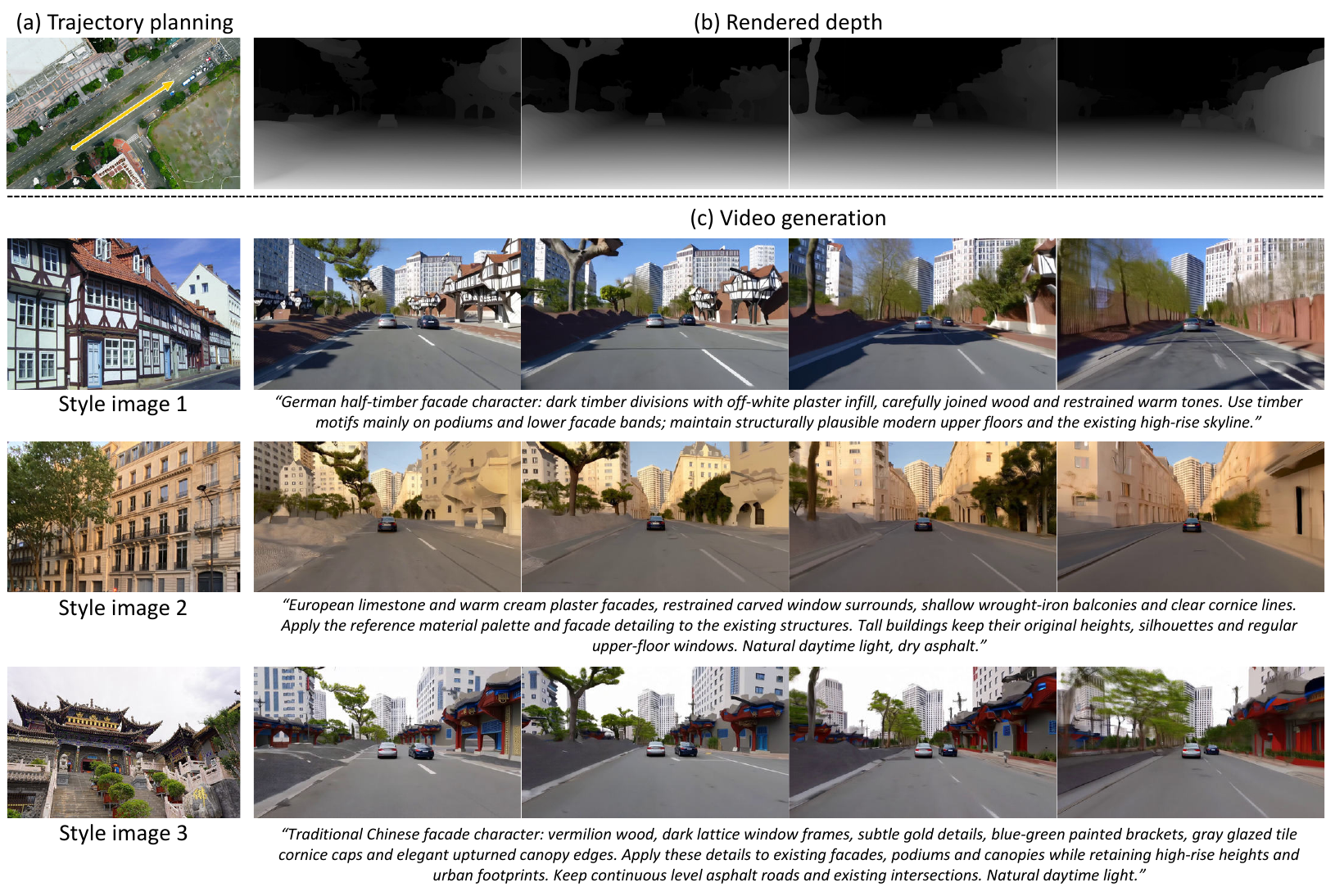}
    \caption{\textbf{Application to autonomous driving with different facade styles.} (a) A driving trajectory on the generated city mesh. (b) Depth rendered from the mesh along the trajectory. (c) Videos generated by Cosmos-Transfer2.5~\cite{nvidia2025world} from the depth with three style images and text prompts. The videos keep the road layout and the positions of the buildings and trees, while the facades follow each style.}
    \label{fig:supple_app_driving}
\end{figure*}

\begin{figure*}[tp]
    \centering
    \includegraphics[width=0.8\textwidth]{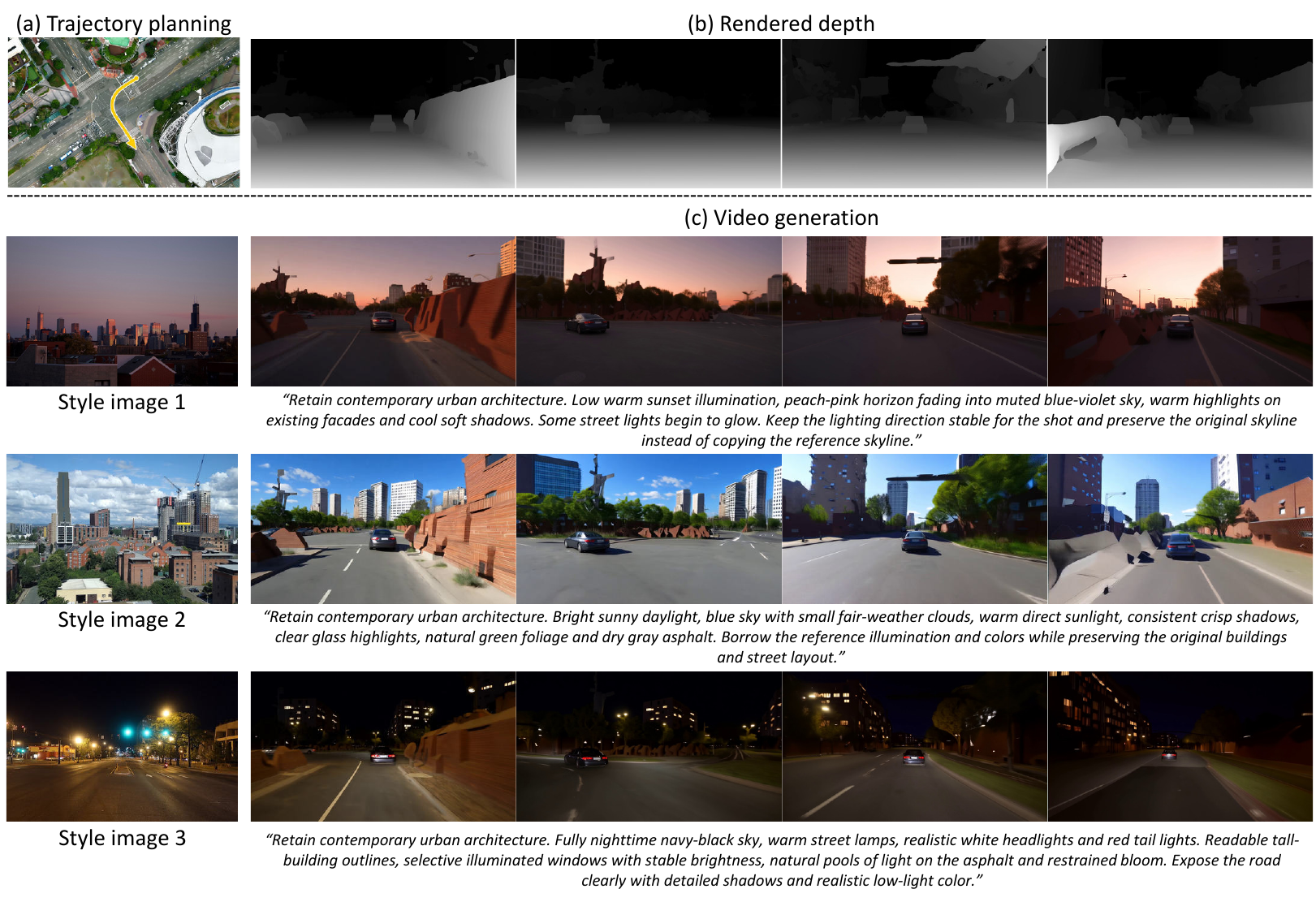}
    \caption{\textbf{Application to autonomous driving under different lighting.} A trajectory turning at an intersection, rendered as in \cref{fig:supple_app_driving}, with style images and text prompts for sunset, daylight, and night. The layout stays fixed while the lighting changes.}
    \label{fig:supple_app_driving2}
\end{figure*}

Autonomous driving systems require large numbers of driving videos covering diverse scenarios, which are costly to collect in the real world.
Our generated meshes provide a geometric scaffold for generating such videos without additional training (\cref{fig:supple_app_driving,fig:supple_app_driving2}).
We place a virtual camera along a driving trajectory on the generated city mesh and render a depth video from street-level viewpoints.
We then feed the depth video into Cosmos-Transfer2.5~\cite{nvidia2025world}, a video generation model conditioned on spatial control inputs, together with a style image and a text prompt that describe the desired appearance.
Since the depth video is rendered from the generated mesh, the generated videos keep the layout of the city, including the roads, buildings, and trees, while the style image and the prompt change the facade style (\cref{fig:supple_app_driving}) or the lighting from sunset to night (\cref{fig:supple_app_driving2}).
The pipeline thus generates diverse driving videos grounded in real cities from aerial images alone.

\begin{figure*}[tp]
    \centering
    \includegraphics[width=\textwidth]{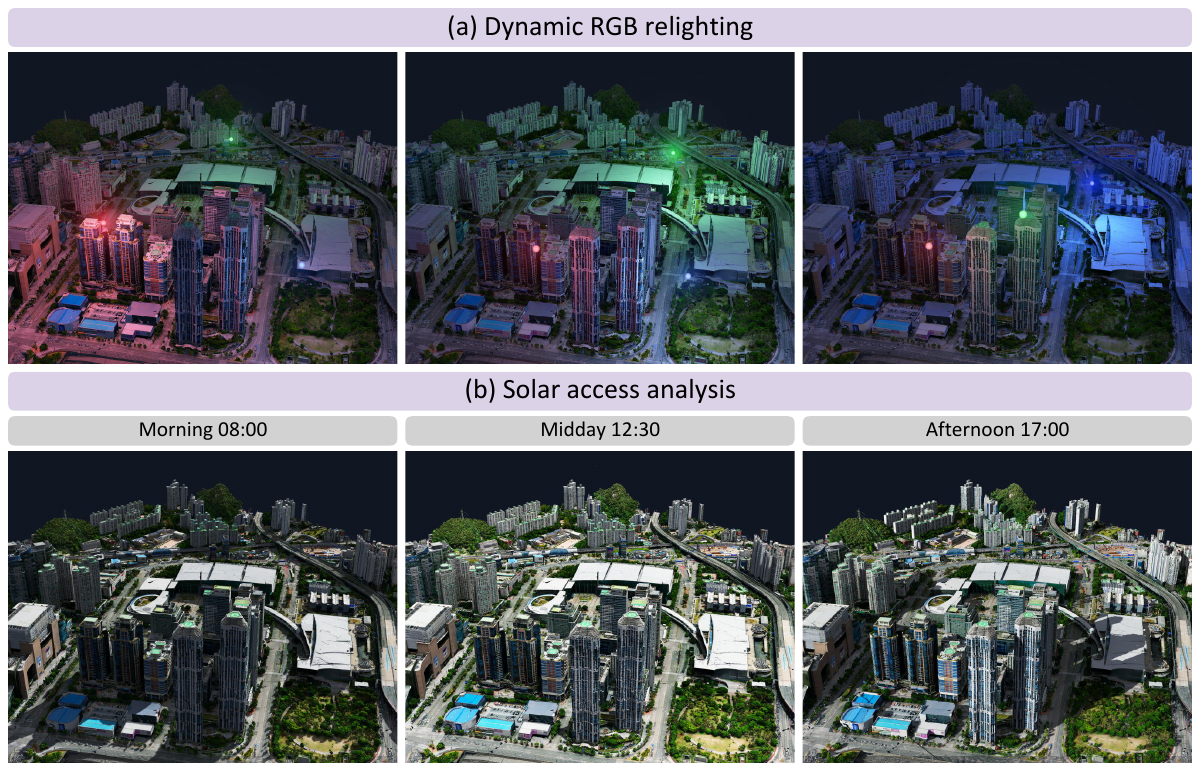}
    \caption{\textbf{Application to city planning.} The generated mesh supports lighting analyses of a district. (a) Relighting at night with colored point lights that move across the scene. (b) Shading and shadows of the generated buildings under the sun at 08:00, 12:30, and 17:00 on a summer day in 2026. The mesh is generated by \ours from the aerial images of \textit{Bexco-bench}.}
    \label{fig:supple_app_planning}\subfiglabel{a}{fig:supple_app_planning_a}\subfiglabel{b}{fig:supple_app_planning_b}
\end{figure*}

\paragrapht{City planning.}
City planning often assesses how buildings affect the lighting of their surroundings, which requires a 3D model of the district.
We perform two such analyses on a mesh generated by \ours (\cref{fig:supple_app_planning}).
We relight the mesh at night with colored point lights, as in the lighting design of a district (\cref{fig:supple_app_planning_a}), and render the shading and shadows of the generated buildings under the sun at different times of a summer day in 2026, which shows when each facade and open space receives sunlight (\cref{fig:supple_app_planning_b}).
Since the mesh is generated from sparse aerial views, such analyses become available for cities without a 3D model.

\section{Discussion}
\label{suppl_sec:discussion}
\subsection{Limitations and failure cases}
\label{suppl_sec:limitation}
\begin{figure*}[tp]
    \centering
\includegraphics[width=\linewidth, height=\linewidth, keepaspectratio]{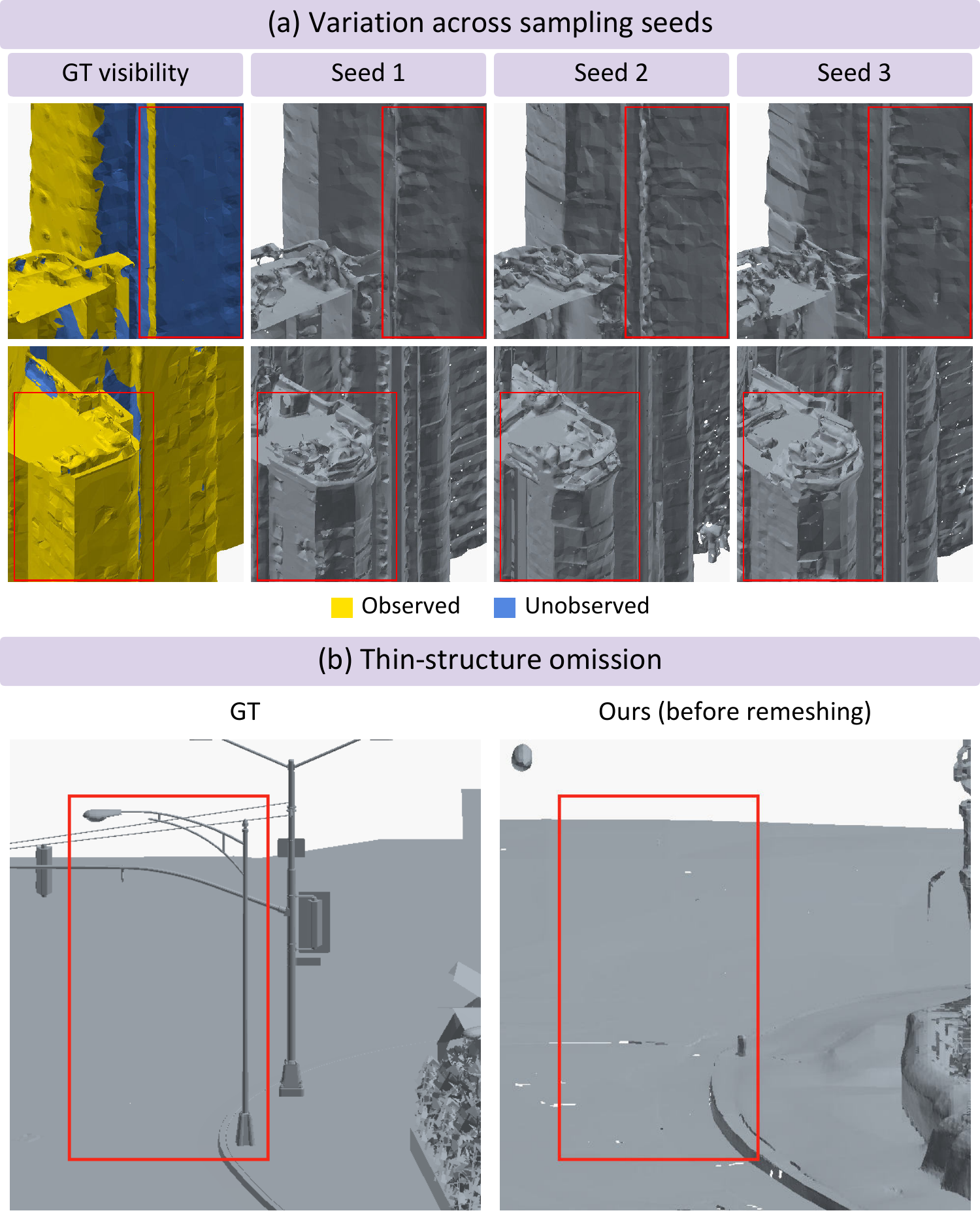}
    \caption{\textbf{Failure cases.} (a) Regions that no input view observes are generated plausibly but differ from the ground truth and vary with the random seed (top), and small structures on observed surfaces also vary (bottom). (b) Structures thinner than a voxel are not represented. In (a), the first column colors the ground-truth mesh by whether each surface is observed (yellow) or unobserved (blue) by the input views (\cref{suppl_sec:eval_obs}), and the other columns show our meshes from three sampling seeds. In (b), our mesh is shown before remeshing. Red boxes mark the compared regions.}
    \label{fig:suppl_failure_cases}\subfiglabel{a}{fig:suppl_failure_cases_a}\subfiglabel{b}{fig:suppl_failure_cases_b}
\end{figure*}

\cref{fig:suppl_failure_cases} shows two cases arising from the limits of the input or the representation rather than from a design choice.

\paragrapht{Regions not observed by any view.}
Some regions, such as enclosed courtyards and narrow alleys between tall buildings, are not observed by any input view.
Since the input does not carry information about these regions, the generated geometry is plausible but differs from the ground truth, and it varies with the random seed (\cref{fig:suppl_failure_cases_a}).
On the unobserved facade in \cref{fig:suppl_failure_cases_a} (top), the three seeds generate different details, such as a vertical ridge or horizontal ledges.
Small structures on observed surfaces, such as the rooftop structures in \cref{fig:suppl_failure_cases_a} (bottom), also vary with the seed, since the geometric condition guides the generation as a coarse occupancy of $6.25\,\mathrm{m}$ cells rather than fixing the geometry.
This ambiguity is inherent to sparse inputs, and reconstruction-based methods cannot recover these regions either, since they fit only the observations.

\paragrapht{Errors in the estimated depth.}
\ours builds the geometric condition from the metric depth estimated by DA3~\cite{lin2026depth}, so errors in this depth can misplace the generated surfaces.
\cref{suppl_sec:robustness} shows that the CD of \ours changes little as the depth error grows (\cref{fig:supple_robustness_a}).
On \textit{Bexco-bench}, however, the geometric condition raises the observed CD by $9.7\%$ with the DA3 depth but not with the accurate depth, and with the error of DA3 doubled ($\alpha = 2$), it raises the unobserved CD and the overall HD$_{95}$ as well (\cref{fig:supple_robustness_b}).
These results suggest that a more accurate depth estimator would reduce this cost.

\paragrapht{Structures thinner than a voxel.}
Each chunk is represented on a $64^3$ grid, so a voxel spans about $1.56\,\mathrm{m}$.
Structures thinner than a voxel, such as poles, railings, and antennas, are therefore not represented (\cref{fig:suppl_failure_cases_b}).
In \cref{fig:suppl_failure_cases_b}, the street lights, poles, and overhead wires are missing even before remeshing, while the curb around them is generated, so the omission comes from the resolution of the grid rather than from the remeshing.
This limit is shared by 3D generative models with a grid of fixed resolution, and a smaller chunk size reduces it at the cost of more chunks.
\subsection{Societal impact}
\label{suppl_sec:societal}
\ours lowers the cost of city-scale 3D models, since it needs only sparse aerial views and does not require per-scene optimization, which can benefit urban planning and simulation for autonomous driving (\cref{sec:applications}).
Its output, however, is not a measurement of the city. Regions unobserved by the input views are generated plausibly but can differ from the real ones (\cref{suppl_sec:limitation}), so the generated mesh should not replace a survey in decisions that depend on accurate geometry, such as safety assessment.
Aerial images can also depict people, private property, and security-sensitive facilities.
Our real training data is derived from meshes in which security-sensitive facilities are camouflaged (\cref{suppl_sec:dataset_real}), but \ours can still generate the meshes of such facilities from new aerial images that depict them.
Applications of \ours should therefore follow the local regulations on aerial photography and spatial data.

\end{document}